\documentclass[11pt,letterpaper]{article}
\usepackage[T1]{fontenc}
\usepackage[utf8]{inputenc}
\usepackage{textcomp}
\usepackage[letterpaper,margin=1.06in,top=1.07in,bottom=1.04in,headheight=14pt,headsep=16pt]{geometry}
\usepackage{amsmath,amsthm}
\usepackage{graphicx}
\usepackage{tikz} 
\usetikzlibrary{arrows.meta}
\usepackage{lmodern,amssymb}
\usepackage{microtype,booktabs,tabularx,needspace,fancyhdr}
\usepackage{algorithm,algpseudocode}
\usepackage[font=small,labelfont=bf,labelsep=period]{caption}
\usepackage[hidelinks,bookmarksnumbered]{hyperref}
\algrenewcommand\algorithmicrequire{\textbf{Input}}
\algrenewcommand\algorithmicensure{\textbf{Output}}
\allowdisplaybreaks[1]
\numberwithin{equation}{section}
\newtheorem{proposition}{Proposition}[section]
\newtheorem{lemma}[proposition]{Lemma}
\newtheorem{theorem}[proposition]{Theorem}
\newtheorem{corollary}[proposition]{Corollary}
\theoremstyle{definition}
\newtheorem{definition}{Definition}[section]
\newtheorem{assumption}{Assumption}
\newcommand{\candidate}{\widetilde K}
\newcommand{\E}{\mathbb E}
\newcommand{\K}{\mathcal K_{L,T_{\mathrm{tok}}}}
\newcommand{\J}{\widehat J_n}
\newcommand{\Jrange}{R_{\rm ref}}
\newcommand{\ind}{\mathbf 1}
\newcommand{\Var}{\operatorname{Var}}
\newcommand{\Rker}{Q_{\rm exp}}
\newcommand{\scoreclass}{\mathcal F_{\mathrm{sc}}}
\newcommand{\fon}{\mathrm{on}}
\newcommand{\ffr}{\mathrm{fr}}
\newcommand{\dprop}{\delta_{\mathrm{prop}}}
\newcommand{\dval}{\delta_{\mathrm{val}}}
\newcommand{\dend}{\delta_{\mathrm{end}}}
\newcommand{\err}{\varepsilon_{\mathrm{end}}}
\newcommand{\safe}{\mathcal E^{\rm val}}
\newcommand{\diag}{\operatorname{diag}}
\newcommand{\frs}{\mathrm{fr},s}
\newcommand{\pos}[1]{\left[#1\right]_+}
\newcommand{\accurate}{\mathcal E^{\rm rank}}
\newcommand{\levels}{\mathcal V}
\newcommand{\given}{\,\middle|\,}
\newcommand{\methods}{\mathcal M}
\newcommand{\hhead}[1]{\par\addvspace{.65\baselineskip}\Needspace{3\baselineskip}\noindent\textbf{#1.}\enspace\ignorespaces}
\newcommand{\Iend}{I_b^{\rm rank}}
\newcommand{\epsmix}{\epsilon_{\rm mix}}
\newcommand{\mwshare}{\vartheta}
\newcommand{\rankerr}{\delta^{\rm ord}}
\newcommand{\quadmix}{C_{\rm mix}}
\newcommand{\Gain}{\Delta^{\rm dep}}
\newcommand{\keywords}[1]{\noindent\textit{Keywords.} #1\par}
\newcommand{\paperTitle}{When Does Learning to Edit Agent Skills Pay Off?
A~Finite-Budget Theory of Recursive Self-Improvement}
\title{\paperTitle}
\newcommand{\paperAuthorEntry}[3]{%
  {\large\bfseries #1}\hfill\textsc{#2}\par
  {\itshape #3\par}%
}

\newcommand{\paperAuthors}{%
  \noindent
  \begin{minipage}{\linewidth}
    \normalfont\normalsize\raggedright
    \paperAuthorEntry
      {Yuling Jiao}
      {yulingjiaomath@whu.edu.cn}
      {School of Artificial Intelligence\\
       Hubei Key Laboratory of Computational Science\\
       Wuhan University, Wuhan 430072, China}
    \medskip
    \paperAuthorEntry
      {Lican Kang}
      {kanglican@whu.edu.cn}
      {Institute for Math and AI\\
       School of Artificial Intelligence\\
       Hubei Key Laboratory of Computational Science\\
       Wuhan University, Wuhan 430072, China}
    \medskip
    \paperAuthorEntry
      {Defeng Sun}
      {defeng.sun@polyu.edu.hk}
      {Department of Applied Mathematics\\
       The Hong Kong Polytechnic University\\
       Hung Hom, Kowloon, Hong Kong, China}
    \medskip
    \paperAuthorEntry
      {Xiang Zeng}
      {xiangzengmath@whu.edu.cn}
      {School of Artificial Intelligence\\
       Wuhan University, Wuhan 430072, China}
  \end{minipage}%
}

\author{\paperAuthors}
\date{}

\begin{document}
\thispagestyle{plain}

\begin{center}
  {\LARGE\bfseries \paperTitle\par}

  \vspace{1.5em}

  \paperAuthors
\end{center}

\vspace{0.5em}

\begin{abstract}
We study recursive self-improvement through agent skills (Agent Skill RSI), in which agents continually learn how to improve their skills more effectively as they refine them. We develop a finite-budget mathematical framework for the joint evolution of skill libraries and context-dependent skill editors. We compare an editor that learns from historical diagnostic comparisons with a frozen editor under the same proposal, validation, and selection protocol. Under structural ordering and common-support assumptions, full ranking, and sufficiently small positive learning steps, we establish necessary and sufficient conditions for strict gains in expected terminal reference utility, expected capped hitting time, and success probability by a prescribed deadline. These conditions identify an interaction between informative historical comparisons, recurrence of the corresponding feedback context, and the value of subsequent decisions. We further obtain stochastic dominance of capped hitting times and characterize when editor learning reduces the proposal budget
required for a prescribed success probability. Separately, we establish concentration of the editor’s method weights under informative comparisons and quantify its editing
advantage on identical library and feedback inputs. Finite-step and finite-sample
bounds describe how ranking and credit errors affect these guarantees. The results
distinguish improvements in evolving skill libraries from improvements in the ability
to edit them, clarifying when learning to improve pays off.
\mbox{}
\end{abstract}
\keywords{Agent skills, recursive self-improvement, minibatch validation, finite-horizon learning.}

\section{Introduction}\label{s:intro}

Recursive self-improvement (RSI) aims to build systems that become
progressively better at improving themselves~\cite{good}. Reusable
skills offer large language model (LLM) agents a practical route to
this goal. Agents can extract procedures from execution
traces~\cite{voyager,awm,trace}, reuse them across tasks~\cite{bench}
and refine them through feedback~\cite{sage,skillrl,composerpub,wer}.
When agents also learn how to edit their skills, task performance and
editing ability can reinforce each other~\cite{meta,infinite,flow}.
Despite promising empirical results, theoretical guarantees for
this process remain limited.

Better task performance need not imply better editing
ability~\cite{audit,waiting}. Even a fixed editing policy can
improve a library by repeatedly proposing edits and retaining the best
validated result. Consequently, observing an improvement in the final library alone cannot establish that an agent has become better at improving its skills. The challenge is to isolate the additional value of learning how to edit from the progress achievable through repeated editing and selection.

We develop a finite-budget mathematical framework for Agent Skill RSI that models the joint evolution of a skill library and its editor. We address two related questions. At a fixed proposal budget, when does an agent that learns how to edit its skills from experience strictly outperform one with a fixed editing policy? When does the learned editor itself become better at editing the same skill library given the same feedback?

Different execution traces can reveal the same failure. A fixed map
groups such traces into a finite set of feedback contexts. The online
editor uses multiplicative weights~\cite{mwu} to learn which diagnostic
methods to try in each context. The frozen editor keeps its initial
method probabilities. Both editors respond to current feedback, start from the same skill library, and share the same proposal budget, validation test, and selection rule. Their subsequent library trajectories, however, may differ.

A central difficulty is that historical editing outcomes determine both what the editor learns and which skill library it inherits. The inherited library, in turn, affects future feedback and the opportunities to exploit past experience. This dependence complicates the comparison of the two evolving systems. We develop a conditional exchange argument that preserves the inherited library trajectory and its feedback while comparing historical method credit. This allows us to relate the information obtained from an earlier comparison to the value of acting on it when the same feedback context recurs.

\begin{figure}[!ht]
\centering
\begingroup%
\definecolor{roadink}{HTML}{182735}%
\definecolor{roadgray}{HTML}{415565}%
\definecolor{roadblue}{HTML}{1B4F80}%
\definecolor{roadteal}{HTML}{006453}%
\definecolor{roadpale}{HTML}{EDF4FB}%
\definecolor{roadmint}{HTML}{E7F5F0}%
\newcommand{\rmhead}[1]{{\bfseries #1}}%
\newcommand{\rmcite}[1]{{\color{roadgray}\fontsize{9.3}{11}\selectfont #1}}%
\begin{tikzpicture}[
 x=.96pt,y=-1pt,
 every node/.style={align=center,inner sep=0pt,outer sep=0pt,
   font=\sffamily\fontsize{10}{11.8}\selectfont,text=roadink},
 box/.style={draw=roadblue!78,line width=.65pt,rounded corners=3pt,
   fill=white,minimum width=106.56pt},
 ed/.style={box,draw=roadteal!80,minimum width=92.16pt},
 wire/.style={line width=.73pt,line join=round,draw=roadgray},
 arr/.style={wire,-{Latex[length=4.7pt,width=4.2pt]},shorten >=.8pt},
 run/.style={arr,draw=roadblue}, learn/.style={arr,draw=roadteal},
 heading/.style={font=\sffamily\bfseries\fontsize{12}{14}\selectfont}
]
\node[box,draw=roadgray!80,fill=roadgray!4,minimum width=430.08pt,minimum height=36pt]
 (root) at (224,18)
 {{\fontsize{11.5}{13}\selectfont\bfseries Online and frozen editors with the same proposal budget}\\[2pt]
 Same initial skill library, validation test, and selection rule};
\draw[wire] (224,36) -- (224,44);
\draw[arr] (224,44) -| (116,54);
\draw[arr] (224,44) -| (347,54);
\node[heading,text=roadblue] at (116,63) {I.\enspace Run-level performance};
\node[heading,text=roadteal] at (347,63) {II.\enspace Editor-level ability};
\node at (116,78) {Compare the two evolving libraries};
\node at (347,78) {Fix the library $K$ and feedback $h$};
\draw[roadgray!30,line width=.5pt] (239,57)--(239,296);
\node[box,minimum width=222.72pt,minimum height=38pt] (swap) at (116,109)
 {\rmhead{Conditional exchange}\enspace\rmcite{(Lemma~\ref{l:swap})}\\[2pt]
 Historical credit given the inherited trajectory};
\node[ed,minimum height=38pt] (credit) at (294,109)
 {\rmhead{Method credit}\\[2pt]\rmcite{Theorem~\ref{t:drift}}};
\node[ed,minimum height=38pt] (dom) at (400,109)
 {\rmhead{Endpoint order}\\[2pt]\rmcite{Lemma~\ref{l:methods}}};
\node[box,minimum height=45pt] (finite) at (55.5,168)
 {\rmhead{Finite-step bounds}\\\rmhead{on utility and time}\\[2pt]\rmcite{Theorems~\ref{t:performance}--\ref{t:time}}};
\node[box,minimum height=45pt] (deadline) at (176.5,168)
 {\rmhead{Success probability}\\\rmhead{by a deadline}\\[2pt]\rmcite{Theorem~\ref{t:deadline}}};
\node[ed,minimum height=45pt] (weight) at (294,168)
 {\rmhead{Weight}\\\rmhead{concentration}\\[2pt]\rmcite{Theorem~\ref{t:concentration}}};
\node[ed,minimum height=45pt] (bound) at (400,168)
 {\rmhead{One-round}\\\rmhead{gain bound}\\[2pt]\rmcite{Theorem~\ref{t:common-target}}};
\draw[wire,roadblue] (swap.south) -- (116,136);
\draw[run] (116,136) -| (finite.north);
\draw[run] (116,136) -| (deadline.north);
\draw[learn] (credit.south) -- (weight.north);
\draw[learn] (dom.south) -- (bound.north);
\node[box,fill=roadpale,minimum height=99pt] (strict) at (55.5,257)
 {\textcolor{roadblue}{\rmhead{Strict gain criteria}}\\[3pt]
  \rmcite{Theorems~\ref{c:full}--\ref{t:full-time}}\\[8pt]
  Higher expected\\terminal utility\\[6pt]
  Shorter expected\\capped hitting time};
\node[box,minimum height=43pt] (order) at (176.5,229)
 {\rmhead{Hitting-time order}\\[1pt]
  $T_{\mathrm{on}}(u)\preceq_{\mathrm{st}}T_{\mathrm{fr}}(u)$\\[1pt]
  \rmcite{Corollary~\ref{c:hit-order}}};
\node[box,fill=roadpale,minimum height=43pt] (budget) at (176.5,285)
 {\textcolor{roadblue}{\rmhead{Proposal budget}}\\[1pt]
  $B_{\mathrm{on}}(u,\delta)\le B_{\mathrm{fr}}(u,\delta)$\\[1pt]
  \rmcite{Corollary~\ref{c:hit-budget}}};
\draw[run] (finite.south) -- (strict.north);
\draw[run] (deadline.south) -- (order.north);
\draw[run] (order.south) -- (budget.north);
\node[ed,fill=roadmint,minimum width=193.92pt,minimum height=99pt] (gain) at (347,257)
 {\textcolor{roadteal}{\rmhead{Strict gain on a common target}}\\[3pt]
  \rmcite{Corollary~\ref{c:common-target}}\\[8pt]
  With high probability, if $g^\star(K,h)>0$ and\\
  enough informative comparisons occur,\\[5pt]
  $A_{K,h}(p_t(\cdot\mid z))>A_{K,h}(p_0)$};
\draw[wire,roadteal] (weight.south) -- (294,198) -- (400,198) -- (bound.south);
\draw[learn] (347,198) -- (gain.north);
\end{tikzpicture}%
\endgroup
\caption{Roadmap of the main results.}
\label{fig:roadmap}
\end{figure}
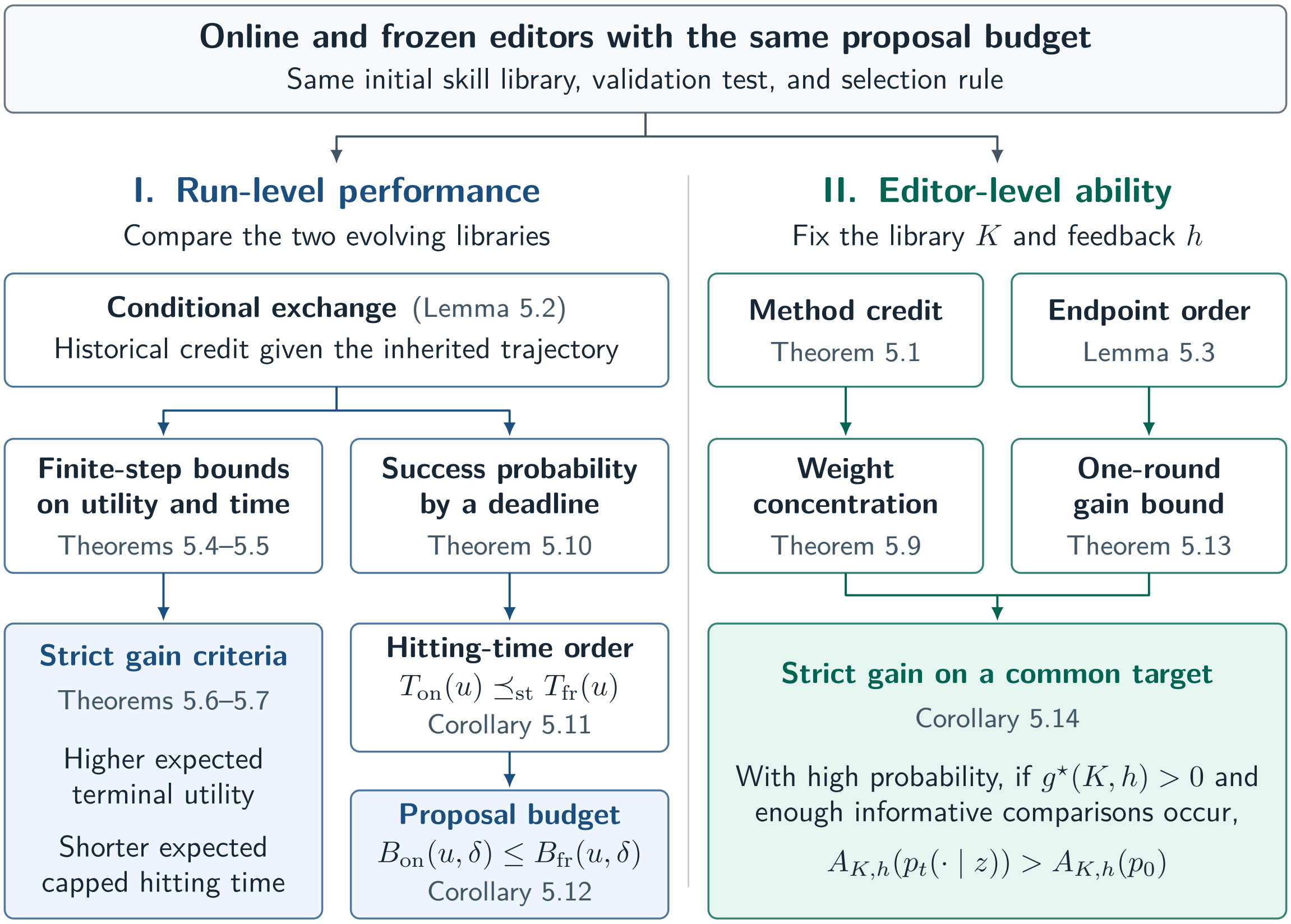

Our theoretical framework distinguishes between improvements in the evolutionary process and improvements in the editor itself. At the run level, we characterize when learning from historical editing experience leads to higher terminal utility, earlier attainment of a utility target, and reduced proposal budgets. At the editor level, we establish concentration of the learned editing policy under informative comparisons and quantify its improvement on identical library and feedback inputs. These two guarantees address distinct questions and hold under different learning-rate conditions.  Figure~\ref{fig:roadmap} summarizes the main theoretical results and their logical relationships.

\hhead{Our Contributions}

\begin{enumerate}
\setlength{\itemsep}{.3\baselineskip}
\setlength{\parsep}{0pt}

\item \textbf{When learning to improve pays off.}
We establish necessary and sufficient conditions for editor learning to strictly outperform a frozen editing policy under a matched proposal budget. Under the stated ordering, monotonicity, and common support assumptions, full ranking, and sufficiently small positive learning rates, we characterize strict gains separately for expected terminal reference utility, expected capped hitting time, and the probability of reaching a prescribed target by a deadline.

\item \textbf{How historical experience creates future gains.}
We develop a conditional exchange argument that accounts for the dependence between historical method credit and the inherited library trajectory. The resulting first-variation formula identifies three jointly necessary factors for strict improvement in the stated regime: informative historical comparisons, recurrence of the corresponding feedback context, and positive continuation value from exploiting the acquired information. A separate relabeling argument establishes equality of the corresponding performance measures at every finite learning-rate scale when the joint event has probability zero under the frozen policy.

\item \textbf{When learning saves proposals.}
We establish stochastic ordering of capped hitting times and characterize when editor learning reduces the proposal budget required to attain a prescribed success probability. Our finite-step bounds quantify the effects of the learning rate, evolution horizon, ranking errors, and credit estimation errors. We also derive an explicit sufficient step-size bound for the full-ranking comparison.

\item \textbf{When editors become better at improving.}
We establish high-probability concentration of the editor's internal weights on the highest-ranked diagnostic method as informative comparisons accumulate. We further quantify the expected gain from a fresh editing round on identical library and feedback inputs. Together, these results yield a strict common-target improvement guarantee when sufficiently many informative comparisons occur and the highest-ranked method offers a positive advantage over the initial policy.

\end{enumerate}

\section{Related work}\label{s:related}

\hhead{Self-improvement and editor evaluation}
Theories of self-modification study changes to learning
rules~\cite{principles,selfmod}, provably beneficial
rewrites~\cite{godel} and modifications of utility
functions~\cite{ever}. Generalized Agent Iteration distinguishes
which components an agent can modify from how its performance
is evaluated~\cite{iteration}. Other theoretical work studies
the evolution of population fitness~\cite{harris} and the roles
of self-verification and curricula in post-training~\cite{sharpen,theory}.
At the skill level, Skill$^{\infty}$ allows agents to revise
the procedure used to optimize their skills~\cite{infinite}.
We study the joint evolution of a skill library and a
context-dependent editing policy over a fixed family of
diagnostic methods. The base model, update rule and evaluator
remain fixed.

Chen et al.~\cite{audit} distinguish two ways of evaluating
whether an improvement procedure has itself improved.
The Darwin G\"odel Machine experiments include a baseline in
which the initial editor continues to modify evolving
targets~\cite{dgmpub}. Similarly, MetaSkill-Evolve compares
its full system with a variant that freezes the slower loop
responsible for updating meta-skills~\cite{meta}.
Surina et al.~\cite{waiting} evaluate initial and evolved
editors on identical targets and find that validation gains
do not consistently translate into better edits.
A better final library need not imply a better editor. We therefore evaluate the editor in two complementary ways: cumulative performance along the trajectories induced by different editing policies, and fresh editing performance on identical library and feedback inputs. The former measures the value of learning over a finite evolutionary run, whereas the latter isolates improvement in the editing policy itself.
The paper differs from standard single-trajectory regret analyses because editing decisions change the future library and the opportunities for reuse of learned credit. The conditional exchange argument, rather than multiplicative weights in isolation, is the central distinction to highlight.

\hhead{Adaptive operator selection}
Dynamic algorithm configuration adapts algorithm parameters
to the current search state~\cite{dac}.
On \textsc{LeadingOnes}, Lissovoi et al.~\cite{hyperheur}
analyze the expected time for selection hyper-heuristics to
reach a prescribed target. Adapting the learning period can
attain the optimal leading term of the expected runtime
among the allowed neighborhood choices~\cite{adaptivehh}.
On \textsc{OneMax}, Doerr, Doerr and Yang~\cite{fixedbudget}
compare a fitness-dependent mutation rule with randomized
local search under a fixed iteration budget.
Our diagnostic methods play the role of search operators.
Both editors respond to current feedback and share the same
proposal, validation and selection protocol.
We characterize when updating the operator selection
probabilities from historical comparisons yields a strict
expected gain over retaining their initial values.

\hhead{Online meta-learning and policy regret}
Finn et al.~\cite{online} study regret relative to the best
initialization in hindsight, allowing task-specific adaptation
for both the learner and the comparator.
In bandit algorithm selection, CORRAL competes with the best
base algorithm run in isolation~\cite{corralling}.
Our comparator is a prescribed editor that retains its
initial method probabilities. As in policy
regret~\cite{policyregret}, the comparison accounts for the
history induced by each policy.
Since editing decisions influence future libraries and the
recurrence of feedback contexts, a regret bound on method
rewards along a single realized trajectory does not directly
determine the ordering of the two editors' terminal utilities
or hitting times.

\hhead{Policy improvement}
The performance difference lemma expresses the gain from a
policy change in terms of baseline advantages at states
visited by the new policy~\cite{cpi,finitepdl}.
Trust region analyses further control the effect of changes
in state visitation~\cite{trpo}.
Related work in meta-reinforcement learning studies how
actions taken before adaptation affect subsequent
performance~\cite{promp}.

Our analysis uses the finite-horizon performance difference
identity with the frozen editor as the baseline.
The central difficulty is that the editor updates its method
preferences using historical diagnostic scores, while the
value of a method choice depends on the library encountered
later. These scores also influence which libraries are
inherited, creating a dependence between historical learning
signals and future decision opportunities.
We develop a conditional exchange argument that controls
expected historical method credit given the inherited
libraries and feedback. Combined with an analysis of
continuation values and a common-support argument, this
yields a trajectory-dependent necessary and sufficient
condition for strict improvement over the frozen editor
for each performance objective, under our structural
assumptions, full ranking and sufficiently small positive
learning rates.

\hhead{Validation and adaptive reuse}
VALVE uses a common holdout to derive a high-probability
lower bound on the population performance difference between
the final libraries obtained with and without a validation
gate~\cite[Theorem~4]{valve}.
We keep the validation and selection rules fixed and vary
whether the editor learns.
Wang~\cite[Theorem~4.1]{kinetic} bounds the expected time to
reach a validation target. Separate upper bounds on expected
hitting times do not, in general, determine their ordering.
We directly bound the difference in expected capped hitting
times between the two editors.

Restricting feedback can preserve the statistical validity
of a reused holdout~\cite{adaptive}.
REUSE controls false promotions when the proposer receives
information about an independent evaluation set only through
promotion decisions~\cite{benchmark}.
In our setting, the ranking batch provides numerical scores
even for diagnostic proposals that are not selected.
We compare the editors conditional on a fixed reference
panel of tasks and execution seeds and separately control
the discrepancy between reference and population utility
through a uniform deviation bound over the feasible class
of skill libraries.

\section{Model and learning rule}\label{s:setup}

In each round the editor chooses diagnostic methods, proposes edits
and selects a library for the next round. The online editor updates the method
weights for the feedback context identified at the start of the round. The frozen editor uses the same procedure with fixed
probabilities. Both editors can adapt their edits to the current
library and its execution traces.

\subsection{Skill libraries and utility}\label{s:population}

A task $X$ has law $\mathcal D$. Fix the base model, executor, retrieval
and composition rules, tokenizer and utility weights. Skills are finite
strings over a finite vocabulary. Write $\operatorname{TokLen}$ for token
length. For positive integers $L,T_{\mathrm{tok}}$, the feasible collection is
\[
 \K=\{K: K\text{ is a set of skills},\ |K|\le L,\
        \operatorname{TokLen}(\xi)\le T_{\mathrm{tok}}\text{ for all }\xi\in K\}.
\]
We score the whole library so that skills can interact during execution.

\begin{definition}[Task performance and costs]\label{d:cost}
Fix $B_{\mathrm{exec}}>0$ and $B_{\mathrm{store}}=LT_{\mathrm{tok}}$.
On task $x$ with library $K$ and execution randomness $\zeta$, the agent
earns $q^{\rm task}(x;K,\zeta)\in[0,1]$ and uses
$n^{\mathrm{exec}}(x;K,\zeta)\in[0,B_{\mathrm{exec}}]$ tokens.
For $\alpha,\mu\ge0$ and
$\operatorname{TokLen}(K)=\sum_{\xi\in K}\operatorname{TokLen}(\xi)$,
define performance net of execution costs and the storage charge by
\begin{equation}\label{eq:cost}
 y(x,K)=\E_\zeta\!\left[q^{\rm task}(x;K,\zeta)
 -\alpha\frac{n^{\mathrm{exec}}(x;K,\zeta)}{B_{\mathrm{exec}}}\right],
 \qquad c_{\rm store}(K)=\mu\frac{\operatorname{TokLen}(K)}{B_{\mathrm{store}}}.
\end{equation}
\end{definition}
Task and population utilities are
\begin{equation}\label{eq:population}
 j(x,K)=y(x,K)-c_{\rm store}(K),\qquad J(K)=\E_{X\sim\mathcal D}[j(X,K)].
\end{equation}
For the capacity comparison, extend the evaluator to all finite libraries
of finite strings with both normalizations fixed. Let $J^\star$ be the
supremum of $J$ there. All runs stay in the finite set of feasible libraries $\K$.

\hhead{Reference utility}
The reference sample $D_n=(X_1,\ldots,X_n)$ consists of $n\ge2$
independent tasks drawn from $\mathcal D$. For each index $i$, the
evaluator draws a seed from the law of $\zeta$, independently of the
tasks and other seeds, and reuses it across libraries, rounds, proposals and runs. The task, seed
and library determine the trace, score $q_i^{\rm task}(K)$ and token count
$n_i^{\mathrm{exec}}(K)$. Define
\begin{equation}\label{eq:emp}
 j_i(K)=q_i^{\rm task}(K)-\alpha\frac{n_i^{\mathrm{exec}}(K)}{B_{\mathrm{exec}}}-c_{\rm store}(K),
 \qquad \J(K)=\frac1n\sum_{i=1}^n j_i(K).
\end{equation}
For fixed $K\in\K$, we have $\E[j_i(K)\mid X_i]=j(X_i,K)$ and
$j_i(K)\in[-\alpha-\mu,1]$. Thus $R_{\rm span}=1+\alpha+\mu$ bounds the absolute
difference between any two batch scores. Write
\begin{equation}\label{eq:optima}
 \bar K\in\arg\max_{K\in\K}J(K),\qquad
 \mathcal K_n^\star=\arg\max_{K\in\K}\J(K),\qquad
 \J^\star=\max_{K\in\K}\J(K).
\end{equation}
The paired differences and reference gain from replacing $K$ by $K'$ are
\begin{equation}\label{eq:paired-gain}
 d_i(K,K')=j_i(K')-j_i(K),\qquad
 \Delta_n(K,K')=\frac1n\sum_{i=1}^n d_i(K,K')=\J(K')-\J(K).
\end{equation}

Unless we study the sampling error of $\J$, probabilities and
expectations condition on $D_n$ and the stored seeds. Write $[m]=\{1,\ldots,m\}$
and $[x]_+=\max\{x,0\}$ for positive integers $m$ and real $x$, respectively.
The indicator of an event $A$ is $\ind\{A\}$. We use natural logarithms and write $A^c$ for the complement of $A$.
Each batch is a uniform subset of $[n]$ of the specified size.
Independent batches may overlap.

\subsection{Diagnostic methods and feedback contexts}\label{s:editor}

Fix an initial library $K^{(0)}\in\K$ and an integer horizon of $H\ge2$ rounds.
Write $K^{(b)}$ for the library inherited after $b$ rounds, $0\le b\le H$.
The history $\mathcal F_b$ is the $\sigma$-field generated by the reference tasks and seeds,
$K^{(0)}$, all previous observations and decisions, and the current
internal weight table and its induced sampling table. For $b<H$ it precedes the execution batch of round $b$.

At the start of round $b$, draw a fresh execution batch $I_b^{\rm run}$
of fixed size $1\le n_{\rm run}<n$ and execute its tasks with $K^{(b)}$.
Each task starts with an empty trace recording skill calls, arguments,
outcomes (including timeouts) and costs. The traces in index order form the feedback $h_b$, shared
by all proposals in the round. A feedback record describes this execution
batch, whereas $\mathcal F_b$ records the history preceding it.

\hhead{Edit scripts}
Let $\mathcal T(K)$ consist of nonempty finite scripts
$\tau=(\tau_1,\ldots,\tau_\ell)$ of insertions, deletions, rewrites
or merges. Each instruction must be defined and preserve feasibility.
One edit may contain several instructions. Only the final library is submitted for validation,
\begin{equation}\label{eq:script}
 \candidate=S(K,\tau),\qquad \tau\in\mathcal T(K),
\end{equation}
where $S$ applies the instructions in order.

\begin{definition}[Diagnostic method]\label{d:method}
A diagnostic method specifies how to inspect execution feedback and propose a repair to a skill library. Each method
$m$ in a fixed set $\methods=[D]$, $D\ge2$, induces a probability kernel
$\kappa_m(\cdot\mid K,h)$ on $\mathcal T(K)$ given library $K$ and feedback $h$.
\end{definition}

For example, after a failed call one method might inspect the skill's
description and revise its stated preconditions. Another might replay
the call and repair the skill's implementation. The editor learns how
often to choose each method. The kernels themselves stay fixed.

\begin{definition}[Feedback context]\label{d:context}
Let $\mathcal X_{\rm fb}$ denote the space of execution records.
A fixed map $\phi:\mathcal X_{\rm fb}\to\mathcal Z$ with finite image
$\mathcal Z$ assigns context $z_b=\phi(h_b)$ to round $b$.
Records $h_r$ and $h_b$ share a row of method weights exactly when
$\phi(h_r)=\phi(h_b)$.
\end{definition}

Two batches can contain different tasks yet reveal the same failure.
For instance, choose $d\ge1$ tests $\phi_i:\mathcal X_{\rm fb}\to\{0,1\}$ and return the vector
$\phi(h)=(\phi_1(h),\ldots,\phi_d(h))$. A test might flag a failed call,
a repeated call with identical arguments, or a timeout anywhere in the
batch. This rule yields at most $2^d$ contexts and requires no comparison
with previous records. Finer partitions can make return visits rare.
Coarser ones can combine problems that favor different methods, violating
the within-context ordering in Assumption~\ref{as:lr}.

\hhead{Method choice}
For each context $z\in\mathcal Z$ the editor stores normalized weights
$q_b(\cdot\mid z)$ and samples from $p_b(\cdot\mid z)$. Write
$\mathcal Q_b=(q_b(\cdot\mid z))_{z\in\mathcal Z}$ and
$\mathcal P_b=(p_b(\cdot\mid z))_{z\in\mathcal Z}$.
Fix a method exploration rate $0<\epsmix<1$ for the run and put
$\mwshare=1-\epsmix$. For $m\in\methods$ define
\begin{equation}\label{eq:outer-mix}
 q_0(m\mid z)=p_0(m)=1/D,\qquad
 p_b(m\mid z)=\mwshare q_b(m\mid z)+\epsmix p_0(m).
\end{equation}
An unvisited row equals the uniform prior and can be allocated on first use.
Write $p_*=1/D$ for the smallest initial mass. For $z_b=\phi(h_b)$ set
\begin{equation}\label{eq:class}
 \nu_b=q_b(\cdot\mid z_b),\qquad \pi_b=p_b(\cdot\mid z_b),\qquad
 \pi_{b,\min}=\min_{m\in\methods}\pi_b(m)\ge\underline p
 :=\epsmix p_* .
\end{equation}
An update to this row directly affects future method draws only upon
a return to this context. Section~\ref{s:batch} characterizes when
such a return translates into a strict performance gain. Appendix~\ref{a:context} extends the finite-budget comparisons
to context-dependent initial distributions with full support.

\subsection{Paired proposals and library evolution}\label{s:gate}

\begin{table}[!htb]
\centering
\caption{The three batches used in round $b$. Each draw is shared by all pairs.}
\label{tab:batches}
\small
\renewcommand{\arraystretch}{1.18}
\begin{tabularx}{\linewidth}{@{}lll>{\raggedright\arraybackslash}X@{}}
\toprule
Stage & Batch & Size & Decision or output\\
\midrule
Execution & $I_b^{\rm run}$ & $n_{\rm run}$ & Record $h_b$ and identify the context.\\
Validation & $I_b^{\rm val}$ & $n_{\rm val}$ & Accept each edit or revert to the current library.\\
Ranking & $\Iend$ & $s=n_{\rm rank}$ & Select the next library and score diagnostic edits for learning.\\
\bottomrule
\end{tabularx}
\end{table}

The batches in Table~\ref{tab:batches} are independent of one another
and of prior rounds. Their sizes are fixed throughout the run.
Each batch is revealed only at its stage. Overlap is allowed.

\hhead{Paired proposals}
Fix $N\ge2$. Given $K=K^{(b)}$ and $h=h_b$, draw one method label for
each pair $g\in[N]$ with replacement, using fresh randomness independent of the batches.
\begin{equation}\label{eq:method}
 \boldsymbol M_b=(M_{b,1},\ldots,M_{b,N}),\qquad
 \boldsymbol M_b\mid\mathcal F_b,I_b^{\rm run}\ \sim\ \pi_b^{\otimes N}.
\end{equation}
For $m=M_{b,g}$, draw the following scripts independently given the input and label.
\begin{equation}\label{eq:mix}
\begin{aligned}
 \tau_{b,g}^{\mathrm{diag}}&\sim\kappa_m(\cdot\mid K,h),\\
 \tau_{b,g}^{\mathrm{mix}}&\sim\lambda\kappa_m(\cdot\mid K,h)
              +(1-\lambda)P_{\rm exp}(\cdot\mid K).
\end{aligned}
\end{equation}
Here $0<\lambda<1$ and $P_{\rm exp}$ is a fixed exploration law on
$\mathcal T(K)$. Each mixed draw uses an independent branch coin.
Each script produces one proposal $S(K,\tau_{b,g}^a)$ for
$a\in\{\mathrm{diag},\mathrm{mix}\}$. Both types compete for inheritance
after validation. Only diagnostic proposals provide credit, since
their scripts always come from the assigned method.
For $A\subseteq\K$, the exploration kernel is
\begin{equation}\label{eq:exploration-law}
 \Rker(K,A)=\sum_{\tau\in\mathcal T(K):\, S(K,\tau)\in A}
 P_{\rm exp}(\tau\mid K).
\end{equation}
For full exploration coverage in Section~\ref{s:stall}, require
\begin{equation}\label{eq:design}
 \Rker(K,\{K'\})>0\qquad(K,K'\in\K,\ K'\ne K).
\end{equation}
This is feasible by deleting $K\setminus K'$ before inserting $K'\setminus K$
and assigning positive mass to each target script.

\hhead{Validation}
Allocate a per-run error budget $\dval\in(0,1)$ across all proposals,
\begin{equation}\label{eq:allocation}
 \dprop=\frac{\dval}{2HN}.
\end{equation}
Let $\mathcal H_b=\sigma(\mathcal F_b,I_b^{\rm run},h_b,z_b,\boldsymbol M_b)$ be the history before proposing edits. Given this history,
draw the branch coins and scripts independently across proposals
as in \eqref{eq:mix}. Adjoining these draws and the proposals gives
$\mathcal H_b^+$. Only then draw the shared validation batch
$I_b^{\rm val}$ independently of $\mathcal H_b^+$, with fixed size
$1\le n_{\rm val}<n$. For $(g,a)\in[N]\times\{\mathrm{diag},\mathrm{mix}\}$,
suppress its indices and write $K_{\rm end}=K_{b,g}^a$ for its endpoint.
Abbreviate $d_i=d_i(K,\candidate)$ and
$\Delta=\Delta_n(K,\candidate)$. The batch estimate is
$\widehat\Delta=n_{\rm val}^{-1}\sum_{i\in I_b^{\rm val}}d_i$. Accept when the lower
confidence bound is positive,
\begin{equation}\label{eq:gain-bound}
 r_{\rm val}=(1+\alpha)\sqrt{\frac{2\log(1/\dprop)}{n_{\rm val}}},\qquad
 \underline\Delta=\widehat\Delta-r_{\rm val},\qquad
 C=\ind\{\underline\Delta>0\}.
\end{equation}
The proposal endpoint and its deployed reference gain are
\begin{equation}\label{eq:gate}
 K_{\rm end}=
 \begin{cases}
  \candidate,&C=1,\\
  K,&C=0,
 \end{cases}
 \qquad \Gain=\J(K_{\rm end})-\J(K).
\end{equation}
A false acceptance has $C=1$ and $\Delta\le0$.
Only the analysis uses $\Gain$. Appendix~\ref{a:product} gives a
test for sparse edits.

\hhead{Shared randomness}
Call the pair of execution and validation batches $W_b=(I_b^{\rm run},I_b^{\rm val})$ the schedule of round $b$ and write $w$ for a realization.
Given $\mathcal F_b,W_b$, the feedback is fixed and the label law is
$\pi_b^{\otimes N}$. Conditional also on the labels, proposals use independent
private randomness, and the validation decision for each script is deterministic.
Thus the pairs of endpoints are conditionally i.i.d.\ given $\mathcal F_b,W_b$.

\hhead{Inheritance}
Let $\mathcal C_b=\sigma(\mathcal H_b^+,W_b)$ be the history through
validation in round $b$, so
$\mathcal F_b\subseteq\mathcal H_b\subseteq\mathcal H_b^+
\subseteq\mathcal C_b\subseteq\mathcal F_{b+1}$.

Index the endpoints in two blocks. Let $K^{\rm idx}_{b,g}=K_{b,g}^{\mathrm{diag}}$ and $K^{\rm idx}_{b,N+g}=K_{b,g}^{\mathrm{mix}}$
for $g\in[N]$. The set of distinct endpoints is
$\mathcal L_b=\{K^{\rm idx}_{b,i}:i\in[2N]\}$. Draw the ranking batch $\Iend$
of size $1\le s\le n$ independently of $\mathcal C_b$. For a score
function $f$ define
\begin{equation}\label{eq:inherit}
\begin{aligned}
 \widehat J_{b,s}(K)&=\frac1s\sum_{i\in\Iend}j_i(K),&
 i_b(f)&=\min\arg\max_{i\in[2N]}f(K^{\rm idx}_{b,i}),\\
 K^{(b+1)}&=K^{\rm idx}_{b,i_b(\widehat J_{b,s})},&
 K_b^\star&=K^{\rm idx}_{b,i_b(\J)} .
\end{aligned}
\end{equation}
The smallest index wins a tie, so a diagnostic endpoint has priority
over a tied mixed endpoint. Only the listed endpoints compete.
The inherited library agrees with the reference winner $K_b^\star$ at $s=n$.

\subsection{Context-dependent editor learning}\label{s:learning}

\hhead{Credit from diagnostic proposals}
Only diagnostic endpoints train the editor. Their reference and observed returns are
\begin{equation}\label{eq:observed}
 R_g=\J(K_{b,g}^{\mathrm{diag}})-\J(K^{(b)}),\qquad
 \widehat R_g=\widehat J_{b,s}(K_{b,g}^{\mathrm{diag}})-\widehat J_{b,s}(K^{(b)}).
\end{equation}
Write $R=(R_g)_{g=1}^N$ and $\widehat R=(\widehat R_g)_{g=1}^N$. For $x\in\mathbb R^N$ write $\bar x=N^{-1}\sum_g x_g$ and
$\operatorname{sd}(x)^2=N^{-1}\sum_g(x_g-\bar x)^2$.
With the round index suppressed, define
\begin{equation}\label{eq:credit}
\begin{aligned}
 \widehat{\widetilde A}_g&=
 \begin{cases}
 (\widehat R_g-\overline{\widehat R})/\operatorname{sd}(\widehat R),
 &\operatorname{sd}(\widehat R)>0,\\
 0,&\text{otherwise},
 \end{cases}\\
 \widehat\Gamma_b(m)&=\frac1N\sum_{g=1}^N
 \ind\{M_{b,g}=m\}\widehat{\widetilde A}_g .
\end{aligned}
\end{equation}
The leave-one-out (LOO) advantage~\cite{rloo}
$A_g(x)=x_g-\frac1{N-1}\sum_{j\ne g}x_j=\frac{N}{N-1}(x_g-\bar x)$
gives exactly the same standardized signal. Credit is invariant to a common shift or positive rescaling of returns,
so the starting score need not be evaluated. Equal returns give zero credit.
Write $\sigma_{A,b}=\operatorname{sd}(A(R))$ and
$\widehat\sigma_{A,b}=\operatorname{sd}(A(\widehat R))$ for the
unnormalized LOO scales, with $A(x)=(A_g(x))_{g=1}^N$ and $\widehat A_g=A_g(\widehat R)$.
Dropping hats gives the reference quantities $\widetilde A_g,\Gamma_b$
computed from $R$. We restore the round index in comparisons across rounds, as in $R_{b,g}$ and $\widetilde A_{b,g}$.

\hhead{Multiplicative weights}
Take deterministic finite $\eta_b\ge0$ with $\eta_{H-1}=0$ throughout. The last update
would have no opportunity to affect the comparison.
Only the active row of the online editor changes. With
$\nu_b^+=q_{b+1}(\cdot\mid z_b)$ and $\pi_b^+=p_{b+1}(\cdot\mid z_b)$,
we use a multiplicative weights update~\cite{mwu} with
inverse-probability weighting~\cite{expthree},
\begin{equation}\label{eq:editor-update}
 \widehat g_b(m)=\frac{\widehat\Gamma_b(m)}{\pi_b(m)},\qquad
 \nu_b^+(m)=\frac{\nu_b(m)\exp\{\eta_b\widehat g_b(m)\}}
 {\sum_{\ell=1}^D \nu_b(\ell)\exp\{\eta_b\widehat g_b(\ell)\}},\qquad
 \pi_b^+=\mwshare\nu_b^++\epsmix p_0 .
\end{equation}
The denominator in $\widehat g_b$ is the actual sampling probability.
Here the weighted quantity is a normalized comparison within a group.
All diagnostic scores enter, including those of losing proposals.
At the next visit the stored weights are $\nu_b^+$ and the
sampling law is $\pi_b^+$. For $z\ne z_b$ both rows are unchanged.
The next state is $(K^{(b+1)},\mathcal Q_{b+1})$.
Method exploration in \eqref{eq:outer-mix} is separate from exploration
within a mixed proposal in \eqref{eq:mix}.

Algorithm~\ref{alg:round} tracks both evolving objects.
Algorithm~\ref{alg:update} learns from all diagnostic results, including
those that lose the ranking. An unsampled method receives zero log-weight
increment, though normalization can change its probability.

\begin{algorithm}[!htb]
\caption{Joint evolution of skill libraries and editors}\label{alg:round}
\small
\begin{algorithmic}[1]
\Require $K^{(0)}$, editor type, $H,N$, batch sizes, $\dval,\epsmix,\lambda$, steps $(\eta_b)_{b=0}^{H-1}$
\State Set $\mathcal Q_0$ to the uniform prior in every context (allocate rows on first use).
\For{$b=0,\ldots,H-1$}
  \State Draw $I_b^{\rm run}$ and execute $K^{(b)}$ on it to obtain $h_b$. Set $z_b=\phi(h_b)$.
  \State Read $\nu_b$ from $\mathcal Q_b$ and form $\pi_b$ by \eqref{eq:outer-mix}.
  \State Sample $N$ labels from $\pi_b$ by \eqref{eq:method}.
  \ForAll{$g\in[N]$ in parallel}
    \State Draw both scripts by \eqref{eq:mix} and apply each to $K^{(b)}$ by \eqref{eq:script}.
  \EndFor
  \State Draw $I_b^{\rm val}$ and validate all $2N$ proposals by \eqref{eq:gain-bound}--\eqref{eq:gate}.
  \State Draw $\Iend$ and inherit the highest-scoring endpoint by \eqref{eq:inherit}.
  \State Set $\mathcal Q_{b+1}\gets\mathcal Q_b$.
  \If{the editor is online and $\eta_b>0$}
    \State Use the diagnostic scores on $\Iend$ as $\widehat R$ up to a common shift.
    \State Replace row $z_b$ of $\mathcal Q_{b+1}$ with the result of Algorithm~\ref{alg:update}.
  \EndIf
\EndFor
\State \Return $K^{(H)},\mathcal Q_H$
\end{algorithmic}
\end{algorithm}

\begin{algorithm}[!htb]
\caption{Context-dependent update of the active editor row}\label{alg:update}
\small
\begin{algorithmic}[1]
\Require Active weights $\nu_b$, sampling probabilities $\pi_b$, labels $\boldsymbol M_b$, diagnostic returns $\widehat R$, step $\eta_b$
\If{$\operatorname{sd}(\widehat R)=0$}
  \State \Return $\nu_b$
\EndIf
\State Standardize $\widehat R$ and aggregate credit by label using \eqref{eq:credit}.
\For{$m\in\methods$}
  \State $\widehat g_b(m)\gets\widehat\Gamma_b(m)/\pi_b(m)$
  \State $u_m\gets\log\nu_b(m)+\eta_b\widehat g_b(m)$
\EndFor
\State $u_{\max}\gets\max_m u_m$
\State \Return $\big(\exp(u_m-u_{\max})/\sum_\ell\exp(u_\ell-u_{\max})\big)_{m=1}^D$
\end{algorithmic}
\end{algorithm}

\subsection{Online and frozen editors}\label{s:comparison}

The online editor uses \eqref{eq:editor-update}. The frozen editor
keeps $q_b(\cdot\mid z)=p_b(\cdot\mid z)=p_0$ in every context. Both start from $K^{(0)}$ and use the same
classifier $\phi$,
$p_0,H,N,\epsmix,\lambda$, script laws, batch sizes, validation rule and
tie order. The two runs may be independent. Each
makes $2HN$ proposals and uses at most $2HNs$ task--library evaluations
for ranking before caching. Token use and training costs can differ.

For $e\in\{\fon,\ffr\}$ write $\Pr_e,\E_e$ for probability and expectation
under the online ($\fon$) or frozen ($\ffr$) editor given the common initial library and fixed reference pool.
Use $K_e^{(b)}$ for the library in run $e$ and omit $e$ when
the law is clear. The set of reference utility levels and its range are
\[
 \levels=\{\J(K):K\in\K\},\qquad
 \Jrange=\J^\star-\min\levels .
\]
For $\J(K^{(0)})<u\le\J^\star$, the first hitting time is
\begin{equation}\label{eq:time}
 T_e(u)=\min\big(\{0\le r\le H:\J(K_e^{(r)})\ge u\}\cup\{H+1\}\big).
\end{equation}
We compare $\E_e[\J(K_e^{(H)})]$ and $\E_e[T_e(u)]$.
An earlier hit counts even if utility later falls. A miss has value $H+1$. As for $K^{(b)}$, write $T(u)$ when the run is clear.

Section~\ref{s:three-runs} uses a third run with a single proposal per
round to separate the gain from learning from that of selecting among
multiple proposals.

For any table $\mathcal P$, let $\Pr_{K,\mathcal P}$ and $\E_{K,\mathcal P}$
describe one round from $K$. The round first draws the feedback $h$,
then samples labels from the row for $\phi(h)$. A vector $p$ in place
of $\mathcal P$ denotes a table with every row equal to $p$. For a reference utility threshold $v\in\mathbb R$, write
\[
 P^{\rm sel}_{\mathcal P}(K,v)=\Pr_{K,\mathcal P}\{\J(K^{(b+1)})\ge v\},
 \qquad P^{\max}_{p_0}(K,v)=\Pr_{K,p_0}\{\J(K_b^\star)\ge v\}.
\]
Thus $P^{\rm sel}_{p_0}\le P^{\max}_{p_0}$. Only the selected law can
depend on the ranking size $s$. At $s=n$ the two tails coincide.

\subsection{Assumptions and scope}\label{s:assumptions}

Each feedback context $z$ has an ordering $m_z(1),\ldots,m_z(D)$
of the method labels from lower to higher quality. Write $m>_z\ell$
if $m$ ranks above $\ell$ and
$\mathcal M_{z,>j}=\{m_z(j+1),\ldots,m_z(D)\}$ for $1\le j<D$.
The order can vary across contexts but is fixed within each context.
Only the analysis uses these ranks. For a library
$K$ and schedule $w$, write $h(K,w)$ for the initial feedback.
Sections~\ref{s:validation} and~\ref{s:stall} use the sampling and
validation rules independently of these orderings.

\begin{assumption}[Likelihood ratio ordering of diagnostic endpoints]\label{as:lr}
Let $f_m(K'\mid K,w)$ be the probability that a diagnostic proposal
from $K$ ends at $K'$ under method $m$ and schedule $w$.
Set $z=\phi(h(K,w))$. There is a common $\gamma>1$ such that, suppressing $K,w$,
\begin{equation}\label{eq:lr}
 f_m(K')f_\ell(K'')\ge\gamma f_m(K'')f_\ell(K')
 \quad\text{if }m>_z\ell\text{ and }\J(K')>\J(K'')
\end{equation}
for every $K$, every schedule $w$ of positive probability and all $K',K''\in\K$.
\end{assumption}

\begin{assumption}[Order under the frozen editor]\label{as:order}
At least one tail $F\in\{P^{\rm sel}_{p_0},P^{\max}_{p_0}\}$
satisfies, for every $K,K'\in\K$ and every threshold $v$,
\begin{equation}\label{eq:order}
 \J(K)\le\J(K')\quad\Longrightarrow\quad F(K,v)\le F(K',v).
\end{equation}
\end{assumption}
Equal starting utilities thus give identical tails for the chosen law.
If relying on the selected tail, check the condition at each ranking size used.

\begin{assumption}[Common endpoint support]\label{as:support}
Fix $K$ and a schedule $w$ of positive probability. For either
proposal type, the set of endpoint libraries with positive
conditional probability given $K,w$ and the method label is the
same for all labels. The diagnostic and mixed sets may differ.
\end{assumption}

Assumption~\ref{as:lr} controls historical method credit after
conditioning on inheritance (Lemma~\ref{l:swap}). Together with
Assumption~\ref{as:order}, it ensures that moving to a higher-ranked
method cannot decrease the continuation values used in the comparison.
Under full ranking, common support (Assumption~\ref{as:support})
allows us to relabel proposals without changing the inherited path.

\section{Validation and search guarantees for both editors}\label{s:results}

Validation determines which edits survive, and ranking determines
which library is inherited. The guarantees in this section apply to
either editor. They quantify how much progress is possible even when
method probabilities remain fixed.

\subsection{Empirical optimization and population utility}\label{s:objectives}

For $K\in\K$, define the empirical optimality gap and the largest
discrepancy between reference and population utility by
\[
 G(K)=\J^\star-\J(K),\qquad
 \varepsilon_n=\max_{K'\in\K}|\J(K')-J(K')|.
\]
Then
\begin{equation}\label{eq:gap}
 J^\star-J(K)
 \le \underbrace{J^\star-J(\bar K)}_{\text{capacity error}}
    +\underbrace{2\varepsilon_n}_{\text{statistical error bound}}
    +\underbrace{G(K)}_{\text{empirical optimization gap}} .
\end{equation}
With the reference tasks, seeds and capacity fixed, only $G(K)$
on the right changes as the library evolves. Its decrease in round $b$ is
\[
 G(K^{(b)})-G(K^{(b+1)})=\J(K^{(b+1)})-\J(K^{(b)}) .
\]
This identity uses the winner's reference utility because the
ranking score can be optimistic after selection. Appendix~\ref{a:stat}
proves \eqref{eq:gap}, bounds $\varepsilon_n$ and gives the validation
proofs for Section~\ref{s:validation}.

\subsection{Validation, sample complexity and selection}\label{s:validation}

\hhead{Validation errors}
Fix one proposal $\candidate$ from $K=K^{(b)}$. Given $\mathcal H_b^+$,
its reference gain $\Delta$ is fixed. The paired estimate
$\widehat\Delta$ is conditionally unbiased for $\Delta$, though further
conditioning on acceptance can introduce bias. The gap reduction at
this proposal's endpoint is $C\Delta$ (Proposition~\ref{p:paired}).

\begin{proposition}[False acceptance and detection]\label{p:cert}
Under \eqref{eq:gain-bound}, the lower confidence bound satisfies
$\Pr(\Delta\ge\underline\Delta\mid\mathcal H_b^+)\ge1-\dprop$.
In particular,
\begin{equation}\label{eq:false-accept}
 \Pr(C=1,\ \Delta\le0\mid\mathcal H_b^+)\le\dprop .
\end{equation}
For $\Delta>r_{\rm val}$,
\begin{equation}\label{eq:miss-probability}
 \Pr(C=0\mid\mathcal H_b^+)
 \le \exp\!\left(-\frac{n_{\rm val}(\Delta-r_{\rm val})^2}{2(1+\alpha)^2}\right).
\end{equation}
\end{proposition}

\hhead{Choosing the validation batch}
Fix a reference gain threshold $\Delta_0>0$ and a miss probability
$\beta\in[0,1)$. We use the detection condition
\begin{equation}\label{eq:power-condition}
 \Delta_n(K,\candidate)\ge\Delta_0
 \quad\Longrightarrow\quad
 \Pr(C=1\mid\mathcal H_b^+)\ge1-\beta .
\end{equation}

Proposition~\ref{p:power} gives batch sizes for acceptance at a
prescribed observed gain and for detection when $0<\beta<1$.

By \eqref{eq:allocation}, $\log(1/\dprop)=\log(2HN/\dval)$.
Thus the sufficient size in \eqref{eq:detection-size} grows
logarithmically with the proposal budget and quadratically in
$1/\Delta_0$. A bound above $n-1$ certifies no admissible
validation minibatch.

\hhead{Guarantees across rounds}
For $0\le r\le H$, let $\safe_r$ be the event that no proposal
accepts a nonpositive reference gain in the first $r$ rounds.
For $\dend\in(0,1)$ set
\begin{equation}\label{eq:end-radius}
 \err=\ind\{s<n\}(1+\alpha)\sqrt{\frac{\log(4HN/\dend)}{2s}} .
\end{equation}
Let $\accurate_r$ be the event that $|\widehat J_{b,s}(K)-\J(K)|\le\err$
for every $0\le b<r$ and $K\in\mathcal L_b$.

\begin{theorem}[Finite-horizon validation and selection]\label{t:safety}
Under \eqref{eq:false-accept}, for either editor and $0\le r\le H$,
\[
 \Pr((\safe_r)^c\mid\mathcal F_0)\le 2rN\dprop,\qquad
 \Pr((\accurate_r)^c\mid\mathcal F_0)\le (r/H)\dend .
\]
On $\safe_H$, every proposal ends at or above its starting
reference utility. Consequently,
\begin{equation}\label{eq:monotone}
 \Pr\{\J(K^{(0)})\le\J(K^{(1)})\le\cdots\le\J(K^{(H)})\mid\mathcal F_0\}\ge1-\dval .
\end{equation}
On $\accurate_H$, simultaneously for $0\le b<H$,
\begin{equation}\label{eq:regret}
 0\le \J(K_b^\star)-\J(K^{(b+1)})\le 2\err .
\end{equation}
Both conclusions hold with conditional probability at least
$1-\dval-\ind\{s<n\}\dend$ given $\mathcal F_0$.
\end{theorem}

To limit the loss in \eqref{eq:regret} to $\ell_{\rm rank}>0$
in every round with probability at least $1-\dend$, it suffices to use
\begin{equation}\label{eq:rank-selection-size}
 s\ge\min\left\{n,\left\lceil
 \frac{2(1+\alpha)^2}{\ell_{\rm rank}^2}\log\frac{4HN}{\dend}
 \right\rceil\right\}.
\end{equation}
This follows by solving $2\err\le\ell_{\rm rank}$ for $s<n$ and
using exact scores at $s=n$. Proposition~\ref{p:precision} also
controls the error in the editor's credit estimates.

\subsection{Exploration and diagnostic search}\label{s:stall}

Under the coverage condition \eqref{eq:design}, either editor has
a positive probability of proposing a library with gap below
$\Delta_0$ whenever
the empirical gap exceeds $\Delta_0$. With the detection guarantee
\eqref{eq:power-condition}, Theorem~\ref{t:near} bounds the probability
that the inherited library's gap exceeds $\Delta_0+2\err$ at any time from round $r$
through the horizon. Its proof uses only the exploration branch to
obtain the improvement probability.

Diagnosis can also save search time with a fixed editor.
Proposition~\ref{t:diag} compares a single mixed proposal per round
with a single exploratory proposal from the same initial library.
Neither run ranks proposals or updates method probabilities. The
comparison counts proposals through the first hit or exhaustion of
the budget, charging $H$ for a miss. Our main comparison charges
$H+1$ by \eqref{eq:time}, distinguishing a last-round hit from a miss.

\section{Performance gains from editor learning}\label{s:global}

The two editors have the same first-round law for labels, proposals
and inheritance. A past update directly affects method choice only
when its context recurs. Even then, the choice may no longer matter. For example, once a target has been
reached, a better edit can still raise terminal utility but cannot
shorten the first hitting time.

We analyze the benefits of editor learning at two levels. At the run level, we characterize strict improvements in terminal reference utility, capped hitting time, and success probability by a prescribed deadline. These results yield stochastic ordering of hitting times and a comparison of the proposal budgets required to attain a given success probability. At the editor level, we investigate whether the learned editor becomes more effective when evaluated on the same skill library and feedback as the frozen editor.

A central technical difficulty is that historical editing outcomes influence both the editor's learning signal and the subsequent evolution of the skill library. We first address this dependence through a conditional exchange argument and then use it to characterize the value of learning along evolutionary trajectories.

\subsection{Credit from one round of editing}\label{s:drift}

For a single diagnostic proposal, define the conditional means of its
normalized advantages given its method,
\[
 \widehat\mu_{b,m}=\E[\widehat{\widetilde A}_1\mid\mathcal F_b,W_b,M_{b,1}=m],
 \qquad
 \mu_{b,m}=\E[\widetilde A_1\mid\mathcal F_b,W_b,M_{b,1}=m].
\]
Both means average over the other $N-1$ proposals. The first also
averages over the ranking batch.
For each rank $1\le j<D$, let
$\mathcal B_{b,j}=\{g\in[N]:M_{b,g}\in\mathcal M_{z_b,>j}\}$
be the pairs whose methods rank above $j$ in the current context.
Complements of pair sets are taken in $[N]$ and those of method sets in $\methods$. Define the corresponding sums over method labels by
\begin{equation}\label{eq:cuts}
 \widehat D_{b,j}=\sum_{m\in\mathcal M_{z_b,>j}}\widehat\Gamma_b(m),\qquad
 D_{b,j}=\sum_{m\in\mathcal M_{z_b,>j}}\Gamma_b(m).
\end{equation}

\begin{theorem}[Importance-weighted method credit]\label{t:drift}
Under the sampling rules of Section~\ref{s:setup}, both $\widehat\Gamma_b$
and $\Gamma_b$ have coordinate sum zero,
$\ell_1$ norm at most $1$ and every subset sum bounded by $1/2$ in
absolute value. In particular,
$|\widehat g_b(m)|\le 1/(2\pi_b(m))\le 1/(2\underline p)$.
For the observed credit,
\begin{equation}\label{eq:cross}
 \widehat D_{b,j}=\frac1{N^2}
 \sum_{g\in\mathcal B_{b,j}}\ \sum_{g'\notin\mathcal B_{b,j}}
       (\widehat{\widetilde A}_g-\widehat{\widetilde A}_{g'}).
\end{equation}
The reference identity uses $\widetilde A_g$ in place of $\widehat{\widetilde A}_g$.
Given $\mathcal F_b,W_b$,
\begin{equation}\label{eq:drift}
 \begin{aligned}
 \E[\widehat g_b(m)\mid\mathcal F_b,W_b]
 &=\widehat\mu_{b,m},\\
 \E[\widehat D_{b,j}\mid\mathcal F_b,W_b]
 &=\sum_{\substack{m\in\mathcal M_{z_b,>j}\\ \ell\notin\mathcal M_{z_b,>j}}}\pi_b(m)\pi_b(\ell)(\widehat\mu_{b,m}-\widehat\mu_{b,\ell}).
 \end{aligned}
\end{equation}
The reference identities hold with $\Gamma_b(m)/\pi_b(m)$, $D_{b,j}$
and $\mu_{b,m}$ in place of their observed counterparts.
Under Assumption~\ref{as:lr}, $\mu_{b,m}\ge\mu_{b,\ell}$ whenever
$m>_{z_b}\ell$. Thus $\E[D_{b,j}\mid\mathcal F_b,W_b]\ge0$.
For fixed input rows and a fixed record,
let $U_{b,j}=\mathcal M_{z_b,>j}$ and write $\nu_b(U_{b,j})=\sum_{m\in U_{b,j}}\nu_b(m)$.
Then
\begin{equation}\label{eq:row-derivative}
 \left.\frac{d}{d\eta_b}\pi_b^+(U_{b,j})\right|_{\eta_b=0}
 =\mwshare\sum_m\nu_b(m)\big(\ind\{m\in U_{b,j}\}-\nu_b(U_{b,j})\big)\widehat g_b(m).
\end{equation}
At $\nu_b=\pi_b=p_0$ this equals $\mwshare\widehat D_{b,j}$.
\end{theorem}

Importance weighting corrects for the different sampling probabilities
of method labels. The target in \eqref{eq:drift} is a mean normalized
advantage. The normalized credit generally does not estimate a raw return
difference without bias. The ordering conclusion concerns the reference
means $\mu_{b,m}$. It also covers the observed means when $s=n$.
Proposition~\ref{t:coupling} relates library gains to credit weighted by
the group standard deviation. Appendix~\ref{a:finite} bounds the finite-step error.

\subsection{Conditional exchange and historical method credit}\label{s:paths}

Write $\Pr_{\frs}$ and $\E_{\frs}$ for probability and expectation under
the frozen editor with ranking size $s$. For $0\le r<H$ and $1\le j<D$, define
\begin{equation}\label{eq:positive}
 P_{r,j}=\frac{1}{N^2}
 \sum_{g\in\mathcal B_{r,j}}\sum_{g'\notin\mathcal B_{r,j}}
 [\widetilde A_{r,g}-\widetilde A_{r,g'}]_+,\qquad c_\gamma=1-\gamma^{-1}.
\end{equation}
$P_{r,j}$ collects the positive terms in the reference version of
\eqref{eq:cross}, before cancellation. Its positivity is unchanged by
normalization, since every nonzero difference keeps its sign. Let
$\mathcal I_b=\sigma(K^{(0)},\ldots,K^{(b)},h_0,\ldots,h_b)$ be the $\sigma$-field generated by these libraries and feedback records.
This history fixes every context through round $b$ but omits the
assignments of diagnostic endpoints to earlier labels.
In particular, $P_{r,j}>0$ need not imply $D_{r,j}>0$ on the same path.

Theorem~\ref{t:drift} controls expected reference credit conditional on
$\mathcal F_r$ and the schedule $W_r$. The later opportunity to
use that credit depends on which libraries survive selection. Since
the same scores influence selection, the one-round bound does not
automatically persist after conditioning on $\mathcal I_b$.
The next lemma establishes the conditional bound needed for the
comparison along frozen paths.

\begin{lemma}[Comparison conditional on inheritance]\label{l:swap}
Under Assumption~\ref{as:lr}, for $0\le r<b<H$, $1\le j<D$ and
every $1\le s\le n$,
\begin{equation}\label{eq:swap}
 c_\gamma\,\E_{\frs}[P_{r,j}\mid\mathcal I_b]
 \ \le\ \E_{\frs}[D_{r,j}\mid\mathcal I_b]
 \ \le\ \E_{\frs}[P_{r,j}\mid\mathcal I_b].
\end{equation}
\end{lemma}

The argument in Appendix~\ref{a:global} preserves the winner under the index rule \eqref{eq:inherit}. If a mixed proposal wins, the proof exchanges
two diagnostic endpoints. If a diagnostic proposal wins, it exchanges
the corresponding labels together with their mixed endpoints. Both
operations reverse the assignment of diagnostic returns to labels
without changing the inherited path.

Lemma~\ref{l:swap} allows us to evaluate historical method credit conditional on the subsequent library trajectory and feedback. In particular, the expected credit assigned to higher-ranked methods remains nonnegative after conditioning on inheritance. This property allows historical credit to be combined with the nonnegative continuation values of later decisions. It is the key step connecting one-round comparisons to performance gains over an entire evolutionary trajectory.

\Needspace{10\baselineskip}

\subsection{Performance bounds for arbitrary ranking batch sizes}\label{s:performance}

\hhead{A comparison law}
Libraries of equal utility can admit different future edits. To compare
them on a common scale, define a transition law $P$ on $\levels$ by its tails for $y\in\levels$ and $v\in\mathbb R$,
\begin{equation}\label{eq:envelope}
 P(y,[v,\infty))=\min_{K\in\K:\,\J(K)\ge y}P^{\max}_{p_0}(K,v).
\end{equation}
Under Assumption~\ref{as:order}, its upper tails lie between those of
the selected endpoint and the best endpoint under the frozen editor,
\begin{equation}\label{eq:sandwich}
 P^{\rm sel}_{p_0}(K,v)\le P(\J(K),[v,\infty))\le P^{\max}_{p_0}(K,v).
\end{equation}
For any real function $f$ on $\levels$, write $(Pf)(y)=\sum_{y'\in\levels}f(y')P(y,\{y'\})$.

\hhead{Continuation values}
We compare the expected reference utility after $H$ rounds and the
expected time to a fixed target $\J(K^{(0)})<u\le\J^\star$.
For each comparison, $v_b$ values an endpoint of round $b$ and
$V_b=Pv_b$ gives the expected value at the start of that round.
Work backwards from $b=H-1$ to $0$.

For terminal utility, set $V_H^{\mathrm J}(y)=y$ and set
\begin{equation}\label{eq:utility-value}
 v_b^{\mathrm J}(y)=V_{b+1}^{\mathrm J}(y),\qquad
 V_b^{\mathrm J}=Pv_b^{\mathrm J}.
\end{equation}
For hitting time, use the reward $H+1-T(u)$, which vanishes on a miss.
Set $V_H^{\mathrm T}(y)=0$. While the target is outstanding, use
\begin{equation}\label{eq:time-value}
 v_b^{\mathrm T}(y)=
 \begin{cases}H-b,&y\ge u,\\ V_{b+1}^{\mathrm T}(y),&y<u,\end{cases}
 \qquad V_b^{\mathrm T}=Pv_b^{\mathrm T}.
\end{equation}
A first hit at $b+1$ earns $H-b$. Later rounds cannot change that reward.

\begin{lemma}[Best endpoint in a round]\label{l:methods}
Under Assumption~\ref{as:lr}, fix a library $K$, an attainable initial
feedback record $h$ at $K$ and the labels of all but one pair.
Giving the remaining pair a higher-ranked method in context $\phi(h)$
cannot decrease the probability that at least one of the $2N$
validated endpoints reaches a given reference utility threshold $v$.
\end{lemma}
The proof in Appendix~\ref{a:comparison} conditions on the execution and validation batches.

\hhead{Value of a method choice}
Let $\E_m^{K,h}$ denote one-round expectation from $K$ given feedback
$h$, with the first label fixed at $m$ and the others drawn independently
from $p_0$. For $z=\phi(h)$ and an endpoint value function $f$, put
\begin{equation}\label{eq:sensitivity}
 S_{b,j}[f](K,h)=
 \E_{m_z(j+1)}^{K,h}[f(\J(K_b^\star))]
 -\E_{m_z(j)}^{K,h}[f(\J(K_b^\star))].
\end{equation}
Write $S_{b,j}^{\mathrm J}=S_{b,j}[v_b^{\mathrm J}]$ and
$S_{b,j}^{\mathrm T}=S_{b,j}[v_b^{\mathrm T}]$.
Both differences are nonnegative by Lemma~\ref{l:methods} and
monotonicity of the continuation values (Appendix~\ref{a:comparison}).

\hhead{Learning signals}
Scale the steps as $\eta_r=\eta a_r$ with $\eta\ge0$, fixed $a_r\ge0$
and $a_{H-1}=0$. Write $w_b=\sum_{r=0}^{b-1}a_r$. For $1\le b<H$,
only comparisons from earlier visits to the current context contribute.
\begin{equation}\label{eq:weight}
\begin{aligned}
 Y_b^{\mathrm J}
 &=\sum_{r<b}a_r\ind\{z_r=z_b\}\sum_{j=1}^{D-1}
 S_{b,j}^{\mathrm J}(K^{(b)},h_b)P_{r,j},\\
 Y_b^{\mathrm T}
 &=\ind\{T(u)>b\}\sum_{r<b}a_r\ind\{z_r=z_b\}\sum_{j=1}^{D-1}
 S_{b,j}^{\mathrm T}(K^{(b)},h_b)P_{r,j}.
\end{aligned}
\end{equation}
Here $P_{r,j}$ measures positive normalized advantage differences across
rank $j$ in round $r$. Each sensitivity measures the value of crossing
that same rank at the later library. The frozen run uses the actual
ranking batch of size $s$, which can affect the inherited path. Define
\begin{equation}\label{eq:leading}
 \mathcal G_{\mathrm J,s}=\mwshare Nc_\gamma\sum_{b=1}^{H-1}\E_{\frs}Y_b^{\mathrm J},
 \qquad
 \mathcal G_{\mathrm T,s}=\mwshare Nc_\gamma\sum_{b=1}^{H-1}\E_{\frs}Y_b^{\mathrm T}.
\end{equation}
\hhead{Ranking and credit errors}
Let $d_{\min}$ be the smallest spacing of distinct reference utilities
($+\infty$ for a singleton) and $\sigma$ the largest task standard deviation,
\begin{equation}\label{eq:noise-data}
 d_{\min}=\min_{\substack{y,v\in\levels\\y>v}}(y-v),\qquad
 \sigma^2=\max_{K\in\K}\frac1n\sum_{i=1}^n(j_i(K)-\J(K))^2 .
\end{equation}
To quantify the effect of normalization, let $\sigma_{\rm grp}$ be the
smallest strictly positive standard deviation among the vectors
\[
 \left(\frac1{|I|}\sum_{i\in I} j_i(K_g)\right)_{g=1}^N,
 \qquad \varnothing\ne I\subseteq[n],\quad (K_1,\ldots,K_N)\in\K^N .
\]
Use divisor $N$ and set $\sigma_{\rm grp}=+\infty$ if all these vectors
are constant. This minimum is over a finite set. It includes minibatches
because a tie on the full pool may disappear on a subset. Define
\begin{equation}\label{eq:noise}
 \xi_s=\sqrt{\frac{n-s}{s(n-1)}},\quad
 \rankerr_s=\min\left\{1,\frac{4(2N-1)\sigma^2}{d_{\min}^2}\xi_s^2\right\},\quad
 e_s=\min\left\{1,\frac{\sigma\xi_s}{\sigma_{\rm grp}}\right\}.
\end{equation}
Proposition~\ref{p:noise} bounds the probability of selecting a
strictly inferior endpoint by $\rankerr_s$ and the conditional
root mean square of $\|\widehat\Gamma_b-\Gamma_b\|_1/2$ by $e_s$.
Small gaps or small positive group deviations can make these
bounds conservative. Neither quantity is needed to run the editor.

Use $U=\mathrm J$ for terminal utility and $U=\mathrm T$ for
time saved. The coefficients
$A_U$, $B_U$ and $C_U$ in \eqref{eq:gain-coefficients} of
Appendix~\ref{a:finite} control ranking error, credit error and
the quadratic remainder, respectively.
Write $\E_{\eta,s}$ for expectation under the online editor at scale $\eta$ and
ranking size $s$. At zero it agrees with the frozen law $\E_{\frs}$.
When subscripts on a library or hitting time identify the run,
$\E$ uses that run's law.

\Needspace{13\baselineskip}
\begin{theorem}[Terminal reference utility at a fixed budget]\label{t:performance}
Use the matched protocol of Section~\ref{s:comparison} under
Assumptions~\ref{as:lr} and~\ref{as:order}. Fix $1\le s\le n$. The right derivative
at the frozen policy satisfies
\begin{equation}\label{eq:slope}
 d_{\mathrm J,s}:=\left.\frac{d}{d\eta}\E_{\eta,s}[\J(K^{(H)})]\right|_{0^+}
 \ge \mathcal G_{\mathrm J,s}-A_{\mathrm J}\rankerr_s-B_{\mathrm J} e_s .
\end{equation}
For $0\le\eta<\infty$,
\begin{equation}\label{eq:performance}
\begin{aligned}
 \E[\J(K_\fon^{(H)})]-\E[\J(K_\ffr^{(H)})]
 &\ge\eta d_{\mathrm J,s}-\eta^2 C_{\mathrm J}\\
 &\ge\eta\big(\mathcal G_{\mathrm J,s}-A_{\mathrm J}\rankerr_s
       -B_{\mathrm J} e_s-\eta C_{\mathrm J}\big).
\end{aligned}
\end{equation}
Subtracting $2\varepsilon_n$ as defined in Section~\ref{s:objectives}
from the lower bound gives a lower bound on the expected population
utility advantage conditional on the reference tasks and seeds.
\end{theorem}

\Needspace{13\baselineskip}
\begin{theorem}[Time to a reference utility target at a fixed budget]\label{t:time}
Use the matched protocol of Section~\ref{s:comparison} under
Assumptions~\ref{as:lr} and~\ref{as:order}. Fix $1\le s\le n$ and
$\J(K^{(0)})<u\le\J^\star$. With $H+1$ charged for a miss, the
right derivative of the expected time saved satisfies
\begin{equation}\label{eq:slope-time}
 d_{\mathrm T,s}:=-\left.\frac{d}{d\eta}\E_{\eta,s}[T(u)]\right|_{0^+}
 \ge \mathcal G_{\mathrm T,s}-A_{\mathrm T}\rankerr_s-B_{\mathrm T} e_s .
\end{equation}
For $0\le\eta<\infty$,
\begin{equation}\label{eq:performance-time}
\begin{aligned}
 \E[T_\ffr(u)]-\E[T_\fon(u)]
 &\ge\eta d_{\mathrm T,s}-\eta^2 C_{\mathrm T}\\
 &\ge\eta\big(\mathcal G_{\mathrm T,s}-A_{\mathrm T}\rankerr_s
       -B_{\mathrm T} e_s-\eta C_{\mathrm T}\big).
\end{aligned}
\end{equation}
\end{theorem}

For $U\in\{\mathrm J,\mathrm T\}$, a sufficient condition for a
strict gain at $\eta>0$ is
$\mathcal G_{U,s}>A_U\rankerr_s+B_U e_s+\eta C_U$.
At $\eta=0$ both runs have the same law for every ranking size.
Appendix~\ref{a:finite} also gives a two-sided remainder bound.

\hhead{Why the two sampling errors differ}
A ranking error can affect every remaining round. The ranking
coefficients sum the ranges of all those rounds. For a pair of rounds $r<b$, the cost of a credit error at $r$ in the
derivative uses only the continuation range at $b$.
The lower bounds hold at every finite scale. Their signs can depend
on the step size even though the sampling floor does not.

\Needspace{10\baselineskip}
\subsection{Necessary and sufficient conditions for strict improvement under full ranking}\label{s:batch}

The following two theorems identify when learning from historical
editing experience yields a strict performance advantage.
Three ingredients must occur jointly along a trajectory generated
by the frozen editor.

\begin{enumerate}
    \item \textbf{Informative comparisons.}
    An earlier diagnostic comparison provides evidence in favor
    of a higher-ranked method.

    \item \textbf{Context recurrence.}
    The same feedback context is encountered again during the
    evolution.

    \item \textbf{Decision value.}
    Favoring the corresponding higher-ranked method at the later
    visit strictly increases the expected continuation value for
    the objective under consideration.
\end{enumerate}

Under Assumptions~1--3, full ranking, and sufficiently small
positive learning rates, the occurrence of such an opportunity
with positive probability is both necessary and sufficient for
strict improvement.

\begin{theorem}[Terminal utility under full ranking]\label{c:full}
Under the hypotheses of Theorem~\ref{t:performance}, take $s=n$.
For $0\le\eta<\infty$,
\begin{equation}\label{eq:full}
 \E[\J(K_\fon^{(H)})]-\E[\J(K_\ffr^{(H)})]
 \ge \eta\mathcal G_{\mathrm J,n}-\eta^2 C_{\mathrm J}.
\end{equation}
The derivative $d_{\mathrm J,n}$ is nonnegative. It is positive
exactly when some $0\le r<b<H$ and $1\le j<D$ with $a_r>0$ satisfy
\begin{equation}\label{eq:opportunity}
 \Pr_{\ffr,n}\{z_r=z_b,\ P_{r,j}>0,\
 S_{b,j}^{\mathrm J}(K^{(b)},h_b)>0\}>0 .
\end{equation}
In that case $\mathcal G_{\mathrm J,n},C_{\mathrm J}>0$, and terminal
utility improves strictly in expectation for
$0<\eta<\mathcal G_{\mathrm J,n}/C_{\mathrm J}$.
If \eqref{eq:opportunity} fails and Assumption~\ref{as:support} holds,
the two expected terminal utilities agree for every finite $\eta\ge0$.
\end{theorem}

\Needspace{13\baselineskip}
\begin{theorem}[Hitting time under full ranking]\label{t:full-time}
Under the hypotheses of Theorem~\ref{t:time}, take $s=n$.
For $0\le\eta<\infty$,
\begin{equation}\label{eq:full-time}
 \E[T_\ffr(u)]-\E[T_\fon(u)]
 \ge\eta\mathcal G_{\mathrm T,n}-\eta^2 C_{\mathrm T}.
\end{equation}
The derivative $d_{\mathrm T,n}$ is nonnegative. It is positive
exactly when some $0\le r<b<H$ and $1\le j<D$ with $a_r>0$ satisfy
\begin{equation}\label{eq:opportunity-time}
 \Pr_{\ffr,n}\{z_r=z_b,\ P_{r,j}>0,\ T(u)>b,\
 S_{b,j}^{\mathrm T}(K^{(b)},h_b)>0\}>0 .
\end{equation}
In that case $\mathcal G_{\mathrm T,n},C_{\mathrm T}>0$, and the expected
hitting time decreases strictly for
$0<\eta<\mathcal G_{\mathrm T,n}/C_{\mathrm T}$.
If \eqref{eq:opportunity-time} fails and Assumption~\ref{as:support}
holds, the two expected hitting times agree for every finite $\eta\ge0$.
\end{theorem}

\hhead{A common step size}
Under the hypotheses of both full-ranking theorems, including
Assumption~\ref{as:support} for the equality cases, let $\bar\eta$
be the minimum of the ratios $\mathcal G_{\mathrm J,n}/C_{\mathrm J}$
and $\mathcal G_{\mathrm T,n}/C_{\mathrm T}$, omitting those with
zero numerator and taking $\min\varnothing=+\infty$.
Then $\bar\eta>0$ and for $0<\eta<\bar\eta$,
\begin{equation}\label{eq:noninferiority}
 \ \E[\J(K_\fon^{(H)})]\ge\E[\J(K_\ffr^{(H)})],
 \qquad \E[T_\fon(u)]\le\E[T_\ffr(u)].\
\end{equation}
The utility comparison is strict exactly under \eqref{eq:opportunity},
and the time comparison exactly under \eqref{eq:opportunity-time}.

\hhead{Why the criterion is necessary and sufficient}
Let $Z_b^{\mathrm J}=1$ and $Z_b^{\mathrm T}=\ind\{T(u)>b\}$. For
$U\in\{\mathrm J,\mathrm T\}$, the first variation derived in
Appendix~\ref{a:finite} simplifies at $s=n$ to
\begin{equation}\label{eq:full-derivative}
 d_{U,n}=\mwshare N\sum_{b=1}^{H-1}\sum_{r<b}a_r
 \sum_{j=1}^{D-1}\E_{\ffr,n}\!\left[
 \ind\{z_r=z_b\} Z_b^U S_{b,j}^U(K^{(b)},h_b)D_{r,j}\right].
\end{equation}
The multiplier of $D_{r,j}$ is nonnegative and
$\mathcal I_b$-measurable. Applying both bounds in
Lemma~\ref{l:swap} gives
\begin{equation}\label{eq:gain-sandwich}
 \mathcal G_{U,n}\le d_{U,n}\le \mathcal G_{U,n}/c_\gamma .
\end{equation}
\paragraph{Strict improvement under a learning opportunity.}
By \eqref{eq:weight}, the derivative is strictly positive if and
only if the corresponding joint event has positive probability
under the frozen editor. The quadratic remainder then guarantees
a strict performance gain for sufficiently small positive learning
rates. This direction requires only Assumptions~\ref{as:lr}
and~\ref{as:order}.

\paragraph{Absence of a learning opportunity.}
A vanishing first derivative alone does not rule out higher-order
gains or losses. Under common endpoint support,
Proposition~\ref{p:support} rules out both possibilities through
a relabeling argument that preserves the inherited library
trajectory. Specifically, when the corresponding joint event has
probability zero, each active decision either uses the frozen
method probabilities or has a frozen continuation value that is
independent of the current label vector. Consequently, the two
editors achieve identical expected performance for the objective
under consideration at every finite learning-rate scale.
Thus, in the absence of a learning opportunity, the equality
extends beyond the first-order analysis.

Appendices~\ref{a:full-batch} and~\ref{a:full} provide the proofs.
\hhead{What a repeated context contributes}
The two conditions can be read as comparisons of the same two methods
across rounds. Suppose $a_r>0$ and $z_r=z_b$ for $r<b$. Consider two
diagnostic proposals in round $r$ with method ranks $i<k$. On the later
visit, the gain in expected continuation value from choosing rank $k$
over rank $i$ for one pair, with the remaining labels drawn from $p_0$,
is $\sum_{j=i}^{k-1}S_{b,j}$ by telescoping \eqref{eq:sensitivity}.
Here $S_{b,j}$ is the sensitivity for the objective in question.
All summands are nonnegative. If the higher-ranked proposal earned a
larger return at $r$, it contributes to $P_{r,j}$ for every $i\le j<k$.
Conversely, every positive term in $P_{r,j}$ comes from such a pair
straddling $j$. Thus $P_{r,j}S_{b,j}>0$ for some $j$ exactly when an
earlier comparison favors a method whose later use over the same
alternative has positive value. For time, we also need $T(u)>b$.

Corollary~\ref{c:sample} gives a sufficient batch size for strict
gains. The required size can equal $n$.

\subsection{Separating selection from learning}\label{s:three-runs}

A third run starts from $K^{(0)}$ and inherits one mixed endpoint
per round. It uses the marginal law of a frozen mixed proposal,
including the same validation level~\eqref{eq:allocation}. Denote
this run by $\mathrm{single}$. The terminal advantage splits as
\begin{align*}
 &\E[\J(K_\fon^{(H)})]-\E[\J(K_{\mathrm{single}}^{(H)})]\\
 &\quad=\underbrace{\E[\J(K_\fon^{(H)})]-\E[\J(K_\ffr^{(H)})]}_{\text{learning}}
  +\underbrace{\E[\J(K_\ffr^{(H)})]-\E[\J(K_{\mathrm{single}}^{(H)})]}_{\text{selection}} .
\end{align*}
Only the learning comparison fixes the proposal count at $2HN$.
The selection comparison increases the count from $H$ to $2HN$ and
adds diagnostic candidates. Under Assumption~\ref{as:order},
Theorem~\ref{t:three-runs} gives a nonnegative selection term at
full ranking. With minibatch ranking, the lower bound loses at most
$\Jrange\min\{1,H\rankerr_s\}$ relative to the selection benchmark
in \eqref{eq:selection-terms}. Appendix~\ref{a:selection} gives
the corresponding time bound and combines both comparisons.

\subsection{An explicit step size for a given horizon}\label{s:mw-scale}

The threshold $\bar\eta$ depends on the frequency and value of
informative comparisons along frozen paths. For equal steps we give a second,
conservative condition using only one-round laws. Define
\begin{equation}\label{eq:overlap}
 \kappa_{\rm ov}=\min_{K,w,K',m,\ell:\, f_\ell(K'\mid K,w)>0}
 \frac{f_m(K'\mid K,w)}{f_\ell(K'\mid K,w)} .
\end{equation}
The minimum ranges over feasible libraries, schedules of positive
probability and all method labels. By finiteness and
Assumption~\ref{as:support}, $0<\kappa_{\rm ov}\le1$.

\begin{corollary}[Equal steps under full ranking]\label{c:scale}
Under Assumptions~\ref{as:lr}--\ref{as:support} and the matched
protocol of Section~\ref{s:comparison}, fix $\J(K^{(0)})<u\le\J^\star$.
Take $s=n$, $a_r=1$ for
$r<H-1$ and $a_{H-1}=0$. For any fixed $0<\epsmix<1$, if
\begin{equation}\label{eq:scale}
 0<D(H-1)\eta<
 \frac{(1-\gamma^{-1/2})\kappa_{\rm ov}^{\,4}}{32(N+1)D},
\end{equation}
both comparisons in \eqref{eq:noninferiority} hold.
The utility inequality is strict exactly under \eqref{eq:opportunity}
and the time inequality exactly under \eqref{eq:opportunity-time}.
\end{corollary}

Appendix~\ref{a:scale} proves this sufficient bound without using
$\bar\eta$. The overlap in \eqref{eq:overlap} is a worst-case
quantity. If two diagnostic endpoints of different utilities are
possible at a fixed $(K,w)$, then $\gamma\le\kappa_{\rm ov}^{-2}$
by \eqref{eq:lr}. A small overlap can make \eqref{eq:scale}
conservative. The validation threshold in \eqref{eq:gain-bound}
also depends on $H$. At fixed $n_{\rm val}$ it eventually exceeds
every possible estimated gain, eliminating all strict opportunities.
\Needspace{12\baselineskip}
\subsection{Concentration on the highest-ranked method}\label{s:concentration}

We now study the editor's internal weights. Take $s=n$, so that
observed and reference returns agree. Fix a context $z$
before the run and write $m^\star=m_z(D)$ and
$q_t^\star=q_t(m^\star\mid z)$. The distance in total variation from
the internal row to the point mass at $m^\star$ is $1-q_t^\star$.
The sampling probability still includes exploration and equals
$\mwshare q_t^\star+\epsmix/D$.

For $0\le t\le H$, count the visits with a positive step and at least
two distinct diagnostic returns after validation. Denote this count by
\begin{equation}\label{eq:editor-count}
 N_t^{\rm cmp}(z)=\sum_{b=0}^{t-1}
 \ind\{z_b=z,\ \eta_b>0,\ \sigma_{A,b}>0\}.
\end{equation}
A counted round $b$ may give $q_{b+1}^\star=q_b^\star$ or even $q_{b+1}^\star<q_b^\star$. Using the overlap in \eqref{eq:overlap}, put
\begin{equation}\label{eq:editor-gap}
 d_{\rm ed}=\frac{\gamma-1}{\gamma+1}\,\kappa_{\rm ov}^{\,2}
             \frac{N-1}{N+1}\sqrt{\frac{2}{N}} .
\end{equation}

\begin{theorem}[Concentration of the online editor]\label{t:concentration}
Under Assumptions~\ref{as:lr} and~\ref{as:support},
take $s=n$ and set every positive step to the same value
$0<\eta\le d_{\rm ed}\underline p^{\,2}$, with $\eta_{H-1}=0$.
For the fixed context $z$ and any $0<\delta<1$, with probability at least
$1-\delta$ the following bound holds simultaneously for $0\le t\le H$,
\begin{equation}\label{eq:editor-concentration}
 q_t^\star\ge
 \left[1+\frac{D-1}{\delta}
 \exp\!\left\{-\frac{\eta d_{\rm ed}}{2}N_t^{\rm cmp}(z)\right\}\right]^{-1}.
\end{equation}
\end{theorem}

Corollary~\ref{c:concentration} in Appendix~\ref{a:concentration}
gives a sufficient number of comparisons for a desired weight.
The theorem does not guarantee that the run supplies this many
comparisons. For example, a round in which all diagnostic proposals
are rejected contributes nothing to $N_H^{\rm cmp}(z)$.

\hhead{Step size and the comparison horizon}
The cutoffs in Theorems~\ref{c:full} and~\ref{t:full-time} depend
on the frozen path law. For equal steps, fixed $D,N$, a uniform
positive lower bound on $\kappa_{\rm ov}$ and $\gamma$ bounded
away from one, Corollary~\ref{c:scale} permits $\eta=c/(H-1)$
for a sufficiently small constant $c>0$. Strict gains still require
the corresponding opportunities. At this scale,
$\eta N_H^{\rm cmp}(z)\le c$, so the concentration bound alone
cannot force the internal weight to approach one as $H$ grows.

\Needspace{12\baselineskip}
\subsection{Stochastic dominance of hitting times and proposal-budget savings}\label{s:deadlines}

A smaller mean hitting time need not imply a higher probability of success by a given deadline. We therefore study the entire distribution of hitting times. By comparing success probabilities across all deadlines of a fixed evolutionary protocol, we establish stochastic dominance of capped hitting times and characterize when editor learning reduces the proposal budget required to achieve a prescribed success probability. Fix the $H$-round protocol of
Section~\ref{s:comparison}, including the validation level
\eqref{eq:allocation} and the coefficients in $\eta_b=\eta a_b$.
For $\J(K^{(0)})<u\le\J^\star$ and $1\le t\le H$, the difference in success
probabilities after $2Nt$ proposals is
\[
 \Delta_{\mathrm P}(\eta,s;t,u)
 =\Pr_{\eta,s}\{T(u)\le t\}-\Pr_{\frs}\{T(u)\le t\}.
\]
Each deadline refers to a prefix of the same protocol. We use
$\mathrm P$ to denote the probability objective and suppress $t,u$
in its continuation values and coefficients.

A first hit by $t$ earns one unit regardless of its timing.
Set $V_t^{\mathrm P}=0$ and, for
$b=t-1,\ldots,0$, use the kernel $P$ in \eqref{eq:envelope} to define
\begin{equation}\label{eq:hit-values}
 v_b^{\mathrm P}(y)=
 \begin{cases}
  1,&y\ge u,\\
  V_{b+1}^{\mathrm P}(y),&y<u,
 \end{cases}
 \qquad V_b^{\mathrm P}=Pv_b^{\mathrm P}.
\end{equation}
Write $S_{b,j}^{\mathrm P}=S_{b,j}[v_b^{\mathrm P}](K^{(b)},h_b)$
as in \eqref{eq:sensitivity}. The corresponding signal and error
coefficients are
\begin{align}
 \mathcal G_{\mathrm P,s}
 &=\mwshare Nc_\gamma
 \sum_{0\le r<b<t}a_r\sum_{j=1}^{D-1}
 \E_{\frs}\!\left[
 \ind\{z_r=z_b,\,T(u)>b\} S_{b,j}^{\mathrm P}P_{r,j}\right],
 \label{eq:hit-signal}\\
 (A_{\mathrm P},B_{\mathrm P},C_{\mathrm P})
 &=N\sum_{b=1}^{t-1}
 \left(\tfrac{\mwshare}{2}w_b(t-b),\,\mwshare w_b,\,\quadmix w_b^2\right),
 \label{eq:hit-costs}
\end{align}
where $w_b=\sum_{r<b}a_r$ and $\quadmix$ is given in
Appendix~\ref{a:finite}.

\Needspace{15\baselineskip}
\begin{theorem}[Success by a fixed deadline]\label{t:deadline}
Fix $t,u$ as above and $1\le s\le n$. Suppose Assumptions~\ref{as:lr}
and~\ref{as:order} hold at this ranking size. For every finite $\eta\ge0$,
\begin{equation}\label{eq:hit-bound}
 \Delta_{\mathrm P}(\eta,s;t,u)
 \ge\eta\big(\mathcal G_{\mathrm P,s}-A_{\mathrm P}\rankerr_s
                    -B_{\mathrm P}e_s\big)-\eta^2 C_{\mathrm P}.
\end{equation}
Thus the gain is positive if $\eta>0$ and
$\mathcal G_{\mathrm P,s}>A_{\mathrm P}\rankerr_s+B_{\mathrm P}e_s+\eta C_{\mathrm P}$.

At $s=n$, the right derivative
$d_{\mathrm P,n}=\partial_\eta\Delta_{\mathrm P}(0^+,n;t,u)$ satisfies
\begin{equation}\label{eq:hit-slope}
 \mathcal G_{\mathrm P,n}\le d_{\mathrm P,n}
 \le\mathcal G_{\mathrm P,n}/c_\gamma,\qquad
 \big|\Delta_{\mathrm P}(\eta,n;t,u)-\eta d_{\mathrm P,n}\big|
 \le\eta^2 C_{\mathrm P}.
\end{equation}
This derivative is positive if and only if there exist $0\le r<b<t$
and $1\le j<D$ with $a_r>0$ such that
\begin{equation}\label{eq:hit-event}
 \Pr_{\ffr,n}\{z_r=z_b,\,P_{r,j}>0,\,T(u)>b,\,S_{b,j}^{\mathrm P}>0\}>0.
\end{equation}
In that case the gain is strictly positive for
$0<\eta<\mathcal G_{\mathrm P,n}/C_{\mathrm P}$.
If no such indices exist and Assumption~\ref{as:support} holds,
the gain at $s=n$ is zero for every finite $\eta\ge0$.
\end{theorem}

Under all three assumptions and full ranking, the existence of
such a comparison is therefore necessary and sufficient for a strict
gain at sufficiently small positive steps. Even at a fixed library,
the sensitivity in \eqref{eq:hit-event} can depend on the deadline.

\Needspace{12\baselineskip}
\begin{corollary}[Stochastic order of hitting times]\label{c:hit-order}
Under Assumptions~\ref{as:lr}--\ref{as:support} and $s=n$, there is
an $\eta_{\rm dom}>0$ such that for every $0<\eta<\eta_{\rm dom}$, simultaneously
for all $\J(K^{(0)})<u\le\J^\star$ and $1\le t\le H$,
\begin{equation}\label{eq:hit-order}
 \Pr_{\fon}\{T_\fon(u)\le t\}\ge\Pr_{\ffr}\{T_\ffr(u)\le t\}.
\end{equation}
Thus $T_\fon(u)\preceq_{\rm st}T_\ffr(u)$. For every nondecreasing
$f:\{1,\ldots,H+1\}\to\mathbb R$,
$\E_{\fon} f(T_\fon(u))\le\E_{\ffr} f(T_\ffr(u))$.
For fixed $u$, the online editor has a smaller mean hitting time
if and only if \eqref{eq:hit-order} is strict for at least one $t$.
For equal steps as in Corollary~\ref{c:scale}, the explicit
condition \eqref{eq:scale} also suffices for these conclusions.
\end{corollary}

For $e\in\{\fon,\ffr\}$ and $0<\delta<1$, define the proposal budget
needed for success probability at least $1-\delta$ by
\[
 B_e(u,\delta)=2N\inf\{t\in\{0,\ldots,H\}:
     \Pr_e(T_e(u)\le t)\ge1-\delta\},\qquad \inf\varnothing=+\infty .
\]

\Needspace{8\baselineskip}
\begin{corollary}[Budget at a prescribed success probability]\label{c:hit-budget}
Under the conditions of Corollary~\ref{c:hit-order},
$B_\fon(u,\delta)\le B_\ffr(u,\delta)$.
The inequality is strict exactly when some $t\in\{0,\ldots,H\}$ satisfies
\[
 \Pr_{\ffr}\{T_\ffr(u)\le t\}<1-\delta
 \le\Pr_{\fon}\{T_\fon(u)\le t\}.
\]
\end{corollary}

\paragraph{Two interpretations of the budget advantage.}
The stochastic ordering of hitting times admits two complementary
interpretations. At a fixed proposal budget, the online editor
attains a prescribed reference utility target with probability
at least as high as that of the frozen editor. Conversely, at a
fixed utility target and prescribed success probability, the online
editor requires no more proposals than the frozen editor.

A strict improvement in success probability, however, does not
necessarily translate into a strict reduction in the proposal
budget. Strict budget savings occur precisely when the online
editor reaches the prescribed success probability at an earlier
round than the frozen editor. This distinction arises from the
discrete nature of the proposal budget and the dependence of
budget savings on the prescribed confidence level.

These guarantees concern proposal counts under the matched
evaluation protocol. They do not imply corresponding reductions
in token consumption, computational cost, or elapsed time, which
may vary across diagnostic methods and editing trajectories.

Appendix~\ref{a:deadlines} provides the proofs.

\paragraph{Example: a nine-level skill library.}
We illustrate the finite-budget performance gains from editor
learning through a simple model that admits an exact
finite-state calculation.

Consider a skill library with nine reference utility levels
\[
    \mathcal V=\left\{0,\frac18,\frac28,\ldots,1\right\}.
\]
The initial utility is zero, and there is a single feedback
context. At each nonterminal level, two diagnostic methods
advance the library by exactly one level with probabilities
$\theta_1=0.1$ and $\theta_2=0.9$, respectively, and otherwise
leave it unchanged. Both methods share the same designated
next-level library at each input. The highest utility level
is absorbing, and the exploration branch returns the current
library.

We set $D=N=2$, $H=12$, $\lambda=0.1$, and
$\epsilon_{\rm mix}=0.1$. Both editors start from the uniform
distribution $p_0=(1/2,1/2)$. We use full ranking with
$n=s=2048$, $n_{\rm val}=1024$, and $\delta_{\rm val}=0.05$.
Task scores equal the corresponding utility levels, with
zero execution and storage costs. Consequently,
\[
    r_{\rm val}
    =\sqrt{\frac{2\log(960)}{1024}}
    <\frac18,
\]
so every one-level improvement is accepted.

Assumptions~\ref{as:lr}--\ref{as:support} hold in this model.
Indeed, the likelihood ratio ordering holds with
\[
    \gamma=
    \frac{\theta_2(1-\theta_1)}
         {\theta_1(1-\theta_2)}
    =81.
\]
The frozen editor has the same one-round advancement
probability at every nonterminal level, which ensures
stochastic monotonicity of its utility transition law.
Moreover, both diagnostic and mixed proposals have
common endpoint supports across method labels.

\paragraph{Exact probability recursion.}
Let $L=\log(q(2)/q(1))$ denote the internal log-weight ratio
and let
\[
    p=0.05+\frac{0.9}{1+\exp(-L)}
\]
be the sampling probability of method~2.
At a nonterminal level, the probability of advancing
by one level is
\begin{equation}
    r(p)
    =1-\big[0.891(1-p)+0.091p\big]^2.
    \label{eq:example-advance}
\end{equation}
In particular, the frozen editor has advancement
probability $r(1/2)=0.758919$.

Under the update rule~\eqref{eq:editor-update}, define
\[
    d_b(p)=\frac{\eta_b}{2p(1-p)}.
\]
For a nonterminal state $(i,L)$, where $i/8$ is the
current reference utility, the joint transition of the
library and editor is given by
\[
\begin{array}{c|c}
\text{Next state} & \text{Transition probability}\\
\hline
(i+1,L+d_b(p)) & 1.62p(1-p)\\
(i+1,L-d_b(p)) & 0.02p(1-p)\\
(i+1,L) & r(p)-1.64p(1-p)\\
(i,L) & 1-r(p).
\end{array}
\]
The first two transitions correspond to distinct method
labels with unequal diagnostic returns. At the highest
utility level, both the library and the editor remain
unchanged.

Starting from $(0,0)$, we propagate the joint state
distribution over $H$ rounds. For the online editor,
we consider $\eta_b=\eta$ for $0\le b<H-1$ and
$\eta_{H-1}=0$, with $\eta\in\{0.1,0.3\}$.

\begin{figure}[!htbp]
    \centering
    \includegraphics[width=\linewidth]{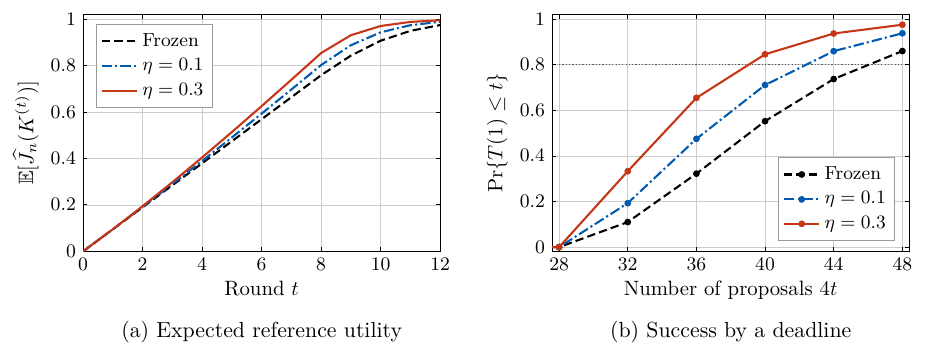}
    \caption{Run-level performance in the nine-level
    skill library model.
    (a) Expected reference utility over the evolution horizon.
    (b) Probability of reaching the target utility $u=1$
    as a function of the proposal budget.
    The horizontal dotted line indicates the prescribed
    success probability of $80\%$.
    Each round consists of four proposals.}
    \label{fig:run-performance}
\end{figure}

Figure~\ref{fig:run-performance} illustrates the cumulative
benefits of learning from historical diagnostic comparisons.
With $\eta=0.3$, the expected terminal reference utility
increases from $0.9750$ to $0.9957$, while the expected
capped hitting time decreases from $10.42$ to $9.25$ rounds.
At a fixed budget of $36$ proposals, the success probability
increases from $32.23\%$ to $65.47\%$.

Conversely, for a prescribed success probability of $80\%$,
the frozen editor requires $48$ proposals, whereas the online
editor requires $44$ and $40$ proposals for $\eta=0.1$
and $\eta=0.3$, respectively. The latter corresponds to
a reduction of approximately $16.67\%$ in the proposal
budget.

The two positive learning rates considered here exceed
the conservative sufficient bound in
Corollary~\ref{c:scale}. The reported comparisons follow
directly from the finite-state recursion and illustrate
that performance gains can persist beyond the explicit
sufficient step-size regime.

\Needspace{13\baselineskip}
\subsection{Learning to improve: editing ability on common targets}\label{s:common-target}
The preceding results compare the performance of two evolving systems whose skill libraries may differ over time. An advantage along these trajectories alone does not establish that the learned editor would produce better edits when given the same input as the frozen editor. To isolate changes in editing ability, we evaluate both editors on an identical skill library and feedback record using fresh evaluation draws independent of training.

To compare the editors on the same input, fix a feasible library $K$ and an attainable
feedback record $h$ at $K$. Put $z=\phi(h)$ and take $s=n$.
Given $K,h$, evaluate a row $\pi$ in a fresh round with the same
validation rule and $N$ independent labels drawn from $\pi$.
The evaluation draws are independent of training. Define the
expected one-round gain by
\[
 A_{K,h}(\pi)
 =\E_{K,\pi}\!\left[\J(K_b^\star)-\J(K)\mid h_b=h\right].
\]
The expectation averages over the remaining schedule and proposal
draws. Use the uniform $p_0$ in \eqref{eq:outer-mix}. For
$m^\star=m_z(D)$ let $e_{m^\star}$ be the point mass at $m^\star$
and set
\[
 \pi^\star=\mwshare e_{m^\star}+\epsmix p_0,\qquad
 g^\star(K,h)=A_{K,h}(\pi^\star)-A_{K,h}(p_0).
\]

\Needspace{17\baselineskip}
\begin{theorem}[One-round gains on a common target]\label{t:common-target}
Under Assumption~\ref{as:lr}, $\pi^\star$ maximizes
$A_{K,h}(\pi)$ over rows $\pi=\mwshare q+\epsmix p_0$
with $q$ any probability distribution on $\methods$.
In particular, $g^\star(K,h)\ge0$. For every such row,
\begin{equation}\label{eq:common-additive}
\begin{aligned}
 A_{K,h}(\pi)-A_{K,h}(p_0)
 &\ge g^\star(K,h)-\Jrange
 \left[1-\big(1-\mwshare(1-q(m^\star))\big)^N\right]\\
 &\ge g^\star(K,h)-\Jrange N\mwshare(1-q(m^\star)).
\end{aligned}
\end{equation}
Measure the mass assigned to lower ranks relative to the uniform
prior by
\[
 \ell_z(q)=\max_{1\le j<D}\frac{D}{j}\sum_{i=1}^j q(m_z(i)).
\]
If $\ell_z(q)\le1$, then
\begin{equation}\label{eq:common-relative}
 A_{K,h}(\pi)-A_{K,h}(p_0)
 \ge \big(1-\ell_z(q)\big)g^\star(K,h).
\end{equation}
In particular, if $q(m^\star)\ge1-1/D$, the advantage over $p_0$ is at least
$[1-D(1-q(m^\star))]g^\star(K,h)$. It is strictly positive if
$q(m^\star)>1-1/D$ and $g^\star(K,h)>0$.
\end{theorem}

The relative bound uses concavity of the expected maximum in the
sampling row. When $\ell_z(q)<1$, any positive $g^\star(K,h)$
suffices for a strict advantage over $p_0$.

\Needspace{15\baselineskip}
\begin{corollary}[Editing ability after informative comparisons]\label{c:common-target}
Under the hypotheses of Theorem~\ref{t:concentration}, fix a context
$z$ before training. For $0<\delta<1$, put
\[
 c_t=\frac{D-1}{\delta}
 \exp\!\left\{-\frac{\eta d_{\rm ed}}2N_t^{\rm cmp}(z)\right\}.
\]
With probability at least $1-\delta$ over training, simultaneously
for $0\le t\le H$ and all feasible $K$ and attainable $h$ with
$\phi(h)=z$,
\begin{equation}\label{eq:common-hp}
 A_{K,h}(p_t(\cdot\mid z))-A_{K,h}(p_0)
 \ge g^\star(K,h)-\Jrange
 \left[1-\left(1-\mwshare\frac{c_t}{1+c_t}\right)^N\right].
\end{equation}
On the same event, if $c_t\le1/(D-1)$, the advantage over $p_0$ is at
least $\frac{1-(D-1)c_t}{1+c_t}g^\star(K,h)$. Thus it is strictly
positive for every such target with $g^\star(K,h)>0$ whenever
\begin{equation}\label{eq:common-count}
 N_t^{\rm cmp}(z)>
 \frac{2}{\eta d_{\rm ed}}\log\frac{(D-1)^2}{\delta}.
\end{equation}
\end{corollary}

Corollary~\ref{c:common-target} requires neither Assumption~\ref{as:order}
nor a step size that shrinks with $H$. The run may never supply
the comparisons required by \eqref{eq:common-count}. Even when it
does, the guarantee concerns a fresh round on a common target under
the fixed reference pool. It gives no ordering of the two training
trajectories at that step size.
Appendix~\ref{a:common-target} gives both proofs.

\paragraph{Editing ability on a common target.}
We revisit the nine-level model introduced in
Section~\ref{s:deadlines} to examine whether the learned
editor itself becomes better at improving a skill library.

After each training round, we evaluate the current editing
policy on the same initial library with utility zero and
the same feedback context, using fresh evaluation draws
independent of training. This evaluation includes all
training trajectories, including those that have already
reached the highest utility level.

Let $p_t(2\mid z)$ denote the sampling probability of
method~2 after $t$ training rounds. By
\eqref{eq:example-advance}, the probability of a successful
one-level improvement in a fresh round, averaged over
training histories, is
\[
    \mathbb E\!\left[r(p_t(2\mid z))\right].
\]
The corresponding expected one-round reference utility
gain is
\[
    \mathbb E\!\left[
    A_{K,h}(p_t(\cdot\mid z))
    \right]
    =
    \frac18\mathbb E\!\left[r(p_t(2\mid z))\right].
\]

\begin{figure}[!htbp]
    \centering
    \includegraphics[width=\linewidth]{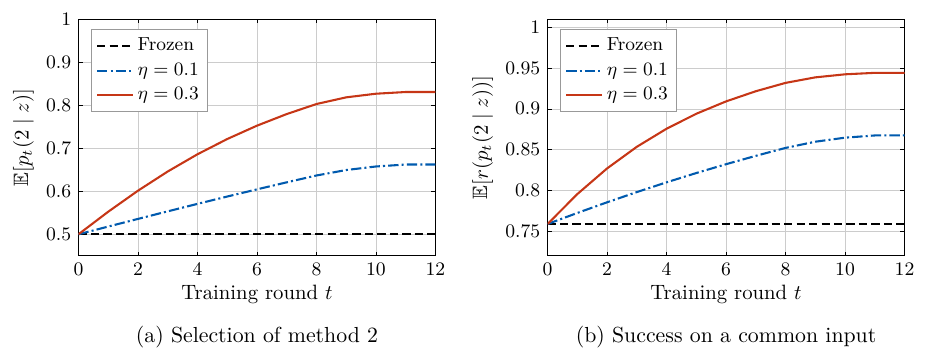}
    \caption{Editor-level performance in the nine-level
    skill library model.
    (a) Expected sampling probability of the higher-ranked
    diagnostic method.
    (b) Probability of a successful one-level improvement
    in a fresh editing round on the same initial library
    and feedback input. Both quantities are averaged over
    the training distribution.}
    \label{fig:editor-performance}
\end{figure}

As shown in Figure~\ref{fig:editor-performance},
the online editor progressively assigns more probability
to the higher-ranked diagnostic method. After $12$ training
rounds, the expected sampling probability of method~2
increases from $0.5$ to $0.6621$ and $0.8307$ for
$\eta=0.1$ and $\eta=0.3$, respectively.

This change in the editing policy translates into improved
performance on the common target. The probability of a
successful edit increases from $75.89\%$ under the frozen
editor to $86.75\%$ and $94.42\%$ under the two online
editors, respectively.

Together, Figures~\ref{fig:run-performance}
and~\ref{fig:editor-performance} illustrate the two
distinct aspects of recursive self-improvement studied
in this paper: improved performance along evolving
library trajectories and improved editing ability
on a common target.

\Needspace{10\baselineskip}
\section{Effects of ranking noise}\label{s:budget}

A return to the same context lets the editor use an earlier
comparison. It can also transmit an error in that comparison.
Since the ranking batch determines both the winner and the credit,
the two errors can be dependent. We isolate the effect of credit
error on the next selection.

\subsection{Bias and variation in method credit}\label{s:variance}

Write $\E_b$ for expectation given $\mathcal F_b$ and the observed context
$z_b$. These fix the active internal row $\nu_b$, the sampling row
$\pi_b$ and $\Lambda_b=\diag(1/\pi_b(m))_{m=1}^D$. Let
$\bar\Gamma_b=\E_b\Gamma_b$ be the mean reference credit. For a ranking
batch of size $s$, define
\[
 \bar\Gamma_{b,s}=\E_b\widehat\Gamma_b,\qquad
 \bar\Gamma_{b,s}^W=\E[\widehat\Gamma_b\mid\mathcal F_b,W_b],\qquad
 \bar\Gamma_{b,s}^C=\E[\widehat\Gamma_b\mid\mathcal C_b].
\]

Normalization can bias credit even when every estimated return
is unbiased. Theorem~\ref{t:variance} decomposes the mean squared
error around $\bar\Gamma_b$ into squared bias and variation due
to the shared schedule, diagnostic proposals and ranking batch.
At $s=n$ the bias and ranking terms vanish. Schedule and proposal
variation can persist. Appendix~\ref{a:variance} also gives a
batch size for joint control of credit error and selection loss.

\subsection{Sensitivity of the next selection}\label{s:cost-of-scoring}

For the online editor and $0\le b\le H-2$, keep the actual winner $K^+=K^{(b+1)}$ in
both continuations. Compare the internal table $\mathcal Q_{b+1}$ with
$\mathcal Q_{b+1}^\circ$, obtained by replacing $\widehat\Gamma_b$
by $\Gamma_b$ in \eqref{eq:editor-update}. Mix both tables with the
same exploration distribution to form the sampling tables
$\mathcal P_{b+1}$ and $\mathcal P_{b+1}^\circ$. Only their rows
for $z_b$ can differ. For $v\in\mathbb R$, write
\begin{equation}\label{eq:next-diff}
 \epsilon_b^{\rm next}(v)=\left|\E\!\left[
 P^{\rm sel}_{\mathcal P_{b+1}}(K^+,v)-P^{\rm sel}_{\mathcal P_{b+1}^\circ}(K^+,v)
 \,\middle|\,\mathcal C_b\right]\right|.
\end{equation}
Let $\delta_b^{\rm lib}$ be the probability, conditional on $\mathcal C_b$,
that two independent ranking draws select different libraries under
the fixed tie rule in \eqref{eq:inherit}.
Write $\omega_K(h)$ for the probability of initial feedback $h$ in a fresh
round from $K$. Sums over $h$ include only records with $\omega_K(h)>0$.
The largest probability of revisiting $z_b$ among the
current endpoints is
\[
 \varrho_b=\max_{K\in\mathcal L_b}\sum_{h:\,\phi(h)=z_b}\omega_K(h).
\]

\begin{theorem}[Effect of credit error]\label{t:next}
Let $e_{b,s}=\frac12\big(\E[\|\widehat\Gamma_b-\Gamma_b\|_1^2\mid\mathcal C_b]\big)^{1/2}$
as in Proposition~\ref{p:noise} and put
\[
 \chi_b=\frac{\eta_b\sqrt{N\mwshare}}{\pi_{b,\min}}\,e_{b,s},
 \qquad
 \chi_b^{\rm bias}=\frac{\eta_b\sqrt{N\mwshare}}{2\pi_{b,\min}}\,
 \|\bar\Gamma_{b,s}^C-\Gamma_b\|_1 .
\]
For every $v\in\mathbb R$,
\begin{equation}\label{eq:next}
 \epsilon_b^{\rm next}(v)\le\varrho_b
 \min\left\{1-\epsmix^N,\ \frac{\chi_b}{2},\
 \chi_b\sqrt{\delta_b^{\rm lib}}+\frac{\chi_b^{\rm bias}}{2}
 +\frac{\chi_b^2}{2}\right\}.
\end{equation}
Multiplying this bound by $\Jrange$ bounds the absolute difference
between the two conditional means of $\J(K^{(b+2)})$ given $\mathcal C_b$.
\end{theorem}

If the next context cannot be $z_b$, both updates give the same law for
the next selection. A fixed winner across ranking draws removes the
term involving $\delta_b^{\rm lib}$, but conditional bias can still
produce a first-order effect. If the winner is fixed and
$\bar\Gamma_{b,s}^C=\Gamma_b$, the bound is quadratic in the step size.
The exploration floor $\pi_{b,\min}\ge\epsmix/D$ limits the
amplification of credit error.

\Needspace{20\baselineskip}
\section{Conclusion}\label{s:conclusion}

We developed a finite-budget theory of recursive self-improvement through the joint evolution of agent skill libraries and context-dependent skill editors. Our analysis distinguishes the incremental value of learning an editing policy from the progress obtainable by repeated editing and selection under a frozen policy. Under the stated structural assumptions, the run-level comparison identifies when historical credit is useful: informative comparisons must recur in a context where exploiting them
has positive continuation value. This yields strict improvement criteria, stochastic ordering of capped hitting times, and a proposal-budget advantage at prescribed success probabilities. Separately, editor concentration and common-target evaluation show when the learned editor itself improves at editing. These two forms of improvement need not coincide outside the analyzed regimes. Extending the theory beyond a fixed
family of diagnostic methods, relaxing context-wise ordering, and bridging the small step run-level regime with substantial long-run editor adaptation remain important directions.

\section{Open Problems}\label{s:Open Problems}

Our work leaves several open questions.

First, can our theory of joint evolution be extended to more general systems for recursive self-improvement in agents? In this work, we primarily study the joint evolution of skill libraries and skill editors, assuming that the agent's base model, execution framework, and skill retrieval and composition mechanisms remain fixed. However, self-improvement in agents can also occur at multiple levels, including the agent harness, memory systems, and context engineering. A natural direction is to incorporate these evolvable components into a unified mathematical framework and investigate the performance gains arising from their joint evolution. In fact, even when considering only the joint evolution of skill libraries and memory systems, establishing rigorous performance guarantees appears to be quite challenging.

Second, can agents autonomously learn how to partition feedback into contexts while retaining theoretical guarantees for recursive self-improvement? In this work, we assume that the mapping from execution feedback to contexts is fixed in advance and that diagnostic methods admit a consistent ranking within each context. However, in practice, determining which historical experiences are worth reusing is itself a learning problem. An overly fine partition may leave few opportunities to reuse historical experience, whereas an overly coarse partition may group together feedback records that favor different diagnostic methods. A natural direction is to allow the editor to adaptively merge or subdivide feedback contexts based on past execution feedback and editing outcomes. The difficulty here is that the partition itself influences the editor's decisions, thereby altering the evolutionary path of the skill library and the distribution of feedback available in subsequent rounds. Characterizing the joint evolution of skill libraries, skill editors, and feedback context representations, and establishing rigorous performance guarantees for this more general form of recursive self-improvement, therefore remain important open problems.

Third, can library-level superiority guarantees be extended beyond the local-perturbation regime? Our strict-improvement results in Sections~\ref{s:batch} and~\ref{s:mw-scale} rely on small cumulative updates around the frozen editor, whereas editor concentration in Section~\ref{s:concentration} requires substantial cumulative weight shifts away from the initial prior. Establishing noninferiority and strict improvement in this non-local regime is challenging because large policy shifts strongly couple past updates, inherited library trajectories, and future context visits. Developing global analytical techniques to bridge these two regimes remains an open problem.

\clearpage

\appendix

\section{Proofs for the joint evolution of libraries and editors}\label{a:proofs}

\subsection{Evolution of the editor and ranking errors}\label{a:training}

\begin{proof}[Proof of Theorem~\ref{t:drift}]
We have $\sum_g\widehat{\widetilde A}_g=0$ and
$\sum_g \widehat{\widetilde A}_g^2\le N$, including when all returns agree. Hence
$\|\widehat\Gamma_b\|_1\le N^{-1}\sum_g|\widehat{\widetilde A}_g|\le1$ by Cauchy--Schwarz.
The credit vector sums to zero, so any subset sum has magnitude at most
half its $\ell_1$ norm. Applying this to singletons proves the bound on
$\widehat g_b$. Since $\sum_{g'}(\widehat{\widetilde A}_g-\widehat{\widetilde A}_{g'})=N\widehat{\widetilde A}_g$, summing over
$g\in\mathcal B_{b,j}$ and cancelling the terms within this set gives
\eqref{eq:cross}. The same proof applies to the reference credit.

Given $\mathcal F_b,W_b$, the labels and diagnostic scores are exchangeable
across positions, also after drawing a common ranking batch. Each term
in the average defining $\widehat\Gamma_b(m)$ has expectation
$\pi_b(m)\widehat\mu_{b,m}$. Dividing by $\pi_b(m)$ gives the first
identity in \eqref{eq:drift}. The zero sum implies
$\sum_m\pi_b(m)\widehat\mu_{b,m}=0$. Subtract this mean from each
$\widehat\mu_{b,m}$ before summing over the upper set. Terms with both
labels in that set cancel, giving the second identity. The argument
also gives the two reference identities.

For the reference comparison, let $\boldsymbol U=(U_1,\ldots,U_{N-1})$ denote the
other diagnostic returns and $\bar U$ their mean. Given $\mathcal F_b,W_b$,
$\boldsymbol U$ is independent of the first label and return. The normalized
advantage of the first entry of $(x,\boldsymbol U)$ is
\[
 \psi(x,\boldsymbol U)=\frac{(N-1)(x-\bar U)}
 {\sqrt{N\sum_{i=1}^{N-1}(U_i-\bar U)^2+(N-1)(x-\bar U)^2}},
\]
with value zero if the denominator vanishes. For fixed $\boldsymbol U$ this is
nondecreasing in $x$, including when the entries of $\boldsymbol U$ coincide.
Let $r_m(x)$ denote the conditional mass of reference return $x$ under
method $m$. Summing \eqref{eq:lr} over endpoints with returns $x>y$
gives $r_m(x)r_\ell(y)\ge\gamma r_m(y)r_\ell(x)$ for $m>_{z_b}\ell$.
Consequently, with the expectation over $\boldsymbol U$ at the fixed history and schedule,
\[
 \mu_{b,m}-\mu_{b,\ell}
 =\sum_{x>y}\big[r_m(x)r_\ell(y)-r_m(y)r_\ell(x)\big]
 \E[\psi(x,\boldsymbol U)-\psi(y,\boldsymbol U)]\ge0 .
\]
For \eqref{eq:row-derivative}, hold the input row and the record fixed
and differentiate the online update map \eqref{eq:editor-update} at zero.
Even on a frozen record this derivative describes a hypothetical update.
For the internal weights it equals
$\nu_b(m)(\widehat g_b(m)-\sum_\ell\nu_b(\ell)\widehat g_b(\ell))$.
Mixing multiplies this derivative by $\mwshare$, giving
\eqref{eq:row-derivative}. At the initial row,
$\sum_\ell p_0(\ell)\widehat g_b(\ell)=\sum_\ell\widehat\Gamma_b(\ell)=0$,
which gives the stated reduction.
\end{proof}

\begin{proposition}[Ranking and credit errors]\label{p:noise}
For either run, let $e_{b,s}\ge0$ be the conditional root mean square
error defined below. Given the complete record before ranking,
\begin{equation}\label{eq:noise-control}
 \begin{aligned}
 \Pr(\J(K^{(b+1)})<\J(K_b^\star)\mid\mathcal C_b)&\le \rankerr_s,\\
 e_{b,s}^2:=\E\!\left[\frac{\|\widehat\Gamma_b-\Gamma_b\|_1^2}{4}
               \,\middle|\,\mathcal C_b\right]&\le e_s^2.
 \end{aligned}
\end{equation}
For a frozen run the update is computed only for analysis.
\end{proposition}

\begin{proof}
Given $\mathcal C_b$, put $\epsilon(K)=\widehat J_{b,s}(K)-\J(K)$.
The finite-population calculation in Proposition~\ref{p:paired}
applied to $j_i(K)$ gives
\[
 \E[\epsilon(K)\mid\mathcal C_b]=0,\qquad
 \E[\epsilon(K)^2\mid\mathcal C_b]
 =\xi_s^2\,\frac1n\sum_i(j_i(K)-\J(K))^2\le \sigma^2\xi_s^2.
\]
Fix one reference maximizer of the group before drawing $\Iend$.
Every strictly worse endpoint that ties or beats it in observed
score must have an error exceeding the maximizer's error by at least
$d_{\min}$. The conditional second moment of the difference is at
most $4\sigma^2\xi_s^2$. Markov's inequality for its square and a
union bound over at most $2N-1$ competitors yield $\rankerr_s$.

Let $x,y$ be the vectors of diagnostic endpoint scores on the ranking
batch and on the full pool. Put $u_x=x-\bar x\ind_N$ and
$u_y=y-\bar y\ind_N$, where $\ind_N$ is the vector of ones.
The common starting score cancels. With $\operatorname{unit}(v)=v/\|v\|_2$ for nonzero
vectors and $\operatorname{unit}(0)=0$, the two vectors of normalized advantages are
$\sqrt N\,\operatorname{unit}(u_x)$ and $\sqrt N\,\operatorname{unit}(u_y)$. If at least one vector is nonzero,
\[
 \|\operatorname{unit}(u_x)-\operatorname{unit}(u_y)\|_2\le
 \frac{2\|u_x-u_y\|_2}{\max\{\|u_x\|_2,\|u_y\|_2\}} .
\]
Indeed, if $\|u_x\|_2\ge\|u_y\|_2>0$, insert $u_y/\|u_x\|_2$ and use
the reverse triangle inequality. The case of a zero vector is immediate.
The denominator is at least $\sqrt N\,\sigma_{\rm grp}$ whenever
it is positive. Grouping coordinates by label, applying Cauchy--Schwarz
and using $\|u_x-u_y\|_2\le\|x-y\|_2$ give
\begin{equation}\label{eq:tv-error}
 \max_{1\le j<D}|\widehat D_{b,j}-D_{b,j}|
 \le\frac{\|\widehat\Gamma_b-\Gamma_b\|_1}{2}
 \le\frac{\|\operatorname{unit}(u_x)-\operatorname{unit}(u_y)\|_2}{2}
 \le\frac{\|x-y\|_2}{\sqrt N\,\sigma_{\rm grp}} .
\end{equation}
The first inequality uses the zero sum. If both centered vectors
vanish, both credits are zero. Squaring and averaging the last bound
uses only the individual score second moments above. Since both credit
norms are at most one, the half-distance is also at most one. Together
these bounds yield \eqref{eq:noise-control} without any unbiasedness
assumption on the normalized credit.
\end{proof}

\subsection{Comparisons along frozen paths}\label{a:global}

\begin{proof}[Proof of Lemma~\ref{l:swap}]
Fix $r<b$ and a rank cut $j$. Retain the schedules, labels,
endpoints, ranking batches and inherited libraries through round
$b-1$, together with $h_b$. Integrate out the private script draws
and exploration coins. For each unordered pair of positions
$\{i,k\}$ in round $r$, consider records with one label
$m\in\mathcal M_{z_r,>j}$ and one label $\ell\notin\mathcal M_{z_r,>j}$.
In each record, let $g$ and $g'$ be the positions in $\{i,k\}$ carrying
labels $m$ and $\ell$, respectively. The pair contributes
$(\widetilde A_{r,g}-\widetilde A_{r,g'})/N^2$ to $D_{r,j}$ and $[\widetilde A_{r,g}-\widetilde A_{r,g'}]_+/N^2$ to
$P_{r,j}$. Other label configurations contribute zero.

We match each record with $\widetilde A_{r,g}<\widetilde A_{r,g'}$ to a record in which
the two labels receive each other's diagnostic returns. To keep the
inherited library fixed, let
\[
 t_a=\max_{g\in[N]}\widehat J_{r,s}(K_{r,g}^a),
 \qquad a\in\{\mathrm{diag},\mathrm{mix}\}.
\]
The proposal indices place all diagnostic proposals first. Apply
the following transformation at positions $i,k$, keeping the ranking
batch and all other positions fixed.
\begin{itemize}
\item If $t_{\mathrm{mix}}>t_{\mathrm{diag}}$, exchange the two diagnostic endpoints.
The winning mixed proposal keeps its index and endpoint.
\item If $t_{\mathrm{diag}}\ge t_{\mathrm{mix}}$, keep the diagnostic endpoints in
place and exchange the two labels together with their mixed endpoints.
The winning diagnostic proposal keeps its index and endpoint, including
when the two maxima tie.
\end{itemize}
Each transformation preserves both maxima and is its own inverse.
It preserves the multiset of diagnostic returns, so $\widetilde A_{r,g}-\widetilde A_{r,g'}$ changes
sign with its magnitude unchanged. The inherited path and all
feedback records through $h_b$ are unchanged. Thus the matching
stays within each value of the history generating $\mathcal I_b$.

Let $K',K''$ be the two diagnostic endpoints with $\J(K')>\J(K'')$.
In the negative record $m$ receives $K''$. In its positive
counterpart $m$ receives $K'$. Conditional on the starting library
and schedule, the labels are independent draws from a common row.
Their joint mass is unchanged, and each mixed endpoint remains
paired with its original label. Conditional independence of all
endpoints given the schedule, library and labels therefore reduces
the comparison of round probabilities to
\[
 f_m(K')f_\ell(K'')\ \ge\ \gamma f_m(K'')f_\ell(K'),
\]
where the common input is $(K^{(r)},W_r)$. This is
\eqref{eq:lr}. All later frozen draws have the same likelihood
on the two records. In particular, every negative contribution
has a distinct positive counterpart with at least $\gamma$ times
its probability for this pair of positions.

Conditional on $\mathcal I_b$, the expected negative part is
therefore at most $\gamma^{-1}$ times the expected positive part.
Summing over unordered pairs gives the lower bound. The upper
bound holds on every record.
\end{proof}

\subsection{Continuation values and one-round comparisons}\label{a:comparison}

\begin{proof}[Proof of Lemma~\ref{l:methods}]
Fix a positive-probability schedule $w$ consistent with $K,h$.
Let $U_v=\{K':\J(K')\ge v\}$ within $\K$, and write
$t_m=\sum_{K'\in U_v} f_m(K'\mid K,w)$. For $m>_{\phi(h)}\ell$,
summing \eqref{eq:lr} over $K'\in U_v$ and $K''\notin U_v$ gives
\[
 t_m(1-t_\ell)\ge\gamma(1-t_m)t_\ell\ge (1-t_m)t_\ell .
\]
Thus $t_m\ge t_\ell$, including the cases of zero or unit probability.
Let $t_{\rm exp}$ be the probability of reaching $U_v$ after
validation when the script comes from $P_{\rm exp}(\cdot\mid K)$.
It is independent of the method label at this fixed schedule.
By \eqref{eq:mix} and conditional independence, the probability
that both endpoints of a pair with label $m$ miss $U_v$ is
\[
 (1-t_m)\big[1-\lambda t_m-(1-\lambda)t_{\rm exp}\big].
\]
Both factors are nonnegative and nonincreasing in rank. Given $w$
and all labels, the probability that all pairs miss is the product
of their miss probabilities. Raising one rank cannot increase that
product. Given $K,h$, the schedule law is unchanged by the label
choice. Averaging over that law proves the claim.
\end{proof}

\hhead{Order of the continuation values}
The pointwise minimum in \eqref{eq:envelope} is a nonincreasing tail
with jumps only in $\levels$ and limiting values one and zero,
so it defines a probability law on $\levels$. Increasing $y$ restricts the set of competitors
and can only increase these tails. Under Assumption~\ref{as:order}, if the maximum law is ordered, the minimum at $\J(K)$
equals the right side of \eqref{eq:sandwich}. If the selected law
is ordered, every candidate in the minimum dominates the left side.
Thus $P$ preserves the order of utilities. Backward induction in
\eqref{eq:utility-value} and \eqref{eq:time-value} gives nondecreasing
endpoint values with ranges at most $\Jrange$ and $H-b$, respectively.
Indeed, averaging preserves the terminal utility interval. In the time
recursion, a later hit earns at most $H-b-1$ and a miss earns zero.

In the rest of this subsection and in Appendix~\ref{a:finite}, we
give the common argument for the two theorems. For terminal utility
take $\mathsf U=\J(K^{(H)})$, $v_b=v_b^{\mathrm J}$, $V_b=V_b^{\mathrm J}$,
$Z_b=1$ and $L_b=\Jrange$. For time take $\mathsf U=H+1-T(u)$,
$v_b=v_b^{\mathrm T}$, $V_b=V_b^{\mathrm T}$,
$Z_b=\ind\{T(u)>b\}$ and $L_b=H-b$. In both cases $S_{b,j}$ denotes
the corresponding sensitivity at $(K^{(b)},h_b)$.
For a label vector $\boldsymbol m$ define
\[
 \Phi_b(K,h,\boldsymbol m)=
 \E[v_b(\J(K_b^\star))\mid K^{(b)}=K,\ h_b=h,\ \boldsymbol M_b=\boldsymbol m].
\]
Use the one-round law at $K$. Given $K,h$, the remaining schedule
is independent of the labels. Averaging over the last $N-1$ labels
under $p_0$ gives the expectation in \eqref{eq:sensitivity}.
The value $\J(K_b^\star)$ is the maximum reference score.
Its conditional law is invariant under permutations of the label
positions, since the pairs use the same conditional laws. Hence
$\Phi_b$ is symmetric even when the identity of the maximizing
library depends on the proposal order.
Lemma~\ref{l:methods} and monotonicity of $v_b$ make $\Phi_b$
nondecreasing in each method rank with the other labels fixed.
Thus $S_{b,j}\ge0$, and telescoping
over $j$ gives $\sum_j S_{b,j}\le L_b$.

\hhead{Actual continuation under frozen sampling}
Condition on the past through the start of round $b$ and on $h_b$.
At an active round ($Z_b=1$), let $V_{b,s,i}^{\rm act}(m)$ be the
conditional mean of $\mathsf U$ with $M_{b,i}=m$, all
other labels drawn from $p_0$, and frozen sampling with actual
selection thereafter. The tie rule can make this mean depend on $i$.
Define
\[
 V_{b,s}^{\rm act}(m)=\frac1N\sum_{i=1}^N V_{b,s,i}^{\rm act}(m),
 \qquad
 V_b^{\rm ideal}(m)=\E_m^{K^{(b)},h_b}[v_b(\J(K_b^\star))].
\]
By symmetry of $\Phi_b$, fixing any one position to $m$ gives
the same ideal value. For the time objective when $T(u)\le b$,
set all these values to $H+1-T(u)$. Consequently
\[
 V_b^{\rm ideal}(m_{z_b}(j+1))-V_b^{\rm ideal}(m_{z_b}(j))
 =Z_b S_{b,j}.
\]
We claim that
\begin{equation}\label{eq:continuation-error}
 0\le V_b^{\rm ideal}(m)-V_{b,s}^{\rm act}(m)\le \rankerr_s \sum_{d=b}^{H-1}L_d
 \quad\text{for every }m .
\end{equation}

Indeed, in an ordinary frozen round $d$, the upper and lower tails
in \eqref{eq:sandwich} differ by at most $\rankerr_s$, by
Proposition~\ref{p:noise}. Consequently the mean of $v_d$ under
$P(\J(K),\cdot)$ exceeds that under actual selection by between zero
and $L_d \rankerr_s$. This follows by writing a nondecreasing function as
a constant plus a nonnegative sum of upper-tail indicators.
Working backwards, the actual future value starting at any active
library at round $d$ is below $V_d(\J(K))$ by at most
$\rankerr_s\sum_{i=d}^{H-1}L_i$. The induction starts with zero error at
$H$. A hit ends the comparison for the time objective. For the
current round $b$, fix $M_{b,i}=m$ at any position $i$. The selected
utility is at most the maximum and differs from it with probability
at most $\rankerr_s$, since the bound holds conditional on the whole
group before ranking. Thus the current loss in expected $v_b$ is
at most $L_b\rankerr_s$. Applying the induction at the selected
library in round $b+1$ gives the bound in
\eqref{eq:continuation-error} for each $V_{b,s,i}^{\rm act}$.
Averaging over $i$ proves the claim. On an inactive round the two
values are identical by definition.

\subsection{First variation and the finite-step loss}\label{a:finite}

The ranges of $v_b^{\mathrm J}$ and $v_b^{\mathrm T}$ are bounded by
$\Jrange$ and $H-b$, respectively.
Put $\quadmix=\mwshare(1+\mwshare)/(8\underline p^{\,2})$.
The coefficients for ranking error, credit error and the finite-step
remainder are, respectively,
\begin{equation}\label{eq:gain-coefficients}
\begin{aligned}
 A_{\mathrm J}&=\frac{\mwshare N\Jrange}{2}\sum_{b=1}^{H-1}w_b(H-b),
 & A_{\mathrm T}&=\frac{\mwshare N}{4}\sum_{b=1}^{H-1}w_b(H-b)(H-b+1),\\
 B_{\mathrm J}&=\mwshare N\Jrange\sum_{b=1}^{H-1}w_b,
 & B_{\mathrm T}&=\mwshare N\sum_{b=1}^{H-1}w_b(H-b),\\
 C_{\mathrm J}&=\quadmix N\Jrange \sum_{b=1}^{H-1}w_b^2,
 & C_{\mathrm T}&=\quadmix NH\sum_{b=1}^{H-1}w_b^2.
\end{aligned}
\end{equation}
The sampling derivative at the frozen row contributes $\mwshare$ to
each first-order term. The quadratic terms use the floor $\underline p$.

\begin{proof}[Proof of Theorems~\ref{t:performance} and~\ref{t:time}]
Use $\mathsf U,v_b,V_b,Z_b,L_b$ as in Appendix~\ref{a:comparison}. Put
$\mathsf U_s(\eta)=\E_{\eta,s}\mathsf U$ and $d(s)=\mathsf U_s'(0^+)$.
For utility, $d(s)=d_{\mathrm J,s}$. For time, $d(s)=d_{\mathrm T,s}$
since the reward subtracts $T(u)$ from a constant.
On a frozen trajectory retain the record
\[
 \mathsf{Rec}=
 \left(W_b,\boldsymbol M_b,(K_{b,i}^{\rm idx})_{i=1}^{2N},
       I_b^{\rm rank},K^{(b+1)}\right)_{b=0}^{H-1}.
\]
Given $K^{(0)}$ and the fixed reference pool, $W_b$ determines the
feedback at $K^{(b)}$. Retaining the entire ranking batch lets us
recover every diagnostic score, including those of losing proposals.
Thus $\mathsf{Rec}$ determines all $z_b$ and $\widehat\Gamma_b$.
Integrating out the scripts and branch coins leaves a finite record
space. Replay \eqref{eq:editor-update} at scale $\eta$, writing
$\nu_b^\eta$ and $\pi_b^\eta$ for the internal and sampling rows.
Normalization factors cancel across visits to the same context, giving
\begin{equation}\label{eq:replay}
 u_b^\eta(m)=\eta\!\sum_{\substack{r<b\\z_r=z_b}}\!
 a_r\frac{\widehat\Gamma_r(m)}{\pi_r^\eta(m)},\qquad
 \nu_b^\eta(m)=\frac{p_0(m)e^{u_b^\eta(m)}}{\sum_\ell p_0(\ell)e^{u_b^\eta(\ell)}},
 \qquad \pi_b^\eta=\mwshare\nu_b^\eta+\epsmix p_0 .
\end{equation}
Only label probabilities differ between the two record laws.
They are positive by \eqref{eq:class}. The likelihood ratio and its score are
\begin{align}
 \mathcal L(\eta)&=\prod_{b=1}^{H-1}\prod_{i=1}^N
       \frac{\pi_b^\eta(M_{b,i})}{p_0(M_{b,i})},\label{eq:likelihood}\\
 \mathsf S&=\left.\frac{d}{d\eta}\log\mathcal L(\eta)\right|_{\eta=0^+}
   =\mwshare\sum_{b=1}^{H-1}\sum_{i=1}^N
     \sum_{\substack{r<b\\ z_r=z_b}}
      a_r\frac{\widehat\Gamma_r(M_{b,i})}{p_0(M_{b,i})}.
       \label{eq:score}
\end{align}
Round zero contributes a factor of one. On a fixed record each
$\widehat\Gamma_r$ is fixed. Write $\dot u_b=\left.\partial_\eta
u_b^\eta\right|_{0^+}$ and let $\E_{\rm lab}$ average a single label from $p_0$.
The factor $\eta$ in \eqref{eq:replay} gives
$\dot u_b(m)=\sum_{r<b:\,z_r=z_b}a_r\widehat\Gamma_r(m)/p_0(m)$.
Since $\E_{\rm lab}\dot u_b=0$, the log normalizer has zero derivative.
Thus $\left.\partial_\eta\log\pi_b^\eta(m)\right|_{0^+}
=\mwshare\dot u_b(m)$, proving \eqref{eq:score}.
Also $\E_{\frs}\mathcal L(\eta)=1$, $\mathcal L(0)=1$ and
$\E_{\frs}\mathsf S=0$.

\hhead{Derivative}
Differentiate $\E_{\eta,s}\mathsf U=\E_{\frs}[\mathsf U\mathcal L(\eta)]$ at zero.
Condition on the past and $h_b$ before integrating a single label
in \eqref{eq:score}. At this point the event $z_r=z_b$ is measurable.
At position $i$ the label mass cancels the denominator, leaving
$\sum_m\widehat\Gamma_r(m)V_{b,s,i}^{\rm act}(m)$.
Summing over positions gives $N$ times their average. Hence
\begin{equation}\label{eq:derivative}
 d(s)=\E_{\frs}[\mathsf U\mathsf S]
   =\mwshare N\sum_{b=1}^{H-1}\sum_{r<b}a_r
     \E_{\frs}\!\left[\ind\{z_r=z_b\}
      \sum_m \widehat\Gamma_r(m) V_{b,s}^{\rm act}(m)\right].
\end{equation}
For a zero-sum vector $x$, its scalar product with any vector of
range at most $\ell$ has absolute value at most $\ell\|x\|_1/2$.
Replacing $V_{b,s}^{\rm act}$ by $V_b^{\rm ideal}$ in a single scalar product costs at
most $\tfrac12\rankerr_s \sum_{d=b}^{H-1}L_d$ by \eqref{eq:continuation-error}.
Replacing $\widehat\Gamma_r$ by $\Gamma_r$ then costs at most
$L_b e_s$ in expectation by \eqref{eq:noise-control}.
Both bounds apply after multiplication by $\ind\{z_r=z_b\}$. We
bound the absolute error first, then drop the indicator and take
expectations. This allows the earlier credit error and the
later context to be dependent.

On $\{z_r=z_b\}$ the two rankings agree. Summing by parts in this
order and using $\sum_m\Gamma_r(m)=0$ gives
\[
 \sum_m\Gamma_r(m)V_b^{\rm ideal}(m)
 = Z_b\sum_{j=1}^{D-1}S_{b,j}D_{r,j}.
\]
Each $\ind\{z_r=z_b\}Z_b S_{b,j}$ is nonnegative and
$\mathcal I_b$-measurable. Apply Lemma~\ref{l:swap} and sum the
two errors with weights $\mwshare Na_r$. The resulting lower bound is
\[
 d(s)\ge\mwshare Nc_\gamma\sum_{b=1}^{H-1}\E_{\frs}
 \left[ Z_b\sum_{r<b}a_r\ind\{z_r=z_b\}\sum_{j=1}^{D-1}S_{b,j}P_{r,j}\right]
 -\mwshare N\sum_{b=1}^{H-1}w_b\left(\frac{\rankerr_s}{2}\sum_{d=b}^{H-1} L_d
       +L_b e_s\right).
\]
For utility the inner range sum is $(H-b)\Jrange$.
For time it is $(H-b)(H-b+1)/2$. Substituting the signals in
\eqref{eq:leading} gives \eqref{eq:slope} and \eqref{eq:slope-time}.
At $s=n$ the two errors vanish. The exact first variation is then
\eqref{eq:full-derivative}, with the activity indicator and
sensitivity for the chosen objective.

\hhead{A bound for any finite step}
Choose a constant $U_{\min}$ so that $0\le \mathsf U-U_{\min}\le L_0$.
Since $\mathcal L(\eta)-1\ge\log\mathcal L(\eta)$,
\begin{align}
 \mathsf U_s(\eta)-\mathsf U_s(0)
 &=\E_{\frs}[(\mathsf U-U_{\min})(\mathcal L(\eta)-1)]\notag\\
 &\ge\eta d(s)-\mathcal R(\eta,s),\qquad
 \mathcal R(\eta,s)=L_0\E_{\frs}\!\left[(\eta\mathsf S-\log\mathcal L(\eta))_+\right].
 \label{eq:remainder}
\end{align}
The right side uses only frozen records and the replayed probabilities.
Applying the same argument to $-\mathsf U$ leaves the range bound unchanged.
Thus for every finite $\eta\ge0$,
\begin{equation}\label{eq:absolute-remainder}
 |\mathsf U_s(\eta)-\mathsf U_s(0)-\eta d(s)|\le\mathcal R(\eta,s).
\end{equation}

\hhead{An explicit quadratic bound}
Condition on the frozen prefix through $h_b$. Write $M\sim p_0$ for
one label, $v=u_b^\eta$ and $\ell_b=\eta w_b/\underline p$.
The range of $v$ is at most $\ell_b$ by Theorem~\ref{t:drift} and
$\pi_r^\eta(m)\ge\underline p$. Concavity of the logarithm gives
\[
 \log\frac{\pi_b^\eta(M)}{p_0(M)}
 \ge\mwshare\big(v(M)-\log\E_{\rm lab} e^v\big),\qquad
 \log\E_{\rm lab} e^v-\E_{\rm lab} v\le\ell_b^2/8 .
\]
For the second inequality, the second derivative of
$t\mapsto\log\E_{\rm lab} e^{tv}$ is the variance of $v$ under the law
proportional to $p_0 e^{tv}$. It is at most $\ell_b^2/4$.
Integrating twice on $[0,1]$ proves the claim. Under the same law the
derivative of the mass of any set is the covariance of its indicator
with $v$. Its absolute value is at most $\ell_b/4$ by Cauchy--Schwarz.
Integrating once and mixing with $p_0$ therefore gives
\begin{equation}\label{eq:prob-control}
 \max_m|\pi_r^\eta(m)-p_0(m)|\le\mwshare\ell_r/4
 \qquad(0\le r\le b)
\end{equation}
by applying this argument to each prefix $r$.

Put $\Delta_b^{\rm log}=\eta\dot u_b-u_b^\eta$. By \eqref{eq:replay},
\begin{align*}
 \E_{\rm lab}|\Delta_b^{\rm log}|&\le\eta\sum_{\substack{r<b\\z_r=z_b}}a_r
 \sum_m|\widehat\Gamma_r(m)|
 \frac{|\pi_r^\eta(m)-p_0(m)|}{\pi_r^\eta(m)}
 \le\frac{\mwshare\eta}{4\underline p}\sum_{r<b}a_r\ell_r
 \le\frac{\mwshare\ell_b^2}{8},
\end{align*}
since $\sum_{r<b}a_r w_r\le w_b^2/2$.
As $\E_{\rm lab}\dot u_b=0$, the excess of the linear approximation over the
log likelihood for one draw is bounded above by
$\mwshare(\Delta_b^{\rm log}(M)-\E_{\rm lab} \Delta_b^{\rm log}+\ell_b^2/8)$. Using
$\E_{\rm lab}\pos{\Delta_b^{\rm log}-\E_{\rm lab} \Delta_b^{\rm log}}=\E_{\rm lab}|\Delta_b^{\rm log}-\E_{\rm lab} \Delta_b^{\rm log}|/2\le\E_{\rm lab}|\Delta_b^{\rm log}|$ gives
\[
 \E_{\rm lab}\pos{\eta\mwshare\dot u_b(M)-\log\frac{\pi_b^\eta(M)}{p_0(M)}}
 \le\frac{\mwshare(1+\mwshare)}8\ell_b^2 .
\]
Summing over labels and rounds by subadditivity of the positive part yields
\[
 \mathcal R(\eta,s)\le\eta^2\quadmix NL_0\sum_{b=1}^{H-1}w_b^2 .
\]
For terminal utility $L_0=\Jrange$, yielding \eqref{eq:performance}.
For the time reward $L_0=H$ and $\mathsf U_s(\eta)-\mathsf U_s(0)=
\E[T_\ffr(u)]-\E[T_\fon(u)]$, yielding \eqref{eq:performance-time}.
Finally, $|\J(K)-J(K)|\le\varepsilon_n$ holds for each realized
library. Applying this once per run proves the population bound.
\end{proof}

\subsection{Full ranking and batch size guarantees}\label{a:full-batch}

\begin{proof}[Proof of Theorems~\ref{c:full} and~\ref{t:full-time}]
At $s=n$ both $\rankerr_n$ and $e_n$ vanish. Equations
\eqref{eq:performance} and \eqref{eq:performance-time} give
\eqref{eq:full} and \eqref{eq:full-time}. Applying
Lemma~\ref{l:swap} to \eqref{eq:full-derivative} as in
Section~\ref{s:batch} gives \eqref{eq:gain-sandwich}.
All terms in \eqref{eq:weight} are nonnegative. The utility sum is
positive in expectation exactly under \eqref{eq:opportunity}. The
time sum also requires $T(u)>b$, giving \eqref{eq:opportunity-time}.
In either case a positive signal implies a positive range bound and
some $w_b>0$, so the corresponding quadratic coefficient is positive.
The respective strict bounds follow by factoring out $\eta$.
When a signal vanishes, Proposition~\ref{p:support} proves equality
under Assumption~\ref{as:support} without using either theorem.
Taking the common minimum over the applicable positive cutoffs
proves \eqref{eq:noninferiority}, including both strictness claims.
\end{proof}

\Needspace{9\baselineskip}
\hhead{A benchmark independent of the ranking size}
For batch design we need a signal that stays fixed as $s$ varies.
Write $\E_{\ffr,\max,\rho}$ for a frozen run that always inherits
a maximizer of $\J$ among the endpoints. Only this auxiliary benchmark
allows a more general tie rule. Its rule $\rho$ can use
all past and current data and fresh randomness, but no future draws.
It can simulate a ranking batch of any size. Define
\begin{equation}\label{eq:uniform-signal}
\begin{aligned}
 \underline{\mathcal G}_{\mathrm J}
 &=\mwshare Nc_\gamma\sum_{b=1}^{H-1}\inf_\rho \E_{\ffr,\max,\rho}Y_b^{\mathrm J},
 &\bar A_{\mathrm J}
 &=A_{\mathrm J}+\frac{\mwshare Nc_\gamma}{2}\sum_{b=1}^{H-1} b w_b\Jrange,\\
 \underline{\mathcal G}_{\mathrm T}
 &=\mwshare Nc_\gamma\sum_{b=1}^{H-1}\inf_\rho \E_{\ffr,\max,\rho}Y_b^{\mathrm T},
 &\bar A_{\mathrm T}
 &=A_{\mathrm T}+\frac{\mwshare Nc_\gamma}{2}\sum_{b=1}^{H-1} b w_b(H-b).
\end{aligned}
\end{equation}
The infima allow tied libraries to have different future editing
opportunities. These quantities are independent of $s$ when the other
design parameters are fixed.

\Needspace{15\baselineskip}
\begin{corollary}[Sufficient ranking batch size]\label{c:sample}
Fix $0<\eta<\infty$. For each $1\le s\le n$, the following bounds
hold under the hypotheses of Theorems~\ref{t:performance}
and~\ref{t:time}, respectively, at that ranking size.
\begin{equation}\label{eq:uniform}
\begin{aligned}
 \E[\J(K_\fon^{(H)})]-\E[\J(K_\ffr^{(H)})]
 &\ge\eta\big(\underline{\mathcal G}_{\mathrm J}-\bar A_{\mathrm J}\rankerr_s
       -B_{\mathrm J} e_s-\eta C_{\mathrm J}\big),\\
 \E[T_\ffr(u)]-\E[T_\fon(u)]
 &\ge\eta\big(\underline{\mathcal G}_{\mathrm T}-\bar A_{\mathrm T}\rankerr_s
       -B_{\mathrm T} e_s-\eta C_{\mathrm T}\big).
\end{aligned}
\end{equation}
For $\sigma>0$, use the following thresholds whenever the corresponding
numerator $\underline{\mathcal G}_{\mathrm J}-\eta C_{\mathrm J}$ or
$\underline{\mathcal G}_{\mathrm T}-\eta C_{\mathrm T}$ is positive.
\begin{equation}\label{eq:batch}
\begin{aligned}
 \tau_{\mathrm J}&=\min\left\{
 \frac{d_{\min}}{\sigma}\sqrt{\frac{\underline{\mathcal G}_{\mathrm J}-\eta C_{\mathrm J}}
 {12(2N-1)\bar A_{\mathrm J}}},
 \frac{\sigma_{\rm grp}(\underline{\mathcal G}_{\mathrm J}-\eta C_{\mathrm J})}{3B_{\mathrm J}\sigma}\right\},\\
 \tau_{\mathrm T}&=\min\left\{
 \frac{d_{\min}}{\sigma}\sqrt{\frac{\underline{\mathcal G}_{\mathrm T}-\eta C_{\mathrm T}}
 {12(2N-1)\bar A_{\mathrm T}}},
 \frac{\sigma_{\rm grp}(\underline{\mathcal G}_{\mathrm T}-\eta C_{\mathrm T})}{3B_{\mathrm T}\sigma}\right\}.
\end{aligned}
\end{equation}
Write $s_{\rm req}(t)=\lceil n/(1+(n-1)t^2)\rceil$. For
$s\ge s_{\rm req}(\tau_{\mathrm J})$, the utility gain is at least
$\eta(\underline{\mathcal G}_{\mathrm J}-\eta C_{\mathrm J})/3$.
For $s\ge s_{\rm req}(\tau_{\mathrm T})$, the expected time saved is
at least $\eta(\underline{\mathcal G}_{\mathrm T}-\eta C_{\mathrm T})/3$.
When $\sigma=0$, both sampling losses vanish for every $s$.
\end{corollary}

A required size of $n$ does not certify a proper minibatch.
The frozen signals in Theorems~\ref{t:performance} and~\ref{t:time}
can exceed their uniform benchmarks.

\begin{proof}[Proof of Corollary~\ref{c:sample}]
Couple the actual frozen run with a maximizing frozen run while their
libraries agree. In the latter, simulate the same ranking batch and
take its winner if its reference utility is maximal. Otherwise take
any maximizer. This tie rule is admissible. Proposition~\ref{p:noise}
bounds the probability of a first disagreement through $b$ rounds
by $b\rankerr_s$. While matched, share the earlier comparisons and the
current feedback, so both terms in \eqref{eq:weight} agree across runs.
To bound $P_{r,j}$, note that there are at most
$N^2/4$ cross pairs, and
$\sum_{g<g'}(\widetilde A_{r,g}-\widetilde A_{r,g'})^2=N\sum_g\widetilde A_{r,g}^2\le N^2$.
Cauchy--Schwarz in \eqref{eq:positive} gives $P_{r,j}\le1/2$.
The adjacent sensitivities telescope
to at most the endpoint value range. Thus
\[
 0\le Y_b^{\mathrm J}\le w_b\Jrange /2,\qquad
 0\le Y_b^{\mathrm T}\le w_b(H-b)/2.
\]
Multiply these bounds by $b\rankerr_s$ to bound the expected losses before
taking the infima in \eqref{eq:uniform-signal}. Summing with factor $\mwshare Nc_\gamma$ gives
\[
 \mathcal G_{\mathrm J,s}\ge\underline{\mathcal G}_{\mathrm J}
 -(\bar A_{\mathrm J}-A_{\mathrm J})\rankerr_s,\qquad
 \mathcal G_{\mathrm T,s}\ge\underline{\mathcal G}_{\mathrm T}
 -(\bar A_{\mathrm T}-A_{\mathrm T})\rankerr_s .
\]
Substitution proves \eqref{eq:uniform}. If $\sigma=0$, both sampling
terms vanish. A positive numerator in
\eqref{eq:batch} requires a positive value range and some $w_b>0$,
so the corresponding coefficients in the denominators are positive.
For $t\ge0$, $s\ge s_{\rm req}(t)$ is equivalent to $\xi_s\le t$.
Using $\tau_{\mathrm J}$ in \eqref{eq:noise} gives
\[
 \max\{\bar A_{\mathrm J}\rankerr_s,\ B_{\mathrm J} e_s\}
 \ \le\ (\underline{\mathcal G}_{\mathrm J}-\eta C_{\mathrm J})/3.
\]
The same substitution with $\tau_{\mathrm T}$ bounds each time loss by
$(\underline{\mathcal G}_{\mathrm T}-\eta C_{\mathrm T})/3$.
Subtracting the two losses in each comparison proves the claims.
\end{proof}

\Needspace{10\baselineskip}
\subsection{Selection with a fixed editor}\label{a:selection}
Under $\Pr_{K,p_0}$, the first mixed endpoint has the single-proposal
law of Section~\ref{s:three-runs}, with the same validation level
\eqref{eq:allocation}. For $\J(K^{(0)})<u\le\J^\star$ and $K\in\K$,
define the one-round selection gains
\begin{equation}\label{eq:selection-local}
 \begin{aligned}
 g_{\mathrm J}(K)&=\E_{K,p_0}\!\left[\J(K_b^\star)-\J(K_{b,1}^{\mathrm{mix}})\right],\\
 g_{\mathrm T}(K,u)&=\Pr\nolimits_{K,p_0}\!\left\{\J(K_{b,1}^{\mathrm{mix}})<u\le \J(K_b^\star)\right\}.
 \end{aligned}
\end{equation}
Both gains are nonnegative. To isolate the contribution of the mixed
endpoints, let
\[
 \theta(K,w,u)=\Pr\nolimits_{K,p_0}\{\J(K_{b,1}^{\mathrm{mix}})\ge u\mid W_b=w\}.
\]
Conditional on $W_b$, the mixed endpoints are i.i.d. The probability
that the first misses $u$ but another hits it gives
\begin{equation}\label{eq:mixed-amplification}
 g_{\mathrm T}(K,u)\ge
 \E_{K,p_0}\!\left[(1-\theta(K,W_b,u))-(1-\theta(K,W_b,u))^N\right].
\end{equation}
If $0<\theta(K,W_b,u)<1$ with positive probability, the right side
is positive since $N\ge2$. On the event in the second line of
\eqref{eq:selection-local}, the utility difference is at least $d_{\min}$.
Hence in this case $g_{\mathrm J}(K)\ge d_{\min}g_{\mathrm T}(K,u)>0$.

The single run can catch up in utility, so we retain only the last
round for that objective. For time we count every round before a hit.
Define
\begin{equation}\label{eq:selection-terms}
 \begin{aligned}
 \mathcal G_{\mathrm J}^{\rm sel}
   &=\E_{\rm single}\!\left[g_{\mathrm J}(K_{\mathrm{single}}^{(H-1)})\right],\\
 \mathcal G_{\mathrm T}^{\rm sel}(u)
   &=\sum_{b=0}^{H-1}\E_{\rm single}\!\left[
      \ind\{T_{\rm single}(u)>b\}\,g_{\mathrm T}(K_{\mathrm{single}}^{(b)},u)\right].
 \end{aligned}
\end{equation}

\Needspace{10\baselineskip}
\begin{theorem}[Finite-budget selection gains]\label{t:three-runs}
Under Assumption~\ref{as:order} and the sampling protocol above, let
$\delta_r=\min\{1,r\rankerr_s\}$ for $1\le r\le H$, with $\rankerr_s$ from
\eqref{eq:noise}. Then
\begin{equation}\label{eq:selection-budget}
 \begin{aligned}
 \E[\J(K_\ffr^{(H)})]-\E[\J(K_{\mathrm{single}}^{(H)})]
   &\ge\mathcal G_{\mathrm J}^{\rm sel}-\Jrange\delta_H,\\
 \E[T_{\rm single}(u)]-\E[T_\ffr(u)]
   &\ge\mathcal G_{\mathrm T}^{\rm sel}(u)-\sum_{r=1}^H\delta_r .
 \end{aligned}
\end{equation}
\end{theorem}

\Needspace{12\baselineskip}
\begin{corollary}[Strict improvement through selection]\label{c:strict-selection}
Suppose $P^{\max}_{p_0}$ satisfies \eqref{eq:order}. For the frozen
group that inherits a reference maximizer with any nonanticipating
tie rule $\rho$ as in Appendix~\ref{a:full-batch},
\begin{align*}
 \E_{\ffr,\max,\rho}[\J(K^{(H)})]-\E_{\rm single}[\J(K^{(H)})]
 &\ge \mathcal G_{\mathrm J}^{\rm sel},\\
 \E_{\rm single}[T(u)]-\E_{\ffr,\max,\rho}[T(u)]
 &\ge \mathcal G_{\mathrm T}^{\rm sel}(u).
\end{align*}
The terminal advantage is strict if $g_{\mathrm J}(K_{\mathrm{single}}^{(H-1)})>0$
with positive probability under the single run. The time advantage is
strict if, for some $b<H$, that run has positive probability of both
$T_{\rm single}(u)>b$ and $g_{\mathrm T}(K_{\mathrm{single}}^{(b)},u)>0$.
\end{corollary}

\Needspace{8\baselineskip}
\begin{corollary}[Combined gains from selection and learning]\label{c:combined-gains}
Under the hypotheses of Theorems~\ref{t:performance} and~\ref{t:time},
for $0\le\eta<\infty$,
\begin{equation}\label{eq:combined-gains}
 \begin{aligned}
 &\E[\J(K_\fon^{(H)})]-\E[\J(K_{\mathrm{single}}^{(H)})]\\
 &\quad\ge\mathcal G_{\mathrm J}^{\rm sel}-\Jrange\delta_H+
 \eta(\mathcal G_{\mathrm J,s}-A_{\mathrm J}\rankerr_s-B_{\mathrm J} e_s-\eta C_{\mathrm J}),\\
 &\E[T_{\rm single}(u)]-\E[T_\fon(u)]\\
 &\quad\ge\mathcal G_{\mathrm T}^{\rm sel}(u)-\sum_{r=1}^H\delta_r+
 \eta(\mathcal G_{\mathrm T,s}-A_{\mathrm T}\rankerr_s-B_{\mathrm T} e_s-\eta C_{\mathrm T}).
 \end{aligned}
\end{equation}
\end{corollary}

\begin{proof}[Proof of Theorem~\ref{t:three-runs}]
Generate an auxiliary frozen group from the single run's library in each
round. Inheriting its first mixed endpoint preserves the single run's
law. Let $K_{b,\mathrm{aux}}^\star$ maximize reference utility among
the auxiliary endpoints, breaking ties by the smallest proposal
index as in \eqref{eq:inherit}. Then
$\J(K_{b,\mathrm{aux}}^\star)\ge\J(K_{\mathrm{single}}^{(b+1)})$.
We couple this maximum to the utility selected by the frozen group
from its own library.

For $\J(K)\ge \J(K')$ and every $v$,
\begin{equation}\label{eq:selection-cross}
 P^{\rm sel}_{p_0}(K,v)\ge P^{\max}_{p_0}(K',v)-\rankerr_s .
\end{equation}
Indeed, Proposition~\ref{p:noise} gives the inequality at a common
library. If $P^{\rm sel}_{p_0}$ is ordered, apply it at $K'$ and increase
the starting utility on the left. If $P^{\max}_{p_0}$ is ordered, apply
it at $K$ and decrease the starting utility on the right.

Condition on both histories before drawing the schedules of round $b$.
Let $K=K_\ffr^{(b)}$ and $K'=K_{\mathrm{single}}^{(b)}$.
When $\J(K)\ge \J(K')$, draw a fresh
uniform $\omega$ on $(0,1]$. Sample $\J(K_{b,\mathrm{aux}}^\star)$ and $\J(K_\ffr^{(b+1)})$
from their respective conditional laws using lower quantiles at
\[
 \omega \qquad\text{and}\qquad
 \omega+\rankerr_s-\ind\{\omega+\rankerr_s>1\},
\]
respectively. Both quantile arguments are uniform on $(0,1]$. For $\omega\le1-\rankerr_s$,
put $v=\J(K_{b,\mathrm{aux}}^\star)$. Since the lower quantile is the first utility
level at which the cumulative probability reaches $\omega$,
\eqref{eq:selection-cross} gives
\[
 1-P^{\rm sel}_{p_0}(K,v)\le 1-P^{\max}_{p_0}(K',v)+\rankerr_s<\omega+\rankerr_s .
\]
Hence $\J(K_\ffr^{(b+1)})\ge \J(K_{b,\mathrm{aux}}^\star)$ on this event. Complete each record from its
conditional law given the sampled value, including the first mixed
endpoint in the auxiliary group. If the starting order fails, draw
the two records independently. Both processes retain their marginal
laws, including the identities of libraries tied in utility.

Let $\mathcal E_r^{\rm cmp}$ be the event that
$\J(K_\ffr^{(b+1)})\ge \J(K_{b,\mathrm{aux}}^\star)$ for every $b<r$. Both runs start at
$K^{(0)}$, and each successful comparison preserves the starting
order for the next round. Given success so far, failure requires
$\omega>1-\rankerr_s$. A union bound over the first failure gives
$\Pr((\mathcal E_r^{\rm cmp})^c)\le\delta_r$.
On $(\mathcal E_H^{\rm cmp})^c$ we still have
$\J(K_\ffr^{(H)})-\J(K_{H-1,\mathrm{aux}}^\star)\ge-\Jrange$. Consequently
\begin{align*}
 &\E[\J(K_\ffr^{(H)})]-\E[\J(K_{\mathrm{single}}^{(H)})]\\
 &\quad\ge \E[\J(K_{H-1,\mathrm{aux}}^\star)-\J(K_{\mathrm{single}}^{(H)})]-\Jrange\delta_H
 =\mathcal G_{\mathrm J}^{\rm sel}-\Jrange\delta_H .
\end{align*}
The equality follows by conditioning on the single run's library at
the start of the last round.

For $0\le b<H$, consider the disjoint events
\[
 \{T_{\rm single}(u)\le b+1\},\qquad
 \{T_{\rm single}(u)>b,\ \J(K_{\mathrm{single}}^{(b+1)})<u\le \J(K_{b,\mathrm{aux}}^\star)\}.
\]
On $\mathcal E_{b+1}^{\rm cmp}$ either event implies $T_\ffr(u)\le b+1$,
even if an earlier hit was followed by a decline.

\Needspace{7\baselineskip}
Conditioning the second event on the single run's history at the start of
round $b$ and using $\Pr((\mathcal E_{b+1}^{\rm cmp})^c)\le\delta_{b+1}$ gives
\begin{align*}
 &\Pr(T_\ffr(u)\le b+1)-\Pr(T_{\rm single}(u)\le b+1)\\
 &\qquad\ge
 \E_{\rm single}\!\left[\ind\{T_{\rm single}(u)>b\}
 g_{\mathrm T}(K_{\mathrm{single}}^{(b)},u)\right]-\delta_{b+1}.
\end{align*}
Sum over $b$ and use $\E T(u)=\sum_{r=0}^H\Pr(T(u)>r)$.
The $r=0$ terms cancel because $u>\J(K^{(0)})$.
\end{proof}

\begin{proof}[Proof of Corollary~\ref{c:strict-selection}]
For $\J(K)\ge \J(K')$, \eqref{eq:order} gives
$P^{\max}_{p_0}(K,v)\ge P^{\max}_{p_0}(K',v)$. Use the same quantile for
both maxima in the preceding proof. Any tie rule $\rho$ preserves the
sampled utility, and tied libraries have identical laws for the next
maximum. Hence every comparison succeeds. Both error terms vanish
and the stated conditions make the respective expectations in
\eqref{eq:selection-terms} positive.
\end{proof}

\begin{proof}[Proof of Corollary~\ref{c:combined-gains}]
Add \eqref{eq:performance} and \eqref{eq:performance-time} to the
corresponding inequalities in \eqref{eq:selection-budget}.
The frozen terms cancel.
\end{proof}

\Needspace{9\baselineskip}
\subsection{Concentration of the online editor}\label{a:concentration}

\begin{proof}[Proof of Theorem~\ref{t:concentration}]
Fix a competitor $\ell\ne m^\star$. We first bound its expected
disadvantage in a round counted by \eqref{eq:editor-count}.
Condition on $\mathcal W_b=\sigma(\mathcal F_b,W_b)$ and consider
$z_b=z$ and $\eta_b>0$. Write $r_m(x)$ for the conditional probability
of diagnostic return $x$ given label $m$ and
$r(x)=\sum_m\pi_b(m)r_m(x)$. Given $\mathcal W_b$, the diagnostic returns
are independent with common law $r$. Summing \eqref{eq:lr} over pairs
of endpoints with returns $x>y$ gives
\[
 r_{m^\star}(x)r_\ell(y)\ge\gamma r_{m^\star}(y)r_\ell(x).
\]
Also \eqref{eq:overlap} gives $r_m(x)\ge\kappa_{\rm ov}r(x)$ by
summing over endpoints and averaging over the other label.

Let $\boldsymbol U=(U_1,\ldots,U_{N-1})$ have independent entries with law $r$.
Use the nondecreasing score $\psi(x,\boldsymbol U)$ from the proof of Theorem~\ref{t:drift}.
Put $Z_{b,\ell}=\widehat g_b(m^\star)-\widehat g_b(\ell)$.
In \eqref{eq:credit} and \eqref{eq:editor-update}, dividing by
$\pi_b(m)$ cancels the probability of label $m$ at each position.
The remaining returns have the law of $\boldsymbol U$ independently
of the label and return at that position.
Thus the conditional mean of $Z_{b,\ell}$ is the difference of the means of
$\psi(x,\boldsymbol U)$ under $r_{m^\star}$ and $r_\ell$ for $x$. Pairing $(x,y)$
with $(y,x)$ in the product of those two laws gives
\[
 \E[Z_{b,\ell}\mid\mathcal W_b]=
 \sum_{x>y}\bigl[r_{m^\star}(x)r_\ell(y)-r_{m^\star}(y)r_\ell(x)\bigr]
 \E[\psi(x,\boldsymbol U)-\psi(y,\boldsymbol U)] .
\]
Expectations over auxiliary draws here and below use the fixed
conditional laws. For $x>y$ the bracket is at least
$(\gamma-1)/(\gamma+1)$ times the sum of its two products. Each
product is at least $\kappa_{\rm ov}^{\,2}r(x)r(y)$. By monotonicity,
for independent $X,Y$ with law $r$, independent also of $\boldsymbol U$,
\begin{equation}\label{eq:editor-pair}
 \E[Z_{b,\ell}\mid\mathcal W_b]\ge
 \frac{\gamma-1}{\gamma+1}\kappa_{\rm ov}^{\,2}
 \E|\psi(X,\boldsymbol U)-\psi(Y,\boldsymbol U)|.
\end{equation}

\hhead{A lower bound from unequal returns}
Take $N+1$ independent draws $x_1,\ldots,x_{N+1}$ from $r$ with
range $L_x$. After omitting $x_j$, let $s_j$ be the standard deviation
with divisor $N$ and $\widetilde A_i^{(-j)}$ the normalized advantage of entry
$i\ne j$. These advantages sum to zero and
$\sum_{i\ne j}x_i \widetilde A_i^{(-j)}=Ns_j$ for each $j$, also when $s_j=0$.
Summing over ordered pairs and exchanging the indices in the second
term gives
\begin{align*}
 L_x\sum_{i\ne j}|\widetilde A_i^{(-j)}-\widetilde A_j^{(-i)}|
 &\ge \sum_{i\ne j}(x_i-x_j)(\widetilde A_i^{(-j)}-\widetilde A_j^{(-i)})\\
 &=2N\sum_j s_j .
\end{align*}
When $L_x>0$, fix one minimum and one maximum. At least $N-1$ of
the groups retain both. Their two squared deviations from the group
mean sum to at least $L_x^2/2$, so $s_j\ge L_x/\sqrt{2N}$ in each such
group. Divide by $L_x N(N+1)$ on $L_x>0$. Each ordered pair compares
two entries against the same $N-1$ other draws. By exchangeability,
and since all advantages vanish for $L_x=0$,
\[
 \E|\psi(X,\boldsymbol U)-\psi(Y,\boldsymbol U)|
 \ge \frac{N-1}{N+1}\sqrt{\frac2N}\Pr(L_x>0).
\]
The first $N$ draws have the law of the diagnostic returns. Hence
$\Pr(L_x>0)\ge\Pr(\sigma_{A,b}>0\mid\mathcal W_b)$.
Since $Z_{b,\ell}=0$ when $\sigma_{A,b}=0$, \eqref{eq:editor-pair}
and the definition of $d_{\rm ed}$ in \eqref{eq:editor-gap} imply
\[
 \E[Z_{b,\ell}\mid\mathcal W_b,\ \sigma_{A,b}>0]\ge d_{\rm ed}
\]
whenever the conditioning event has positive conditional probability.

\hhead{Weight ratios over successive visits}
Theorem~\ref{t:drift} and \eqref{eq:class} imply
$|Z_{b,\ell}|\le\|\widehat\Gamma_b\|_1/\underline p\le1/\underline p$.
Under the same conditioning, the log moment generating function of
$-Z_{b,\ell}$ vanishes at zero and has derivative at zero at most $-d_{\rm ed}$.
Its second derivative is the variance of $Z_{b,\ell}$ under exponential
reweighting, at most $1/\underline p^{\,2}$. Integrating twice yields
\[
 \E[e^{-\eta Z_{b,\ell}}\mid\mathcal W_b,\ \sigma_{A,b}>0]
 \le \exp\!\left\{-\eta d_{\rm ed}+
                \frac{\eta^2}{2\underline p^{\,2}}\right\}
 \le e^{-\eta d_{\rm ed}/2}.
\]
In a counted round \eqref{eq:editor-update} multiplies
$q_b(\ell\mid z)/q_b^\star$ by $e^{-\eta Z_{b,\ell}}$. In every other
round this ratio stays fixed. Since $1/q_b^\star-1=\sum_{\ell\ne m^\star}q_b(\ell\mid z)/q_b^\star$,
we can sum the conditional bounds over competitors. Average first over
the indicator of a counted round given $\mathcal W_b$, then over $W_b$
given $\mathcal F_b$. It follows that
\[
 U_t^\star=\exp\!\left\{\frac{\eta d_{\rm ed}}2 N_t^{\rm cmp}(z)\right\}
 \left(\frac1{q_t^\star}-1\right)
\]
is a nonnegative supermartingale for $(\mathcal F_t)_{t=0}^H$.
By the initialization in \eqref{eq:outer-mix}, $U_0^\star=D-1$. Stop at the first
time $U_t^\star\ge(D-1)/\delta$ or at $H$ if there is no crossing.
The expected stopped value is at most $D-1$, so the probability of
a crossing by $H$ is at most $\delta$. Rearranging on the complement
gives \eqref{eq:editor-concentration}.
\end{proof}

\begin{corollary}[A sufficient number of informative comparisons]\label{c:concentration}
Under the hypotheses of Theorem~\ref{t:concentration}, for
$0<\varepsilon<1$ let
\[
 k_{\rm req}=\max\left\{0,\left\lceil\frac{2}{\eta d_{\rm ed}}
 \log\frac{(D-1)(1-\varepsilon)}{\delta\varepsilon}\right\rceil\right\}.
\]
On the event in \eqref{eq:editor-concentration}, $N_H^{\rm cmp}(z)\ge k_{\rm req}$
implies $q_H^\star\ge 1-\varepsilon$. In particular,
\begin{equation}\label{eq:editor-target}
 \Pr\!\left(N_H^{\rm cmp}(z)\ge k_{\rm req},\ q_H^\star<1-\varepsilon\right)
 \le\delta .
\end{equation}
\end{corollary}

The probability in \eqref{eq:editor-target} is a joint failure
probability. It need not bound the conditional probability of
failure given that the required count is reached.

\begin{proof}[Proof of Corollary~\ref{c:concentration}]
When $N_H^{\rm cmp}(z)\ge k_{\rm req}$,
$(D-1)e^{-\eta d_{\rm ed}N_H^{\rm cmp}(z)/2}/\delta\le\varepsilon/(1-\varepsilon)$.
On the event of \eqref{eq:editor-concentration} this implies
$q_H^\star\ge1-\varepsilon$, which gives \eqref{eq:editor-target}.
\end{proof}

\Needspace{14\baselineskip}
\hhead{Remark (A structural bound on the number of informative comparisons)}
Under full ranking ($s=n$), with probability at least $1-\dval$,
\[
 \boxed{\displaystyle
 \sum_{z\in\mathcal Z}N_H^{\rm cmp}(z)
 \le \min\{H-1,\,|\levels|-1\}.}
\]
Indeed, on $\safe_H$ every validated endpoint has reference utility
at least $\J(K^{(b)})$ in round $b$ by Theorem~\ref{t:safety}.
If $\sigma_{A,b}>0$, two diagnostic endpoints differ in reference
utility, so at least one strictly improves on $K^{(b)}$. Full ranking
then gives $\J(K^{(b+1)})>\J(K^{(b)})$. The entire utility sequence is
nondecreasing on this event and has at most $|\levels|-1$ strict
increases. Each round contributes to at most one context in
\eqref{eq:editor-count}, and $\eta_{H-1}=0$ excludes the last round.
In particular, once the library attains $\J^\star$, no later round
can contribute to any of these counts on $\safe_H$.

\section{Population utility, validation and selection}\label{a:stat}

\subsection{From empirical to population utility}

\begin{proof}[Proof of \eqref{eq:gap}]
Since $\J(\bar K)\le \J^\star$ by \eqref{eq:optima},
\begin{align*}
 J^\star-J(K)
 &=J^\star-J(\bar K)+[J(\bar K)-\J(\bar K)]\\
 &\quad+[\J(\bar K)-\J(K)]+[\J(K)-J(K)]\\
 &\le J^\star-J(\bar K)+2\varepsilon_n+G(K).\qedhere
\end{align*}
\end{proof}

The storage charge cancels in $\J(K)-J(K)$. Assume the task score
and token count are measurable functions of the task and seed for
each fixed library. Define the execution score net of execution costs by
\[
 \varphi_K(x,\zeta)=q^{\rm task}(x;K,\zeta)
       -\alpha\frac{n^{\mathrm{exec}}(x;K,\zeta)}{B_{\mathrm{exec}}},
 \qquad \scoreclass=\{\varphi_K:K\in\K\}.
\]
For functions of a task and its execution seed, write
$\|f\|_\infty=\sup_{x,\zeta}|f(x,\zeta)|$ over all task--seed pairs.
For $\varepsilon_{\rm cov}>0$, an $\varepsilon_{\rm cov}$-net is a set
$\varnothing\ne\mathcal N\subseteq\scoreclass$ such that
\[
 \max_{\varphi\in\scoreclass}\min_{v\in\mathcal N}
       \|\varphi-v\|_\infty\le\varepsilon_{\rm cov}.
\]
The covering number $N_\infty(\varepsilon_{\rm cov})$ is the minimum
cardinality of such a net. Since $\K$ is finite, $\scoreclass$ itself
is a finite net. Fix a minimum net $\mathcal N$ independently of the
reference tasks and seeds.

\Needspace{10\baselineskip}
\begin{corollary}[Finite-cover bound]\label{c:cover}
For fixed $\varepsilon_{\rm cov}>0$ and $0<\delta_{\rm stat}<1$,
with probability at least $1-\delta_{\rm stat}$ over the joint draw
of the reference tasks and execution seeds,
\[
 2\varepsilon_n\le 4\varepsilon_{\rm cov}+(1+\alpha)
       \sqrt{\frac{2\log(2N_\infty(\varepsilon_{\rm cov})/\delta_{\rm stat})}{n}} .
\]
The bound holds simultaneously for all feasible libraries, including those
chosen adaptively using the reference evaluations.
\end{corollary}

\begin{proof}
Write $\zeta_i$ for the stored seed of task $X_i$. The pairs
$(X_i,\zeta_i)$ are independent with the common law of $(X,\zeta)$.
For a bounded measurable function $f$ of a pair, write
\[
 \mathbb P f=\E[f(X,\zeta)],\qquad
 \mathbb P_n f=\frac1n\sum_{i=1}^n f(X_i,\zeta_i).
\]
By \eqref{eq:population} and \eqref{eq:emp},
\[
 \J(K)-J(K)=(\mathbb P_n-\mathbb P)\varphi_K,\qquad
 \varepsilon_n=\sup_{\varphi\in\scoreclass}|(\mathbb P_n-\mathbb P)\varphi|.
\]
For each $\varphi\in\scoreclass$ choose $v\in\mathcal N$ with
$\|\varphi-v\|_\infty\le\varepsilon_{\rm cov}$.
The triangle inequality gives
\[
 |(\mathbb P_n-\mathbb P)\varphi|
 \le \mathbb P_n|\varphi-v|+\mathbb P|\varphi-v|+|(\mathbb P_n-\mathbb P)v|
 \le 2\varepsilon_{\rm cov}+\max_{v\in\mathcal N}|(\mathbb P_n-\mathbb P)v|.
\]
All centers take values in $[-\alpha,1]$. Hoeffding's inequality~\cite{hoeffding} and
a union bound imply, for $x>0$,
\[
 \Pr\{\varepsilon_n>2\varepsilon_{\rm cov}+x\}
 \le 2N_\infty(\varepsilon_{\rm cov})
 \exp\!\left(-\frac{2nx^2}{(1+\alpha)^2}\right).
\]
Set the right side equal to $\delta_{\rm stat}$ and multiply the
resulting bound on $\varepsilon_n$ by two.
\end{proof}

\subsection{Paired validation and the choice of batch size}

Fix a proposal in round $b$ and use the conventions for
$d_i$ and $\Delta$ in Section~\ref{s:gate}.

We use a range bound for sampling without replacement. For related
concentration inequalities with finite population corrections, see
Serfling~\cite{serfling} and Bardenet and Maillard~\cite{bardenet}.

\begin{proposition}[Paired comparison]\label{p:paired}
The validation mean satisfies
\begin{align*}
 \E[\widehat\Delta\mid\mathcal H_b^+]
 &=\Delta=G(K)-G(\candidate),\\
 \Var(\widehat\Delta\mid\mathcal H_b^+)
 &=\frac{1-n_{\rm val}/n}{n_{\rm val}(n-1)}\sum_{i=1}^n(d_i-\Delta)^2.
\end{align*}
The realized reduction in the empirical optimality gap is
$G(K)-G(K_{\rm end})=C\Delta$.
\end{proposition}

\begin{proof}
Given $\mathcal H_b^+$, all $d_i$ are fixed. Write
$\iota_i=\ind\{i\in I_b^{\rm val}\}$ and $\widetilde d_i=d_i-\Delta$.
Uniform sampling without replacement gives
\[
 \E[\iota_i\mid\mathcal H_b^+]=\frac{n_{\rm val}}{n},\qquad
 \E[\iota_i\iota_j\mid\mathcal H_b^+]=\frac{n_{\rm val}(n_{\rm val}-1)}{n(n-1)}
 \quad(i\ne j).
\]
The first identity gives the mean of $n_{\rm val}^{-1}\sum_i\iota_i d_i$.
Since $\sum_i\widetilde d_i=0$, the sum of
$\widetilde d_i\widetilde d_j$ over $i\ne j$ equals
$-\sum_i\widetilde d_i^2$. Thus
\[
 \Var(\widehat\Delta\mid\mathcal H_b^+)
 =\frac1{n_{\rm val}^2}\left(\frac{n_{\rm val}}{n}-\frac{n_{\rm val}(n_{\rm val}-1)}{n(n-1)}\right)
   \sum_i\widetilde d_i^2
 =\frac{1-n_{\rm val}/n}{n_{\rm val}(n-1)}\sum_i\widetilde d_i^2.
\]
Finally, \eqref{eq:gate} gives
$G(K)-G(K_{\rm end})=\J(K_{\rm end})-\J(K)=C\Delta$.
\end{proof}

\begin{proof}[Proof of Proposition~\ref{p:cert}]
Condition on $\mathcal H_b^+$.
Each execution score net of execution costs lies in $[-\alpha,1]$.
The storage difference is the same for every task, so
\[
 d_i+c_{\rm store}(\candidate)-c_{\rm store}(K)\in[-(1+\alpha),1+\alpha],\qquad
 \max_i d_i-\min_i d_i\le 2(1+\alpha).
\]
Hoeffding's inequality~\cite{hoeffding}
for sampling without replacement gives
\[
 \Pr(\underline\Delta>\Delta\mid\mathcal H_b^+)
 =\Pr(\widehat\Delta-\Delta>r_{\rm val}\mid\mathcal H_b^+)
 \le\exp\!\left(-\frac{n_{\rm val}r_{\rm val}^2}{2(1+\alpha)^2}\right)=\dprop .
\]
The event $\{C=1,\Delta\le0\}$ implies
$\underline\Delta>0\ge\Delta$, which proves \eqref{eq:false-accept}.
For $\Delta>r_{\rm val}$, applying the same inequality to $-d_i$ gives
\[
 \Pr(C=0\mid\mathcal H_b^+)
 =\Pr(\Delta-\widehat\Delta\ge\Delta-r_{\rm val}\mid\mathcal H_b^+)
 \le\exp\!\left(-\frac{n_{\rm val}(\Delta-r_{\rm val})^2}{2(1+\alpha)^2}\right).
 \qedhere
\]
\end{proof}

\begin{proposition}[Validation batch sizes]\label{p:power}
Choose $1\le n_{\rm val}<n$ before observing the validation data.
For a prescribed observed gain $\Delta_{\rm obs}>0$, the smallest
positive integer size making $r_{\rm val}<\Delta_{\rm obs}$ is
\begin{equation}\label{eq:validation-size}
 n_{\min}(\Delta_{\rm obs},\dprop)=
 \left\lfloor\frac{2(1+\alpha)^2\log(1/\dprop)}{\Delta_{\rm obs}^2}\right\rfloor+1 .
\end{equation}
If $n_{\rm val}\ge n_{\min}(\Delta_{\rm obs},\dprop)$, every
$\widehat\Delta\ge\Delta_{\rm obs}$ passes the test.
For $0<\beta<1$, a sufficient size for \eqref{eq:power-condition} is
\begin{equation}\label{eq:detection-size}
 n_{\rm val}\ge\frac{2(1+\alpha)^2}{\Delta_0^2}
 \left(\sqrt{\log(1/\dprop)}+\sqrt{\log(1/\beta)}\right)^2 .
\end{equation}
\end{proposition}

\begin{proof}[Proof of Proposition~\ref{p:power}]
The strict inequality $r_{\rm val}<\Delta_{\rm obs}$ is equivalent to
$n_{\rm val}>2(1+\alpha)^2\log(1/\dprop)/\Delta_{\rm obs}^2$.
Rounding gives \eqref{eq:validation-size}, and the acceptance rule
requires $\widehat\Delta>r_{\rm val}$. If $\Delta\ge\Delta_0$ and
\eqref{eq:detection-size} holds, then
\[
 \Delta-r_{\rm val}\ge\Delta_0-r_{\rm val}
 \ge (1+\alpha)\sqrt{\frac{2\log(1/\beta)}{n_{\rm val}}}>0 .
\]
Substitution into \eqref{eq:miss-probability} proves the detection claim.
\end{proof}

For $0<\beta<1$ and validation size $n_{\rm val}$,
\eqref{eq:detection-size} gives the sufficient
resolution
\[
 \Delta_0=(1+\alpha)\sqrt{2/n_{\rm val}}\,
 \big(\sqrt{\log(2HN/\dval)}+\sqrt{\log(1/\beta)}\big).
\]

\subsection{Simultaneous guarantees and movement of the editor}

\begin{proof}[Proof of Theorem~\ref{t:safety}]
By \eqref{eq:false-accept} and iterated conditioning, each false
acceptance has probability at most $\dprop$ given $\mathcal F_0$.
A union bound over $2rN$ proposals proves the first probability bound.
On $\safe_H$ each deployed gain is nonnegative, so all endpoints of
round $b$ have reference utility at least $\J(K^{(b)})$. This proves
\eqref{eq:monotone}. Conditional on $\mathcal F_b$, the same union
bound limits the probability of any false acceptance in round $b$
to $2N\dprop=\dval/H$.

Given $\mathcal C_b$, each $K\in\mathcal L_b$ has fixed scores
$j_i(K)$ of range at most $1+\alpha$ across tasks. At $s=n$ all
ranking errors vanish. For $s<n$, Hoeffding's inequality gives
\[
 \Pr\!\left\{|\widehat J_{b,s}(K)-\J(K)|>\err\mid\mathcal C_b\right\}
 \le2\exp\!\left(-\frac{2s\err^2}{(1+\alpha)^2}\right)
 =\frac{\dend}{2HN}.
\]
A union bound over the at most $2N$ endpoints gives a conditional
failure probability at most $\dend/H$ in round $b$, also given
$\mathcal F_b$ by iterated expectation. Summing over the first $r$
rounds proves the second bound. On $\accurate_H$, the reference
maximizer $K_b^\star$ and the ranking winner satisfy
\[
 \J(K_b^\star)\le\widehat J_{b,s}(K_b^\star)+\err
 \le\widehat J_{b,s}(K^{(b+1)})+\err\le \J(K^{(b+1)})+2\err .
\]
This gives \eqref{eq:regret}. A union bound yields the joint guarantee,
with zero ranking failure probability at $s=n$.
\end{proof}

\begin{proposition}[Library gains and editor movement]\label{t:coupling}
With probability at least $1-\dval-\dend$, simultaneously for
$0\le r\le H$,
\begin{equation}\label{eq:coupling}
 \sum_{b=0}^{r-1}\widehat\sigma_{A,b}\|\widehat\Gamma_b\|_1
 \le \sum_{b=0}^{r-1}\widehat\sigma_{A,b}
 \le \J(K^{(r)})-\J(K^{(0)})+2r\err .
\end{equation}
At $s=n$ the probability bound improves to $1-\dval$.
For every realized round $0\le b<H$, the online editor changes
only the row for $z_b$, with
\begin{align*}
 \max_{m,\ell}\left|\log\frac{\pi_b^+(m)\pi_b(\ell)}{\pi_b^+(\ell)\pi_b(m)}\right|
 &\le\max_{m,\ell}\left|\log\frac{\nu_b^+(m)\nu_b(\ell)}{\nu_b^+(\ell)\nu_b(m)}\right|\\
 &\le \frac{\eta_b}{\pi_{b,\min}}\|\widehat\Gamma_b\|_1
 \le \frac{\eta_b}{\pi_{b,\min}}\ind\{\widehat\sigma_{A,b}>0\}.
\end{align*}
\end{proposition}

\begin{proof}
On $\safe_H\cap\accurate_H$, each diagnostic endpoint has reference utility
at least $\J(K^{(b)})$. Its observed score is at least $\J(K^{(b)})-\err$ and at most
the winning score, which is at most $\J(K^{(b+1)})+\err$.
Each unnormalized leave-one-out advantage is bounded in absolute
value by the range of the observed diagnostic scores. Thus
\[
 \widehat\sigma_{A,b}=\left(\frac1N\sum_g\widehat A_g^2\right)^{1/2}
 \le \J(K^{(b+1)})-\J(K^{(b)})+2\err .
\]
For every record, \eqref{eq:credit} and Cauchy--Schwarz give
\[
 \|\widehat\Gamma_b\|_1
 \le \left(\frac1N\sum_g(\widehat{\widetilde A}_g)^2\right)^{1/2}
 =\ind\{\widehat\sigma_{A,b}>0\}.
\]
Summing proves \eqref{eq:coupling}. Theorem~\ref{t:safety} gives the
stated probability since $\accurate_H$ holds surely at $s=n$.
The internal log odds change by
$\eta_b(\widehat g_b(m)-\widehat g_b(\ell))$, of absolute value at most
$\eta_b\|\widehat\Gamma_b\|_1/\pi_{b,\min}$.
Each ratio $\pi_b^+(m)/\pi_b(m)$ is a convex combination of $1$ and
$\nu_b^+(m)/\nu_b(m)$. The internal ratios have $\nu_b$-mean one,
so the interval from their minimum to their maximum contains every
sampling ratio. Taking the range of their logarithms proves the claim.
\end{proof}

\section{Exploration and time to near-optimality}\label{a:stall}

\subsection{Reaching an empirically near-optimal library}

For $\varepsilon\ge0$, a library is empirically $\varepsilon$-optimal if $G(K)\le\varepsilon$.
We bound the probability of reaching this set by a given round and
remaining in it through the end of the run.
Recall the detection threshold $\Delta_0$ and miss probability
$\beta$ in \eqref{eq:power-condition}. Call a mixed proposal
qualifying if it meets an $\mathcal H_b^+$-measurable criterion
implying $\Delta\ge\Delta_0$. Given
$\mathcal H_b$, suppose the $N$ mixed proposals qualify independently,
each with probability at least $q\in[0,1]$. Under
\eqref{eq:power-condition} the probability of accepting no qualifying
proposal is at most
\[
 \psi_N(q,\beta)=(1-q)^N+\beta[1-(1-q)^N].
\]
This bound allows the proposals to share a validation batch.

\begin{theorem}[Near-optimality within a finite budget]\label{t:near}
Assume \eqref{eq:false-accept} for all proposals and
\eqref{eq:power-condition} at every mixed proposal.
If every gap is at most $\Delta_0$, every library is $\Delta_0$-optimal.
Otherwise, for each starting library $K$ with $G(K)>\Delta_0$, define
\begin{equation}\label{eq:step-miss}
 \begin{aligned}
 \mathcal A_{\Delta_0}(K)
  &=\{K'\in\K:G(K')<\Delta_0,\ G(K)-G(K')\ge\Delta_0\},\\
 q_\star&=(1-\lambda)\min_{K\in\K:\,G(K)>\Delta_0}
                  \Rker(K,\mathcal A_{\Delta_0}(K)).
 \end{aligned}
\end{equation}
In this nontrivial case, for either editor, $\varepsilon\ge\Delta_0+2\err$ and $1\le r\le H$,
\begin{equation}\label{eq:near}
 \Pr\!\left\{\max_{r\le t\le H}G(K^{(t)})>\varepsilon
       \,\middle|\,\mathcal F_0\right\}
 \le\psi_N(q_\star,\beta)^r+\dval+\ind\{s<n\}\dend .
\end{equation}
For $G(K^{(r)})$ alone, multiply the last two terms by $r/H$.
\end{theorem}

The first condition on $K'$ puts its gap below $\Delta_0$. The second ensures that the detection guarantee applies.
The bound counts near-optimal proposals even when they fall short of
the empirical maximum. The exploration probability $q_\star$ is
independent of the feedback context and is positive under
\eqref{eq:design}, though it may be small. At $s=n$ the ranking
loss and the ranking failure probability both vanish.

Write $\mathcal S_x=\{K\in\K:G(K)>x\}$ for $x\ge0$.

\hhead{One round with shared validation}
Suppose that, given $\mathcal H_b$, the mixed proposals
qualify independently with probabilities at least
$q$. Qualification is determined before validation, implies a gain
of at least $\Delta_0$ and is subject to \eqref{eq:power-condition}.
Let $\mathcal O$ denote the event
that some proposal qualifies. On $\mathcal O$, the lowest qualifying
pair index is $\mathcal H_b^+$-measurable, so the detection bound
\eqref{eq:power-condition} applies at this index. Hence
\begin{align*}
 &\Pr(\text{no qualifying edit is accepted}\mid\mathcal H_b)\\
 &\quad\le\Pr(\mathcal O^c\mid\mathcal H_b)
             +\beta\Pr(\mathcal O\mid\mathcal H_b)
 \le\psi_N(q,\beta).
\end{align*}
This bound allows arbitrary dependence among validation decisions.

\begin{proof}[Proof of Theorem~\ref{t:near}]
For $G(K)>\Delta_0$, every empirical maximizer belongs to
$\mathcal A_{\Delta_0}(K)$, and $K$ itself does not. Finiteness
and \eqref{eq:design} therefore imply $q_\star>0$ under full coverage.
The bound below also holds when $q_\star=0$.

Count a visit when the initial library or any validated endpoint
has gap at most $\Delta_0$. Before the first visit, the current
library $K$ lies in $\mathcal S_{\Delta_0}$. A mixed proposal
qualifies if it explores and proposes $K'\in\mathcal A_{\Delta_0}(K)$.
Conditional on $\mathcal H_b$, these events are independent across
pairs, each with probability at least $q_\star$. Since
$\Delta_n(K,K')=G(K)-G(K')\ge\Delta_0$, \eqref{eq:power-condition}
applies, and acceptance gives a visit. The preceding one-round bound
limits the conditional probability of no visit to $\psi_N(q_\star,\beta)$.
Iterating up to round $r$ gives $\psi_N(q_\star,\beta)^r$.

Fix $1\le r\le H$. If the initial gap is at most $\Delta_0$, it stays
so through round $r$ on $\safe_r$. If a validated endpoint in the
first $r$ rounds has gap at most $\Delta_0$, the best endpoint in
that round does too.
On $\safe_r\cap\accurate_r$, the argument for \eqref{eq:regret} gives
an inherited gap at most $\Delta_0+2\err$. The gap cannot increase
through round $r$ on $\safe_r$. Moreover,
\[
 \Pr((\safe_r\cap\accurate_r)^c\mid\mathcal F_0)
 \le (r/H)(\dval+\ind\{s<n\}\dend)
\]
by Theorem~\ref{t:safety}, since $\accurate_r$ holds surely when $s=n$.
Combining the no-visit bound with this estimate at $H$ gives
\eqref{eq:near}. Using the estimate at $r$ gives the claim for
$G(K^{(r)})$ alone.
\end{proof}

\subsection{Certification from rejections and exact recovery}

\hhead{Certification from consecutive rejections}
Choose $b$ in advance or as a stopping time for $(\mathcal F_b)$
before observing $h_b$. Write $C_{t,g}^a$ for the acceptance
indicator of proposal $(g,a)$ in round $t$. For $1\le r\le H-b$ put
\[
 E_{b,r}=\bigcap_{t=b}^{b+r-1}\ \bigcap_{g=1}^N\
 \bigcap_{a\in\{\mathrm{diag},\mathrm{mix}\}}\{C_{t,g}^a=0\}.
\]
This event keeps the library fixed. Unchanged inherited utility alone
would allow an accepted improvement on an unselected proposal.
Fix $0<\Delta_0\le\varepsilon$ and let
$\mathcal B_{\Delta_0}(K)=\{K'\in\K:\Delta_n(K,K')\ge\Delta_0\}$.
If $\mathcal S_\varepsilon$ is empty, all libraries are empirically
$\varepsilon$-optimal. Otherwise define
\begin{equation}\label{eq:stall-coverage}
 \pi_{\rm cov}(\varepsilon,\Delta_0)=
 \min_{K\in\mathcal S_\varepsilon}\Rker(K,\mathcal B_{\Delta_0}(K)).
\end{equation}

\begin{theorem}[Certification from a rejection window]\label{t:stall-gap}
Suppose $\mathcal S_\varepsilon\ne\varnothing$. Under
\eqref{eq:design}, $\pi_{\rm cov}(\varepsilon,\Delta_0)>0$.
Given a known lower bound $0<\pi_{\rm low}\le\pi_{\rm cov}(\varepsilon,\Delta_0)$,
put $q_{\rm cov}=(1-\lambda)\pi_{\rm low}$. Assume
\eqref{eq:power-condition} with $0\le\beta<1$ for every mixed proposal
in the window up to and including the first round with an acceptance.
On $\{G(K^{(b)})>\varepsilon\}$,
\begin{equation}\label{eq:stall-tail}
 \Pr(E_{b,r}\mid\mathcal F_b)\le \psi_N(q_{\rm cov},\beta)^r.
\end{equation}
For $0<\delta_{\rm cert}<1$, let
\begin{equation}\label{eq:stall-length}
 r_{\rm cert}=\left\lceil\frac{\log(1/\delta_{\rm cert})}
 {-\log\psi_N(q_{\rm cov},\beta)}\right\rceil .
\end{equation}
If $b+r_{\rm cert}\le H$ and the detection condition holds throughout
this window as above, declaring empirical $\varepsilon$-optimality
on $E_{b,r_{\rm cert}}$ satisfies
\[
 \Pr\{E_{b,r_{\rm cert}},\,G(K^{(b+r_{\rm cert})})>\varepsilon
           \mid\mathcal F_b\}\le\delta_{\rm cert}.
\]
\end{theorem}

\begin{proof}
For $K\in\mathcal S_\varepsilon$, every empirical maximizer improves
on $K$ by more than $\varepsilon\ge\Delta_0$. Finiteness and
\eqref{eq:design} give positive coverage. Until the first acceptance,
$K=K^{(b)}$ remains fixed. Given $\mathcal H_t$, each mixed proposal
independently explores and reaches $\mathcal B_{\Delta_0}(K)$ with
probability at least $q_{\rm cov}$. As in Theorem~\ref{t:near},
conditioning on $\mathcal H_t^+$ and testing the first qualifying
index bounds the probability of rejecting all proposals by
$\psi_N(q_{\rm cov},\beta)$ even with shared validation.
Iteration proves \eqref{eq:stall-tail}. On the rejection event the
final gap equals the initial gap, so \eqref{eq:stall-length} gives
the claimed joint error bound.
\end{proof}

This bounds the probability of a false declaration. It gives no
posterior guarantee conditional on observing the rejections.
For at most $L_{\rm test}$ tests with starts chosen from past data,
use $\delta_{\rm cert}/L_{\rm test}$ per test and apply a union bound.

\hhead{Exact recovery within the budget}
If some library is suboptimal, define
\[
 d_{\rm opt}=\min_{K\in\K\setminus\mathcal K_n^\star}G(K),\qquad
 q_\star^{\rm exact}=(1-\lambda)
 \min_{K\in\K\setminus\mathcal K_n^\star}\Rker(K,\mathcal K_n^\star).
\]
Under the validation and detection conditions of Theorem~\ref{t:near},
suppose $d_{\rm opt}\ge\Delta_0$ and $d_{\rm opt}>2\err$.
Then \eqref{eq:near} holds at $\varepsilon=0$ with $q_\star^{\rm exact}$
in place of $q_\star$, including the bound for $G(K^{(r)})$ alone.
Indeed, take $\mathcal K_n^\star$ as the target set in that proof.
Every move to this set from outside it meets the detection threshold.
On $\safe_H\cap\accurate_H$, a maximizing endpoint forces an optimal
winner by \eqref{eq:regret}, and the library remains optimal thereafter.
For the bound at $r$ alone use $\safe_r\cap\accurate_r$.
If all libraries are optimal the claim is immediate.
\Needspace{10\baselineskip}
\subsection{Time saved by diagnostic editing}\label{a:diag}

Compare pure exploration with the single mixed proposal of
Section~\ref{s:three-runs}. Both runs start at $K^{(0)}$, make one
proposal per round for $H$ rounds and use \eqref{eq:allocation}--\eqref{eq:gate}
without ranking or learning. Coverage \eqref{eq:design} is optional.
Given the current library $K$ and feedback $h$, the mixed run uses
$P_{\rm exp}(\cdot\mid K)$ with probability $1-\lambda$ and otherwise
draws $m\sim p_0$ and uses $\kappa_m(\cdot\mid K,h)$.

Fix $\J(K^{(0)})<u\le\J^\star$. For $a\in\{\mathrm{exp},\mathrm{mix}\}$,
$\bar T_a=\min\{T_a(u),H\}$ counts proposals until success or exhaustion.
A last-round hit and a miss each cost $H$ proposals.
Equation~\eqref{eq:diag-score} treats the miss score $H+1$ of \eqref{eq:time}.
For $a\in\{\mathrm{exp},\mathrm{diag},\mathrm{mix}\}$, let $(\mathsf L_a f)(K)$
average $f(K_{\rm end})$ over all draws from $K$ under law $a$, including
validation. Thus
$\mathsf L_{\rm mix}=(1-\lambda)\mathsf L_{\rm exp}+\lambda\mathsf L_{\rm diag}$.
Set $\mathsf R_H=0$. For $b=H-1,\ldots,0$, define
\begin{equation}\label{eq:diag-remaining}
 \mathsf R_b(K)=\ind\{\J(K)<u\}\big[1+(\mathsf L_{\rm exp}\mathsf R_{b+1})(K)\big],
 \qquad
 \mathsf A_b(K)=\big[(\mathsf L_{\rm exp}-\mathsf L_{\rm diag})\mathsf R_{b+1}\big](K).
\end{equation}
Here $\mathsf R_b(K)$ is the expected remaining search time under exploration.
At a fixed library below $u$, $\mathsf A_b(K)$ measures the expected rounds
saved by diagnosing once and then exploring. It accounts for both the
chance of a hit and the value of a partial improvement for later search.

\begin{proposition}[Search speedup over a finite horizon]\label{t:diag}
The two runs satisfy
\begin{equation}\label{eq:diag-decomposition}
 \E_{\rm exp}\bar T_{\rm exp}-\E_{\rm mix}\bar T_{\rm mix}
 =\lambda\,\E_{\rm mix}\!\left[
 \sum_{b=0}^{\bar T_{\rm mix}-1}\mathsf A_b(K_{\rm mix}^{(b)})\right].
\end{equation}
Fix an integer $1\le H_0<H$ and constants $c_+>0$ and $c_-\ge0$.
For every $(b,K)$ with $\Pr_{\rm mix}(\bar T_{\rm mix}>b,K_{\rm mix}^{(b)}=K)>0$,
suppose that
\begin{equation}\label{eq:diag-advantage}
 \mathsf A_b(K)\ge c_+\quad (b<H_0),\qquad
 \mathsf A_b(K)\ge -c_-\quad (H_0\le b<H).
\end{equation}
Then
\begin{equation}\label{eq:diag-speedup}
 \displaystyle
 \frac{\E_{\rm exp}\bar T_{\rm exp}}{\E_{\rm mix}\bar T_{\rm mix}}
 \ge 1+\lambda\left[\frac{H_0}{H}c_+
         -\left(1-\frac{H_0}{H}\right)c_-\right].
\end{equation}
\end{proposition}
Thus $H_0/H>c_-/(c_++c_-)$ suffices for strict speedup.
Only the ratio bound uses the stage assumption \eqref{eq:diag-advantage}.

\begin{proof}[Proof of Proposition~\ref{t:diag}]
The operators in \eqref{eq:diag-remaining} act on functions of the whole
library. Two libraries of equal utility can have different remaining times.
For a fixed library below $u$, first-step conditioning gives
$\mathsf R_b(K)$ as the expected number of further rounds under exploration,
capped at $H-b$. In particular,
$\mathsf R_0(K^{(0)})=\E_{\rm exp}\bar T_{\rm exp}$.
The law of the branch coin in \eqref{eq:mix} gives
\begin{equation}\label{eq:diag-bellman}
 \mathsf R_b(K)-(\mathsf L_{\rm mix}\mathsf R_{b+1})(K)
 =1+\lambda\mathsf A_b(K),\qquad \J(K)<u .
\end{equation}

Write $K_b=K_{\rm mix}^{(b)}$ and $t=\bar T_{\rm mix}$ in this proof.
On $\{t>b\}$ the current library is below target. This event and $K_b$
are known before the fresh draws in round $b$. Multiply
\eqref{eq:diag-bellman} by $\ind\{t>b\}$, take expectations under the
mixed law and sum over $0\le b<H$. By conditional expectation,
\begin{align*}
 \E_{\rm mix}\sum_{b=0}^{t-1}\big[1+\lambda\mathsf A_b(K_b)\big]
 &=\E_{\rm mix}\sum_{b=0}^{t-1}
       \big[\mathsf R_b(K_b)-\mathsf R_{b+1}(K_{b+1})\big]\\
 &=\mathsf R_0(K^{(0)})-\E_{\rm mix}\mathsf R_t(K_t).
\end{align*}
The last term vanishes on a hit and at the horizon. This proves
\eqref{eq:diag-decomposition} without requiring the two trajectories to
visit the same libraries.

On every mixed path of positive probability, \eqref{eq:diag-advantage} gives
\begin{equation}\label{eq:diag-path}
 \sum_{b=0}^{t-1}\mathsf A_b(K_b)
 \ge (c_++c_-)\min\{t,H_0\}-c_-t
 \ge \left[(c_++c_-)\frac{H_0}{H}-c_-\right]t .
\end{equation}
Indeed, $\min\{t,H_0\}\ge tH_0/H$ for $1\le t\le H$.
Take expectations, use \eqref{eq:diag-decomposition} and divide by
$\E_{\rm mix}t\ge1$ to obtain \eqref{eq:diag-speedup}.
\end{proof}

\begin{corollary}[A prescribed speedup]\label{c:diag}
Under \eqref{eq:diag-advantage}, a factor $r_{\rm tar}>1$ is guaranteed if
\begin{equation}\label{eq:diag-target}
 \frac{H_0}{H}\ge
 \frac{c_-+(r_{\rm tar}-1)/\lambda}{c_++c_-}.
\end{equation}
\end{corollary}
\begin{proof}
Solve for $H_0/H$ in the requirement that the right side of
\eqref{eq:diag-speedup} be at least $r_{\rm tar}$.
\end{proof}

\hhead{The miss score in \eqref{eq:time}}
For the proposal count $\bar T_a$ we have $\mathsf A_{H-1}=0$.
Under \eqref{eq:time}, the last proposal can still avert a miss.
To compare $T_a(u)$ directly, set
$\mathsf R_H^{*}(K)=\ind\{\J(K)<u\}$ and compute
$\mathsf R_b^{*},\mathsf A_b^{*}$ by \eqref{eq:diag-remaining} with this
terminal value. The initial value is now $\E_{\rm exp}T_{\rm exp}(u)$
and the terminal term along the stopped mixed path is the miss indicator.
Since $T_a(u)=\bar T_a+\ind\{T_a(u)=H+1\}$, the same sum gives
\eqref{eq:diag-decomposition} with $T_a(u)$ on the left and
$\mathsf A_b^{*}$ on the right, still summing only through
$\bar T_{\rm mix}-1$. If \eqref{eq:diag-advantage} holds for
$\mathsf A_b^{*}$ with its own constants, put
$B=H_0c_+-(H-H_0)c_-$. Then \eqref{eq:diag-path} yields
\begin{equation}\label{eq:diag-score}
 \frac{\E_{\rm exp}T_{\rm exp}(u)}{\E_{\rm mix}T_{\rm mix}(u)}
 \ge 1+\lambda\frac{B}{H}
             \frac{\E_{\rm mix}\bar T_{\rm mix}}{\E_{\rm mix}T_{\rm mix}(u)}
 \ge 1+\lambda\min\left\{\frac{B}{H},\frac{B}{H+1}\right\}.
\end{equation}
The last step follows from $H/(H+1)\le\bar T_a/T_a(u)\le1$ pathwise,
using the lower endpoint for $B\ge0$ and the upper one for $B<0$.
Thus $B>0$ again suffices for strict speedup.

\hhead{Example}
Let $H=3$, $H_0=1$, $u=1$ and start at utility $0$.
Exploration follows $0\to1/2\to1$. Diagnosis from $0$ reaches $1$
with probability $p\in(0,1]$ and $1/2$ otherwise. At $1/2$ it stays
with probability $q\in[0,1]$ and reaches $1$ otherwise. Constant task
scores, zero costs and $r_{\rm val}<1/2$ realize these transitions.
Both branches improve initially, yet $\mathsf A_0(K^{(0)})=p$.
At $1/2$ the savings are $-q$ in round $1$ and zero in round $2$.
The mixed run needs a second proposal with probability $1-\lambda p$
and, conditional on that, a third with probability $\lambda q$. Thus
\[
 \E_{\rm exp}\bar T_{\rm exp}=2,\qquad
 \E_{\rm mix}\bar T_{\rm mix}=1+(1-\lambda p)(1+\lambda q).
\]
With $c_+=p$ and $c_-=q$, \eqref{eq:diag-speedup} certifies speedup for
$p>2q$, while the exact criterion is $p>q/(1+\lambda q)$.
For $T(u)$ only the mixed mean changes, by $(1-\lambda p)(\lambda q)^2$.

\section{Credit variance, ranking precision and the next selection}\label{a:variance}

\subsection{Variance within a round}

Use the conditional means and $\Lambda_b$ from Section~\ref{s:variance}.

\begin{theorem}[Variation at a fixed starting state and context]\label{t:variance}
The mean squared deviation of the estimated credit from the mean
reference credit satisfies
\begin{equation}\label{eq:decomp}
\begin{aligned}
 \E_b\|\widehat\Gamma_b-\bar\Gamma_b\|_2^2
 &=
 \underbrace{\|\bar\Gamma_{b,s}-\bar\Gamma_b\|_2^2}_{\text{squared bias}}
 +\underbrace{\E_b\|\bar\Gamma_{b,s}^W-\bar\Gamma_{b,s}\|_2^2}_{\text{shared schedule}}\\
 &\quad
 +\underbrace{\E_b\|\bar\Gamma_{b,s}^C-\bar\Gamma_{b,s}^W\|_2^2}_{\text{diagnostic proposals}}
 +\underbrace{\E_b\|\widehat\Gamma_b-\bar\Gamma_{b,s}^C\|_2^2}_{\text{ranking batch}} .
\end{aligned}
\end{equation}
The ranking term is at most $2e_s^2$ with $e_s$ from \eqref{eq:noise}.
For $\widehat g_b=\Lambda_b\widehat\Gamma_b$, the same identity holds
after applying $\Lambda_b$ to every vector, with ranking term at most
$2e_s^2/\pi_{b,\min}^2$.
\end{theorem}

\begin{proof}[Proof of Theorem~\ref{t:variance}]
For each nonempty $I\subseteq[n]$, let $\Gamma_b^{I}$ be the credit
in \eqref{eq:credit} computed on $I$, including the normalization
across the $N$ diagnostic returns on that subset. Thus
$\Gamma_b^{[n]}=\Gamma_b$ and $\Gamma_b^{\Iend}=\widehat\Gamma_b$.
Given $\mathcal C_b$, the only remaining draw is the ranking batch.
For a function $u$ of that batch write
\begin{equation}\label{eq:rows}
 \langle u\rangle_s=\binom ns^{-1}
 \sum_{\substack{I\subseteq[n]\\ |I|=s}}u(I),
 \qquad \bar\Gamma_{b,s}^C=\langle\Gamma_b^{I}\rangle_s .
\end{equation}
The mean on the right can differ from $\Gamma_b$ because the
normalizing denominator depends on $I$. For example, take two diagnostic
endpoints with different labels. Suppose their score difference is
$x>0$ on two thirds of the tasks and $-2x$ on the rest. Their full
scores agree, so $\Gamma_b=0$. At $s=1$ the first label receives
$1/2$ or $-1/2$, with mean $1/6$.

The schedule $W_b$ determines $z_b$ given $\mathcal F_b$, so the
information sets $(\mathcal F_b,z_b)$, $(\mathcal F_b,W_b)$ and
$\mathcal C_b$ are nested. In the identity
\begin{align*}
 \widehat\Gamma_b-\bar\Gamma_b
 &= (\bar\Gamma_{b,s}-\bar\Gamma_b)
   +(\bar\Gamma_{b,s}^W-\bar\Gamma_{b,s})\\
 &\quad+(\bar\Gamma_{b,s}^C-\bar\Gamma_{b,s}^W)
   +(\widehat\Gamma_b-\bar\Gamma_{b,s}^C),
\end{align*}
each of the last three terms has mean zero given the information
used to form the preceding terms. Conditional orthogonality gives
\eqref{eq:decomp}. The same calculation applies after multiplication
by $\Lambda_b$, which is fixed given $(\mathcal F_b,z_b)$.

For any zero-sum vector $\mathbf d$, its positive and negative parts
each have $\ell_1$ norm $\|\mathbf d\|_1/2$. Hence
$\|\mathbf d\|_2^2\le\|\mathbf d\|_1^2/2$. The difference of the two
credits has zero sum and $\Gamma_b$ is fixed given $\mathcal C_b$.
The conditional mean minimizes squared error, so Proposition~\ref{p:noise}
gives
\begin{equation}\label{eq:row-var}
\begin{aligned}
 \operatorname{tr}\Var(\widehat\Gamma_b\mid\mathcal C_b)
 &=\E[\|\widehat\Gamma_b-\bar\Gamma_{b,s}^C\|_2^2\mid\mathcal C_b]\\
 &\le\E[\|\widehat\Gamma_b-\Gamma_b\|_2^2\mid\mathcal C_b]
 \le 2e_{b,s}^2\le 2e_s^2 .
\end{aligned}
\end{equation}
Here $\Var$ denotes the conditional covariance matrix. The finite
population correction enters the bound through
$\xi_s^2=(n-s)/(s(n-1))$ in \eqref{eq:noise}. Taking $\E_b$
bounds the ranking term. For the weighted credit use
$\|\Lambda_b\|_{2\to 2}=1/\pi_{b,\min}$.
\end{proof}

\hhead{Contribution of individual proposals and their interactions}
Conditional on $(\mathcal F_b,W_b)$, the records
$\mathsf X_g=(M_{b,g},K_{b,g}^{\mathrm{diag}})$ are independent and identically
distributed. By \eqref{eq:rows}, $\bar\Gamma_{b,s}^C$ is a symmetric
function of these records. For $A\subseteq[N]$ define
\[
 \Psi_A=\sum_{B\subseteq A}(-1)^{|A|-|B|}
 \E[\bar\Gamma_{b,s}^C\mid\mathcal F_b,W_b,(\mathsf X_g)_{g\in B}].
\]
Summing over $A$ cancels every term except the one with $B=[N]$,
giving $\bar\Gamma_{b,s}^C=\sum_{A\subseteq[N]}\Psi_A$ with
$\Psi_\varnothing=\bar\Gamma_{b,s}^W$. For any $g\in A$, averaging
over $\mathsf X_g$ with the other records fixed cancels the terms indexed by
$B$ and $B\cup\{g\}$ for $B\subseteq A\setminus\{g\}$. Distinct
components are therefore conditionally orthogonal. Symmetry gives
\begin{equation}\label{eq:diagnostic-projections}
 \E_b\|\bar\Gamma_{b,s}^C-\bar\Gamma_{b,s}^W\|_2^2
 =\sum_{k=1}^N\binom Nk \E_b\|\Psi_{[k]}\|_2^2 .
\end{equation}
The $k=1$ term measures individual effects. The common normalization
can generate interactions involving more than two proposals.

\subsection{Precision of credit estimates and library selection}

\begin{proposition}[One batch for two accuracy targets]\label{p:precision}
Given $\mathcal C_b$, the smallest ranking size for which
$\widehat\Gamma_b$ estimates $\Gamma_b$ with conditional root mean
squared Euclidean error at most $\epsilon_{\rm rms}>0$ is
\begin{equation}\label{eq:size-exact}
 s_b(\epsilon_{\rm rms})=
 \min\left\{s\in[n]:
 \left\langle\|\Gamma_b^{I}-\Gamma_b\|_2^2\right\rangle_s
 \le\epsilon_{\rm rms}^2\right\}.
\end{equation}
For the importance-weighted update, apply $\Lambda_b$ to the
difference inside the norm.

For joint control of credit error and selection loss, put
$a_{\rm sc}=\sigma/\sigma_{\rm grp}$, taking $a_{\rm sc}=0$ if
$\sigma_{\rm grp}=+\infty$. Given $\ell_{\rm rank}>0$ and
$0<\dend<1$, fix $1\le s\le n$ before sampling so that
\begin{equation}\label{eq:size-joint}
 s\ge\min\left\{n,\left\lceil\max\left\{
 \frac{2na_{\rm sc}^2}{2a_{\rm sc}^2+(n-1)\epsilon_{\rm rms}^2},\,
 \frac{2(1+\alpha)^2}{\ell_{\rm rank}^2}\log\frac{4HN}{\dend}
 \right\}\right\rceil\right\}.
\end{equation}
Then the conditional root mean squared error of $\widehat\Gamma_b$ is at most
$\epsilon_{\rm rms}$ for every group, and with probability at least
$1-\dend$ we have $\J(K_b^\star)-\J(K^{(b+1)})\le\ell_{\rm rank}$ simultaneously
for $0\le b<H$.
\end{proposition}

\begin{proof}
Uniform sampling gives the conditional mean squared error in
\eqref{eq:size-exact} by \eqref{eq:rows}. The minimum exists because
both credit and selection errors vanish at $s=n$. For $s<n$,
\eqref{eq:row-var} bounds the conditional mean squared error by
$2e_s^2\le 2a_{\rm sc}^2(n-s)/(s(n-1))$. Requiring this upper bound to be at
most $\epsilon_{\rm rms}^2$ gives the first entry in the maximum
in \eqref{eq:size-joint}. The second ensures
$2\err\le\ell_{\rm rank}$ by \eqref{eq:end-radius}, so the ranking
claim follows from Theorem~\ref{t:safety}.
\end{proof}

Evaluating \eqref{eq:size-exact} generally requires scores outside
the ranking batch. The formula checks each size separately and
requires no monotonicity in $s$. The sufficient condition
\eqref{eq:size-joint} can be conservative when $\sigma_{\rm grp}$
is small. For joint control of the importance-weighted update and
the selection loss, use $\epsmix\epsilon_{\rm rms}/D$ in place of
$\epsilon_{\rm rms}$ in \eqref{eq:size-joint}, since
$\|\Lambda_b\|_{2\to 2}\le D/\epsmix$. Ranking and training together
require at most $2Ns$ task--library evaluations per round before caching.

\subsection{Propagation of credit error to the next selection}

\begin{proof}[Proof of Theorem~\ref{t:next}]
Throughout the proof we condition on $\mathcal C_b$. Write
$\E_{\rm rank}$ for expectation over the current ranking draw and,
when used, an independent copy. Define
\[
 \mathbf d=\widehat\Gamma_b-\Gamma_b,\qquad
 \omega_{\rm err}=\|\mathbf d\|_1/2,\qquad \boldsymbol z^{\rm err}=\Lambda_b\mathbf d .
\]
By definition, $\E_{\rm rank}\mathbf d=\bar\Gamma_{b,s}^C-\Gamma_b$ and
$\E_{\rm rank}\omega_{\rm err}^2=e_{b,s}^2$. Since the coordinates of $\mathbf d$
sum to zero, $|z^{\rm err}_m|\le\omega_{\rm err}/\pi_{b,\min}$ for all $m$.
Let $\nu_b^\circ$ denote the row for $z_b$ in $\mathcal Q_{b+1}^\circ$.
Interpolate between the two internal rows and then mix with $p_0$,
\[
 \nu^{[x]}(m)=\frac{\nu_b^\circ(m)\exp(xz^{\rm err}_m)}
                   {\sum_\ell \nu_b^\circ(\ell)\exp(xz^{\rm err}_\ell)},
 \qquad
 \pi^{[x]}=(1-\epsmix)\nu^{[x]}+\epsmix p_0,
 \qquad 0\le x\le\eta_b.
\]
Thus $\nu^{[0]}=\nu_b^\circ$ and $\nu^{[\eta_b]}=\nu_b^+$.
The corresponding sampling rows are the rows for $z_b$ in
$\mathcal P_{b+1}^\circ$ and $\mathcal P_{b+1}$, respectively.
Write $\mathcal P^{[x]}$ for $\mathcal P_{b+1}^\circ$ with its row
for $z_b$ replaced by $\pi^{[x]}$.

Fix the error vector and $K\in\mathcal L_b$. Let $Q_{K,h}(\boldsymbol m)$
be the probability of selecting a library of utility at least $v$
from $K$ given initial feedback $h$ and labels $\boldsymbol m$.
This probability is independent of $x$. Only feedback in context $z_b$
uses the interpolated row. Define
\[
 A_K(\boldsymbol m)=
 \sum_{h:\,\phi(h)=z_b} \omega_K(h) Q_{K,h}(\boldsymbol m),
 \qquad 0\le A_K(\boldsymbol m)\le\varrho_b .
\]
For each of the $N$ labels introduce an independent Bernoulli variable
$B_g^{\rm int}$ with mean $1-\epsmix$. Conditional on these variables, draw the
labels independently, using $\nu^{[x]}$ if $B_g^{\rm int}=1$ and $p_0$ otherwise.
Thus the auxiliary labels satisfy $\boldsymbol M^{[x]}=(M_g^{[x]})_{g=1}^N\sim(\pi^{[x]})^{\otimes N}$. With $\E^{[x]}$ denoting
expectation over these variables and labels, we have
\[
 f_K(x)=P^{\rm sel}_{\mathcal P^{[x]}}(K,v)
 =B_K+\E^{[x]} A_K(\boldsymbol M^{[x]}),
\]
where $B_K$ is the probability of a different context and a selection
of utility at least $v$. It is constant in $x$. When all $B_g^{\rm int}$ vanish,
the conditional label law is also constant in $x$. The range of $A_K$
therefore gives $|f_K(\eta_b)-f_K(0)|\le\varrho_b(1-\epsmix^N)$.

Write $m_x$ and $V^{[x]}$ for the mean and variance of $z^{\rm err}_M$
under $M\sim\nu^{[x]}$, and put
\[
 L_{\rm int}=\sum_{g=1}^N B_g^{\rm int},\qquad
 \mathsf S_x=\sum_{g=1}^N B_g^{\rm int}(z^{\rm err}_{M_g^{[x]}}-m_x).
\]
The score $\mathsf S_x$ of the joint law has conditional mean zero and
variance $L_{\rm int} V^{[x]}$ given the Bernoulli variables. Since $m'_x=V^{[x]}$,
differentiating the finite sum gives
\begin{align*}
 f'_K(x)&=\E^{[x]}[A_K(\boldsymbol M^{[x]})\mathsf S_x],\\
 f''_K(x)&=\E^{[x]}[A_K(\boldsymbol M^{[x]})(\mathsf S_x^2-L_{\rm int} V^{[x]})].
\end{align*}
Both $\E^{[x]}\mathsf S_x^2$ and $\E^{[x]}[L_{\rm int} V^{[x]}]$ equal $N(1-\epsmix)V^{[x]}$,
with $V^{[x]}\le\omega_{\rm err}^2/\pi_{b,\min}^2$. Applying Cauchy--Schwarz
to the first derivative after centering $A_K$ and bounding the two
nonnegative terms in the second derivative separately gives
\[
 |f'_K(x)|\le\frac{\varrho_b\sqrt{N(1-\epsmix)}\,\omega_{\rm err}}{2\pi_{b,\min}},
 \qquad
 |f''_K(x)|\le\frac{\varrho_b N(1-\epsmix)\omega_{\rm err}^2}{\pi_{b,\min}^2}.
\]
Integrating the first derivative for the actual winner $K^+$ and
using $\E_{\rm rank}\omega_{\rm err}\le e_{b,s}$ gives the second
bound in \eqref{eq:next}.

Draw an independent copy of the ranking batch and let $K'$ be its
winner under the same tie rule. Keep the original error $\mathbf d$
in $f_{K'}$. At $x=0$ the row $\nu_b^\circ$ is fixed given
$\mathcal C_b$, so $f'_K(0)$ is linear in $\mathbf d$ for each
fixed $K$. Conditional on $K'$, taking the mean of $f'_{K'}(0)$
therefore replaces $\mathbf d$ by $\bar\Gamma_{b,s}^C-\Gamma_b$.
The first derivative bound applied to this zero-sum vector gives
\[
 \eta_b|\E_{\rm rank}f'_{K'}(0)|\le\varrho_b\chi_b^{\rm bias}/2 .
\]
When $K^+=K'$, both derivatives coincide. Using the first derivative
bound twice and applying Cauchy--Schwarz gives
\begin{align*}
 \eta_b\left|\E_{\rm rank}[f'_{K^+}(0)-f'_{K'}(0)]\right|
 &\le\frac{\varrho_b\eta_b\sqrt{N\mwshare}}{\pi_{b,\min}}\,
      \E_{\rm rank}[\omega_{\rm err}\,\ind\{K^+\ne K'\}]\\
 &\le\varrho_b\chi_b\sqrt{\delta_b^{\rm lib}} .
\end{align*}
Taylor's formula and the second derivative bound give a remainder
of at most $\varrho_b\chi_b^2/2$ in absolute conditional expectation.
Adding the last three bounds proves the third estimate in
\eqref{eq:next}. Integrating the tail difference over the reference
utility range proves the assertion about conditional means.
\end{proof}
\Needspace{12\baselineskip}

\section{An optional product test for sparse edits}\label{a:product}

Keep the shared batches, sizes and error allocation of
Section~\ref{s:gate}. Before drawing $I_b^{\rm val}$, use a fixed rule
of $(K,h_b,\candidate)$, common to both proposal types and all rounds,
to choose either \eqref{eq:gain-bound} or the following product test
and, in the latter case, $\upsilon\in(0,1)$. With
$d_i=d_i(K,\candidate)$ and $R_{\rm span}=1+\alpha+\mu$, set
\begin{equation}\label{eq:product-test}
 C=\ind\left\{\sum_{i\in I_b^{\rm val}}
 \log\left(1+\upsilon\frac{d_i}{R_{\rm span}}\right)
 \ge\log(1/\dprop)\right\}.
\end{equation}
This fixed-sample test is related to the betting approach of
Waudby-Smith and Ramdas~\cite{bet}. Conditional on $\mathcal H_b^+$,
the factors $y_i=1+\upsilon d_i/R_{\rm span}$ are fixed and positive.
If $\Delta\le0$, Maclaurin's inequality for elementary symmetric means
gives
\[
 \E\!\left[\prod_{i\in I_b^{\rm val}}y_i\given\mathcal H_b^+\right]
 =\binom{n}{n_{\rm val}}^{-1}\!
   \sum_{\substack{I\subseteq[n]\\ |I|=n_{\rm val}}}\prod_{i\in I}y_i
 \le \left(\frac1n\sum_i y_i\right)^{n_{\rm val}}\le1 .
\]
Indeed, replacing the largest and smallest entries by their mean
increases or preserves the terms containing both and preserves the
sum of the remaining terms. Iterating gives the constant vector in
the limit, since each step reduces the sum of squared deviations by
half the squared range. Markov's inequality now gives
\eqref{eq:false-accept}. Choosing $\upsilon$ on the validation batch
would require a separate error analysis.

\hhead{Power for binary outcomes}
With $\alpha=\mu=0$ and binary scores, let $n_\pm$ and $\ell_\pm$
count differences $d_i=\pm1$ in the pool and the batch, respectively.
For fixed $\ell_-$, \eqref{eq:product-test} requires at least
\begin{equation}\label{eq:win-count}
 \ell_{\min}(\ell_-,\upsilon)=\left\lceil
 \frac{\log(1/\dprop)-\ell_-\log(1-\upsilon)}{\log(1+\upsilon)}
 \right\rceil
\end{equation}
wins. Counting subsets gives the exact power
\begin{equation}\label{eq:product-power}
 \Pi(n_+,n_-,\upsilon)=
 \sum_{\substack{\ell_+,\ell_-\ge0,\,\ell_++\ell_-\le n_{\rm val}\\\ell_+\ge \ell_{\min}(\ell_-,\upsilon)}}
 \frac{\binom{n_+}{\ell_+}\binom{n_-}{\ell_-}
       \binom{n-n_+-n_-}{n_{\rm val}-\ell_+-\ell_-}}{\binom n{n_{\rm val}}} .
\end{equation}
Infeasible counts contribute zero. For $0<\Delta_0\le1$ put
$\ell_{\rm net}=\lceil n\Delta_0\rceil$. Holding $\upsilon$ fixed, the
least power over all count tables with $\Delta\ge\Delta_0$ is
\begin{equation}\label{eq:uniform-power}
 \underline{\Pi}(\Delta_0,\upsilon)=
 \min_{n_-=0,\ldots,\lfloor(n-\ell_{\rm net})/2\rfloor}
       \Pi(n_-+\ell_{\rm net},n_-,\upsilon).
\end{equation}
Indeed, for fixed $n_-$, changing surplus wins to ties can only
decrease the product. The smallest admissible win count is
$n_-+\ell_{\rm net}$, feasible precisely when $2n_-+\ell_{\rm net}\le n$.

\hhead{Scope}
For \eqref{eq:power-condition}, preselect $1\le n_{\rm val}<n$ so
that \eqref{eq:uniform-power} is at least $1-\beta$ for every allowed
$\upsilon$. If the rule also uses \eqref{eq:gain-bound}, check its
power at the same size, for instance by \eqref{eq:detection-size}
when $0<\beta<1$. Such a size need not exist. For general scores or
nonzero costs, \eqref{eq:false-accept} still holds, but power must
be checked using the actual differences. For editor comparisons,
verify the required ordering and support assumptions under the
resulting endpoint laws.
\Needspace{14\baselineskip}

\section{Full ranking and the effect of the step size}\label{a:full}

Assume $s=n$ and Assumptions~\ref{as:lr} and~\ref{as:order}.
Proposition~\ref{p:support} and Appendix~\ref{a:scale} also use
Assumption~\ref{as:support}.
As in Appendix~\ref{a:comparison}, take $\mathsf U=\J(K^{(H)})$ with
$Z_b=1$ for utility, or $\mathsf U=H+1-T(u)$ with $Z_b=\ind\{T(u)>b\}$ for
time. Use the corresponding $v_b$, $\Phi_b$ and $S_{b,j}$.

\subsection{Equality when the opportunity is absent}\label{a:equality}
Compare runs that use the online rule for the first $b+1$ and
$b$ rounds, respectively, and then draw from $p_0$. Their laws
agree through $h_b$. At $s=n$ both tails in \eqref{eq:sandwich}
coincide. The frozen continuation for fixed labels in an active round
is therefore $\Phi_b$ from Appendix~\ref{a:comparison}. Inactive
rounds contribute zero. Summing the successive differences gives
\begin{equation}\label{eq:full-hybrid}
 \E_{\fon} \mathsf U-\E_{\ffr,n} \mathsf U=\sum_{b=0}^{H-1}\E_{\fon}
 \left[ Z_b
 \sum_{\boldsymbol m\in\methods^N}
 (\pi_b^{\otimes N}(\boldsymbol m)-p_0^{\otimes N}(\boldsymbol m))
 \Phi_b(K^{(b)},h_b,\boldsymbol m)\right].
\end{equation}
Here $\pi_b$ is the active row under the online rule being evaluated.
The sensitivity $S_{b,j}$ is evaluated at $(K^{(b)},h_b)$.

\begin{proposition}[When a zero derivative implies equality]\label{p:support}
Take $s=n$ under Assumptions~\ref{as:lr}--\ref{as:support}.
If \eqref{eq:opportunity} fails, the sampled update \eqref{eq:editor-update}
leaves expected terminal utility equal to its frozen counterpart for
every finite $\eta\ge0$. The same holds for expected hitting time
if \eqref{eq:opportunity-time} fails.
\end{proposition}

\begin{proof}
Fix a positive-probability online record through $h_b$ with
$Z_b=1$. As in Lemma~\ref{l:swap}, retain schedules, labels,
endpoints, ranking batches and inherited libraries. The frozen law
also assigns positive probability to this record. If every earlier
round with $a_r>0$ and $z_r=z_b$ has equal diagnostic scores within that
round, each such update vanishes by the convention at $\sigma_{A,r}=0$,
so $\nu_b=\pi_b=p_0$. This also holds on the first visit.

Otherwise, two diagnostic scores differ in one such round $r$.
If $S_{b,j}>0$ for some $j$, assign the labels
$m_{z_b}(j+1)$ and $m_{z_b}(j)$ to the positions of the higher
and lower diagnostic scores, respectively. Keep the diagnostic and mixed endpoints
at both positions fixed. By common support for both types, conditional
independence and positivity of $p_0$, this relabeled record has positive
frozen probability. The inherited libraries, feedback contexts and hit
status stay fixed. The two scores differ, so $\sigma_{A,r}>0$ and the
normalized advantages retain their order. Thus $P_{r,j}>0$ in context
$z_r=z_b$, which would
give \eqref{eq:opportunity} for utility or \eqref{eq:opportunity-time}
for time, contrary to the hypothesis.

Thus in the second case every adjacent sensitivity is zero. Each is
an average of nonnegative differences in one coordinate of $\Phi_b$
over a full-support law for the others. All those differences must
vanish. Position symmetry gives the same conclusion for every coordinate,
so $\Phi_b$ is constant in the label vector. In both cases the term
in \eqref{eq:full-hybrid} is zero.
\end{proof}

\hhead{A zero derivative can mask a loss without common support}
Take $s=n$, $H=N=2$, $D=3$, $a_0=1$, one context $z$ and $u=1$.
Two libraries $A,B$ score $1/2,1$, respectively, on every task,
and all others score zero. Start at a zero-score library.
Set $\alpha=\mu=0$, $n=128$, $n_{\rm val}=100$ and $\dval=0.05$.
Then $r_{\rm val}=\sqrt{2\log(160)/100}<1/2$.
Exploration returns the current library $K$.
The optional coverage condition \eqref{eq:design} is not imposed. In increasing rank order
choose deterministic diagnostic scripts with the following endpoints
\[
  \begin{cases}
    (K,A,B),&\J(K)=0,\\
    (A,A,B),&K=A,\\
    (B,B,B),&K=B .
  \end{cases}
\]
All strict improvements pass \eqref{eq:gain-bound}. A script can undo
its own edit to propose $K$. Each mixed endpoint is either $K$ or
the diagnostic endpoint of its pair. Assumption~\ref{as:lr} holds
for every $\gamma>1$ because the endpoints are ordered.
From either lower level the group reaches $B$ exactly when a label
of rank three is drawn. From $A$ the score cannot fall, and $B$ is
absorbing. Thus Assumption~\ref{as:order} holds, whereas
Assumption~\ref{as:support} fails.

Only a first-round draw of ranks one and two, in either order, can
both change the row and leave $B$ unreached. This event has probability
$2/9$. On it, $P_{0,2}=0$ and the rank-one and rank-two methods have
identical effects at $A$. On every other draw either the diagnostic
scores coincide or the run reaches $B$. Hence both opportunity
conditions fail. On the event of probability $2/9$ the credit in
rank order is $(-1/2,1/2,0)$. For $\eta>0$ this gives
\[
 p:=\pi_1(m_z(3))
 =\frac{\epsmix}{3}+\frac{\mwshare}{1+2\cosh(3\eta/2)}<\frac{1}{3} .
\]
Conditional on this event, the second round hits $B$ with probability
$1-(1-p)^2$ online and $1-(2/3)^2$ under the frozen editor.
The unconditional expected time saved is
$\frac{2}{9}[(2/3)^2-(1-p)^2]<0$, and the terminal utility gain is half
this quantity. Both derivatives at zero vanish. Thus the two ordering
assumptions alone do not suffice for the equality conclusion.

\Needspace{10\baselineskip}

\subsection{A step size inversely proportional to the horizon}\label{a:scale}

\begin{proof}[Proof of Corollary~\ref{c:scale}]
We compare assignments under the online law in \eqref{eq:full-hybrid}.
Changing one past comparison can affect every later label draw.
We first bound the change in their joint likelihood.

\hhead{Replaying a record}
Put $x_\eta=D(H-1)\eta$. For a logit vector $v$ write
$\mathfrak q(v)=\operatorname{softmax}(v)$ and
$\mathfrak p(v)=(1-\epsmix)\mathfrak q(v)+\epsmix p_0$.
At full ranking $\widehat\Gamma_r=\Gamma_r$. The logits for context $z$
before round $b$ are
\[
 u_{b,z}^\eta=\eta\sum_{\substack{r<b\\z_r=z}}\Gamma_r/\pi_r,
 \qquad \nu_b=\mathfrak q(u_{b,z_b}^\eta),\qquad
 \pi_b=\mathfrak p(u_{b,z_b}^\eta),
\]
with coordinatewise division. For $\|v\|_\infty\le x_\eta$, each entry
of both laws lies in $[e^{-2x_\eta}/D,e^{2x_\eta}/D]$.
Here $e^{2x_\eta}<2$ by \eqref{eq:scale}.
Since $\|\Gamma_r\|_\infty\le 1/2$ by Theorem~\ref{t:drift},
each increment has norm at most $D\eta$ in this box.
Induction from zero gives $\|u_{b,z}^\eta\|_\infty\le x_\eta$ throughout.

Fix $r<b$ and retain schedules, labels, endpoints and inherited libraries
through round $b-1$, together with $h_b$. As in Appendix~\ref{a:global},
integrate out scripts and coins. Recompute the weight tables from the
record. In round $r$ either change two labels with all endpoints
fixed or apply the two-case transformation of Appendix~\ref{a:global}.
Both operations preserve the inherited path. Keep all observations
outside round $r$ fixed and replay the updates.
The logit tables differ by at most $2D\eta$ just after $r$ in maximum
norm. Each $\log\mathfrak p_m(v)$ is $2$-Lipschitz in this norm,
since the gradient of $\log\mathfrak q_m(v)$ has $\ell_1$ norm at most
two and mixing reduces its norm. Thus $1/\mathfrak p_m(v)$ is
$2De^{2x_\eta}$-Lipschitz in the box, with $2De^{2x_\eta}\le4D$. Each subsequent $\Gamma$ is unchanged,
so one update multiplies the distance by at most $1+2D\eta$.
The distance stays below $2D\eta e^{2x_\eta}$. Only label probabilities
change in the later record likelihood. For the at most $N(H-1)$ later
draws, the absolute log likelihood ratio is at most
$4Nx_\eta e^{2x_\eta}\le 8Nx_\eta$.

\hhead{Two comparisons at a fixed history}
Define the mean positive normalized difference over $[N]^2$ by
\[
 B_r^{\rm cmp}=\frac{1}{N^2}\sum_{g\ne g'}
  [\widetilde A_{r,g}-\widetilde A_{r,g'}]_+ .
\]
Since $\sum_g\widetilde A_{r,g}=0$, \eqref{eq:credit} gives
\[
 \|\Gamma_r\|_1\le \frac1N\sum_g|\widetilde A_{r,g}|
 \le \frac{1}{N^2}\sum_{g\ne g'}
 |\widetilde A_{r,g}-\widetilde A_{r,g'}|=2B_r^{\rm cmp}.
\]
\eqref{eq:scale} gives $8Nx_\eta\le(\log\gamma)/2$ and
$(8N+4)x_\eta\le\log 2$, using $1-\gamma^{-1/2}\le(\log\gamma)/2$.
For each unordered pair of positions with labels on opposite sides
of rank $j$, apply the matching in Appendix~\ref{a:global}. It
preserves $\mathcal I_b$ and $\sigma_{A,r}$ and interchanges the
normalized advantages assigned to the two labels. Even when the
labels move with their mixed endpoints, the product of their
sampling probabilities is unchanged because both use the same
pre-update row. The mixed endpoint factors also cancel. Thus the
positive record has at least $\gamma$ times the likelihood of the
negative record through round $r$. Including the later draws gives
a likelihood ratio of at least $\gamma e^{-8Nx_\eta}\ge\sqrt\gamma$.
Summing the paired contributions to the reference form of
\eqref{eq:cross} gives
\begin{equation}\label{eq:scale-swap}
 \E_{\fon}[D_{r,j}\mid\mathcal I_b]\ \ge\
 (1-\gamma^{-1/2})\E_{\fon}[P_{r,j}\mid\mathcal I_b].
\end{equation}

Next fix all entries of the record except two labels in round $r$,
keeping both endpoint pairs fixed. Any assignment of the two labels
has likelihood at least
$\kappa_{\rm ov}^4 e^{-(8N+4)x_\eta}\ge\kappa_{\rm ov}^4/2$
times that of any other. Both draws use the same row before the
update. Mixing with the uniform law gives
$\max_m\pi_r(m)/\min_m\pi_r(m)\le
\max_m\nu_r(m)/\min_m\nu_r(m)\le e^{2x_\eta}$.
Thus the two label probabilities cost at most a factor $e^{4x_\eta}$.
Each of the four endpoint likelihood ratios is at least
$\kappa_{\rm ov}$ and the remaining factor comes from replay.
The mixed endpoints satisfy the
same ratio bound by \eqref{eq:mix}, since exploration is independent of
the label. All assignments have positive probability by
Assumption~\ref{as:support}. Relabeling leaves the normalized
advantages fixed. For an ordered pair with positive normalized
difference, $j(D-j)$ of the $D^2$ assignments contribute to
$P_{r,j}$. Their total conditional probability is at least
$\kappa_{\rm ov}^4 j(D-j)/(2D^2)\ge\kappa_{\rm ov}^4/(4D)$.
Summing over the ordered pairs and conditioning on $\mathcal I_b$ gives
\begin{equation}\label{eq:scale-spread}
 \E_{\fon}[P_{r,j}\mid\mathcal I_b]\ \ge\
 \frac{\kappa_{\rm ov}^4}{4D}\E_{\fon}[B_r^{\rm cmp}\mid\mathcal I_b].
\end{equation}

\hhead{The change in continuation value}
Fix a record through $h_b$. For $0\le t\le1$ put
$\nu_b^{[t]}=\mathfrak q(tu_{b,z_b}^\eta)$ and
$\pi_b^{[t]}=\mathfrak p(tu_{b,z_b}^\eta)$.
Let $\Psi_b(t)$ be the mean of $\Phi_b(K^{(b)},h_b,\cdot)$ under
$(\pi_b^{[t]})^{\otimes N}$. Write $S_{b,j}^{[t]}$ for the sensitivity
in \eqref{eq:sensitivity} with the other $N-1$ labels drawn from
$\pi_b^{[t]}$. The differences at fixed other labels are nonnegative
by Appendix~\ref{a:comparison}. Hence $S_{b,j}^{[t]}=0$ if $S_{b,j}=0$,
and otherwise
\[
 e^{-2(N-1)x_\eta}\le S_{b,j}^{[t]}/S_{b,j}\le e^{2(N-1)x_\eta}.
\]
Recall $U_{b,j}=\mathcal M_{z_b,>j}$. Differentiating the product law,
using the symmetry of $\Phi_b$ established in
Appendix~\ref{a:comparison} and summing by parts over ranks,
gives $\Psi_b'(t)=N\sum_j S_{b,j}^{[t]}\frac{d}{dt}\pi_b^{[t]}(U_{b,j})$.
The softmax derivative then yields
\[
 \begin{aligned}
 \Psi_b'(t)
 &=N(1-\epsmix)\eta
   \sum_{\substack{r<b\\z_r=z_b}}\ \sum_{j:S_{b,j}>0}
      S_{b,j}\,\mathfrak D_{b,r,j}(t),\\
 \mathfrak D_{b,r,j}(t)
 &=\sum_{m\in\methods}\Gamma_r(m)
   \big(\ind\{m\in U_{b,j}\}-\nu_b^{[t]}(U_{b,j})\big)
   \frac{\nu_b^{[t]}(m)S_{b,j}^{[t]}}{\pi_r(m)S_{b,j}} .
 \end{aligned}
\]
Replacing the final fraction by one gives $D_{r,j}$ since
$\sum_m\Gamma_r(m)=0$. The absolute logarithm of that fraction
is at most $2(N+1)x_\eta\le1$. Consequently,
\[
 |\mathfrak D_{b,r,j}(t)-D_{r,j}|
 \le 2\big(e^{2(N+1)x_\eta}-1\big)B_r^{\rm cmp}
 \le 8(N+1)x_\eta B_r^{\rm cmp}.
\]
On $\{z_r=z_b,\,S_{b,j}>0\}$, taking conditional expectations
and using \eqref{eq:scale-swap} and \eqref{eq:scale-spread} yields
\[
  \E_{\fon}[\mathfrak D_{b,r,j}(t)\mid\mathcal I_b]
  \ge\left(1-\gamma^{-1/2}
       -\frac{32D(N+1)x_\eta}{\kappa_{\rm ov}^4}\right)
       \E_{\fon}[P_{r,j}\mid\mathcal I_b].
\]
The coefficient is strictly positive by \eqref{eq:scale}.
The context indicators, $Z_b$ and $S_{b,j}$ are $\mathcal I_b$-measurable.
Integrating over $t$ and summing in \eqref{eq:full-hybrid} proves
noninferiority. The online and frozen laws have the same record support,
so \eqref{eq:opportunity} and \eqref{eq:opportunity-time} give strict
improvement for the respective objectives. Proposition~\ref{p:support}
gives equality when the corresponding condition fails.
\end{proof}

\section{Context-dependent initial distributions}\label{a:context}

Replace the uniform prior in \eqref{eq:outer-mix} by a context-specific
probability row $p_0(\cdot\mid z)$. Let both editors start from
$\mathcal Q_0=\mathcal P_0=(p_0(\cdot\mid z))_{z\in\mathcal Z}$ with
$p_*=\min_{z\in\mathcal Z,\,m\in\methods}p_0(m\mid z)>0$.
Use the initial row of each context for exploration at every visit. Then
$p_b(\cdot\mid z)=\mwshare q_b(\cdot\mid z)+\epsmix p_0(\cdot\mid z)$
and $\underline p=\epsmix p_*$. Freeze this table in the comparator.
In \eqref{eq:sensitivity}, draw the remaining labels from
$p_0(\cdot\mid\phi(h))$. In
Assumption~\ref{as:order} use the tails $P^{\rm sel}_{\mathcal P_0}$ and $P^{\max}_{\mathcal P_0}$, averaged over the initial
feedback at each library.

\begin{proposition}[Nonuniform initial rows]\label{p:context}
Replace the uniform initialization in \eqref{eq:outer-mix} by the positive initial rows above.
With the indicated frozen laws and the other hypotheses unchanged,
Theorems~\ref{t:performance}, \ref{t:time}, \ref{c:full}
and~\ref{t:full-time} hold with this $p_*$. The same is true
of Corollary~\ref{c:sample}.
\end{proposition}

\begin{proof}
In \eqref{eq:replay}, replace $p_0$ by $p_0(\cdot\mid z_b)$ throughout
the active row. All earlier visits in that sum have the same prior.
Thus \eqref{eq:likelihood} and \eqref{eq:score} use the denominator
$p_0(M_{b,i}\mid z_b)$, which cancels the frozen sampling mass in
\eqref{eq:derivative}. The log normalizer still has derivative zero
because each normalized credit vector sums to zero. The variance and covariance
bounds leading to \eqref{eq:prob-control} hold under any initial law.
The remainder estimate therefore uses the common floor $\epsmix p_*$.
The bound $e_s$ in \eqref{eq:noise} is uniform over feasible
groups and hence independent of the prior.
The exchange in Lemma~\ref{l:swap} preserves all contexts, and the
relabeling in Proposition~\ref{p:support} has positive probability under
each prior. In the exchange the two labels come from the same row, so permuting
them preserves the product of their prior masses. The relabeling
argument uses only positivity of the prior masses in addition to common endpoint support.
The coupling in the proof of Corollary~\ref{c:sample} gives matching contexts and
priors until the first disagreement.
\end{proof}
The explicit step size in Corollary~\ref{c:scale}, the concentration
bound in Theorem~\ref{t:concentration} and the common-target bounds
in Section~\ref{s:common-target} retain the uniform prior.
\Needspace{12\baselineskip}

\section{Proofs for success probabilities and common-target editing}\label{a:extensions}

\subsection{Success probabilities and proposal budgets}\label{a:deadlines}

\begin{proof}[Proof of Theorem~\ref{t:deadline}]
Restrict the records of Appendix~\ref{a:finite} to rounds $0,\ldots,t-1$.
Keep the validation level \eqref{eq:allocation} fixed. The update after
selection in round $t-1$ cannot affect success by $t$. At $t=1$ the
first-round laws coincide and all sums in \eqref{eq:hit-signal} and
\eqref{eq:hit-costs} are empty.

For the reward $\mathsf U=\ind\{T(u)\le t\}$, use $Z_b=\ind\{T(u)>b\}$
and $L_b=1$ for $b<t$ in Appendix~\ref{a:comparison}. Since $P$ preserves
monotonicity, \eqref{eq:hit-values} gives nondecreasing functions with
values in $[0,1]$ by backward induction. In particular, the function
$\Phi_b$ of the label vector defined there with $v_b=v_b^{\mathrm P}$
is symmetric and nondecreasing in each rank by Lemma~\ref{l:methods}.
Thus $S_{b,j}^{\mathrm P}\ge0$.

\hhead{First variation}
Write $d_{\mathrm P,s}$ for the right derivative of the gain at zero.
In \eqref{eq:likelihood} and \eqref{eq:score} retain only $b<t$.
Averaging each label against $p_0$ cancels its denominator in the score.
As in \eqref{eq:derivative}, this gives
\[
 d_{\mathrm P,s}=\mwshare N\sum_{0\le r<b<t}a_r
 \E_{\frs}\!\left[\ind\{z_r=z_b\}
       \sum_m\widehat\Gamma_r(m)V_{b,s}^{\rm act}(m)\right].
\]
Here $V_{b,s}^{\rm act}(m)$ is the frozen conditional success probability
averaged over the position fixed to $m$. For $Z_b=1$, the ideal value
is $V_b^{\rm ideal}(m)=\E_m^{K^{(b)},h_b}[v_b^{\mathrm P}(\J(K_b^\star))]$.
For $Z_b=0$, both values equal one.

The argument for \eqref{eq:continuation-error} gives
\[
 0\le V_b^{\rm ideal}(m)-V_{b,s}^{\rm act}(m)\le(t-b)\rankerr_s .
\]
Indeed, \eqref{eq:noise-control} bounds the probability of selecting
a strictly inferior endpoint even with one label fixed. In later
frozen rounds, \eqref{eq:sandwich} and \eqref{eq:noise-control} bound
the loss for a nondecreasing function of range at most one by the
same $\rankerr_s$.
The errors accumulate only until a hit or the deadline.

Since $\widehat\Gamma_r$ has sum zero and $\ell_1$ norm at most one
by Theorem~\ref{t:drift}, replacing the actual value by the ideal
one costs at most $(t-b)\rankerr_s/2$ per scalar product. Replacing
$\widehat\Gamma_r$ by $\Gamma_r$ then costs at most
$\|\widehat\Gamma_r-\Gamma_r\|_1/2$, whose expectation is at most
$e_s$ by \eqref{eq:noise-control}. Both bounds hold with the context
indicator since we can drop it after taking absolute values.
On $\{z_r=z_b\}$, summation by parts using \eqref{eq:cuts} gives
\[
 \sum_m\Gamma_r(m)V_b^{\rm ideal}(m)
   =Z_b\sum_{j=1}^{D-1}S_{b,j}^{\mathrm P} D_{r,j}.
\]
The multipliers $\ind\{z_r=z_b\}Z_b S_{b,j}^{\mathrm P}$ are nonnegative
and $\mathcal I_b$-measurable. Applying \eqref{eq:swap} and summing
the errors with weights $\mwshare Na_r$ gives
\[
 d_{\mathrm P,s}\ge\mathcal G_{\mathrm P,s}
             -A_{\mathrm P}\rankerr_s-B_{\mathrm P}e_s .
\]
At $s=n$ both errors vanish, so the upper bound in \eqref{eq:swap}
also gives $d_{\mathrm P,n}\le\mathcal G_{\mathrm P,n}/c_\gamma$.

\hhead{Finite steps}
Applying \eqref{eq:remainder} to $\mathsf U$ and $1-\mathsf U$
on the prefix gives \eqref{eq:absolute-remainder} with $L_0=1$.
The bound on the expected positive part of the log likelihood error
per label in Appendix~\ref{a:finite} uses only the preceding record
and is at most $\eta^2\quadmix w_b^2$. Thus
\[
 \left|\Delta_{\mathrm P}(\eta,s;t,u)-\eta d_{\mathrm P,s}\right|
 \le\eta^2\quadmix N\sum_{b=1}^{t-1}w_b^2=\eta^2 C_{\mathrm P}.
\]
This proves \eqref{eq:hit-bound} and \eqref{eq:hit-slope}.
The sum in \eqref{eq:hit-signal} is nonnegative term by term.
At $s=n$ it is positive exactly under \eqref{eq:hit-event} for some
indices with $a_r>0$. Then $w_b>0$, so $C_{\mathrm P}>0$ and
\eqref{eq:hit-bound} gives the stated interval of strict improvement.

\hhead{Equality}
Suppose $s=n$, Assumption~\ref{as:support} holds and no such indices
exist. The two outer tails in \eqref{eq:sandwich} agree. Hence $\Phi_b$
gives the exact frozen continuation on active histories. Switching
one round at a time from frozen to online sampling as in
\eqref{eq:full-hybrid} expresses the gain as the sum over $b<t$ of
the online expectations of
\[
 Z_b\sum_{\boldsymbol m\in\methods^N}
 \big(\pi_b^{\otimes N}(\boldsymbol m)-p_0^{\otimes N}(\boldsymbol m)\big)
 \Phi_b(K^{(b)},h_b,\boldsymbol m).
\]
Fix an active online record of positive probability through $h_b$.
It has positive frozen probability. If the diagnostic returns are
tied within every earlier round $r$ with $z_r=z_b$ and $a_r>0$,
then $\pi_b=p_0$. Otherwise choose two unequal returns in one such
round. If $S_{b,j}^{\mathrm P}>0$, assign ranks $j+1$ and $j$ to the
higher and lower returns, keeping both pairs of endpoints fixed.
As in Proposition~\ref{p:support}, common support gives this record
positive frozen probability. The inherited path, feedback and hit
status are unchanged, while $P_{r,j}>0$, contradicting the hypothesis.
Thus all adjacent sensitivities vanish in this case. Each averages
nonnegative differences over a law with full support on the remaining
labels. Every difference vanishes, and symmetry makes $\Phi_b$
constant in the label vector. In either case the displayed term is
zero for every finite $\eta$.
\end{proof}

\begin{proof}[Proof of Corollary~\ref{c:hit-order}]
Replacing $u$ by the smallest level in $\levels$ at least $u$
leaves every hit event and \eqref{eq:hit-values} unchanged.
There are finitely many such levels and deadlines. Take
$\eta_{\rm dom}$ to be the minimum of
$\mathcal G_{\mathrm P,n}/C_{\mathrm P}$ over pairs with positive signal,
or one if there are none. Theorem~\ref{t:deadline} gives
\eqref{eq:hit-order} for all pairs at once, including equality
at every pair with zero signal.

For the explicit equal-step condition, use the same change of
sampling law as in the equality proof above. Put $x_\eta=D(H-1)\eta$.
The replay bounds \eqref{eq:scale-swap} and \eqref{eq:scale-spread}
hold unchanged for $r<b<t$ since they involve only the record
through $h_b$. Use the interpolation in Appendix~\ref{a:scale}
with parameter $x\in[0,1]$ and $v_b=v_b^{\mathrm P}$. Under
$\pi_b^{[x]}$, the likelihood ratio for the other $N-1$ labels
relative to $p_0$ lies in
$[e^{-2(N-1)x_\eta},e^{2(N-1)x_\eta}]$.
Each adjacent difference of $\Phi_b$ is nonnegative, so the
interpolated sensitivity vanishes if $S_{b,j}^{\mathrm P}=0$ and
otherwise its ratio to $S_{b,j}^{\mathrm P}$ lies in the same interval.

Consequently the product derivative in Appendix~\ref{a:scale} applies
with the hit sensitivities. For $z_r=z_b$ and $S_{b,j}^{\mathrm P}>0$,
its factor $\mathfrak D_{b,r,j}(x)$ differs from $D_{r,j}$ by at
most $8(N+1)x_\eta B_r^{\rm cmp}$. The two replay bounds yield
\[
 \E_{\fon}[\mathfrak D_{b,r,j}(x)\mid\mathcal I_b]
 \ge\left(1-\gamma^{-1/2}
     -\frac{32D(N+1)x_\eta}{\kappa_{\rm ov}^4}\right)
     \E_{\fon}[P_{r,j}\mid\mathcal I_b]\ge0
\]
under \eqref{eq:scale}. Multiplying by the measurable factor
$N\mwshare\eta Z_b S_{b,j}^{\mathrm P}$, taking expectations, integrating
over $x$ and summing over the indicated indices gives
\eqref{eq:hit-order} for every $t,u$.

Finally, the convention $T(u)=H+1$ on a miss gives the identity
\[
 \E_{\ffr}f(T_\ffr(u))-\E_{\fon}f(T_\fon(u))
 =\sum_{t=1}^H\big(f(t+1)-f(t)\big)\Delta_{\mathrm P}(\eta,n;t,u).
\]
All terms are nonnegative for nondecreasing $f$. For $f(t)=t$,
the sum is positive precisely when at least one deadline has
a strictly positive gain.
\end{proof}

\begin{proof}[Proof of Corollary~\ref{c:hit-budget}]
Every deadline that meets the probability requirement for the
frozen editor also meets it for the online editor. If the online
budget is strictly smaller, its first qualifying deadline is finite
and the frozen editor falls short there. Conversely, if only the
online editor qualifies at some deadline, monotonicity in $t$
excludes every earlier deadline for the frozen editor. This also
covers an infinite frozen budget.
\end{proof}

\Needspace{11\baselineskip}
\subsection{Editing ability on common targets}\label{a:common-target}

\begin{proof}[Proof of Theorem~\ref{t:common-target}]
Condition on a schedule $w$ consistent with $K,h$. For a threshold $v$,
let $a_{w,v}(m)$ be the probability that both validated endpoints
of one pair with label $m$ have utility below $v$. The proof of
Lemma~\ref{l:methods} shows that this probability is nonincreasing
in rank. Given $w$, the labels are independent draws from $\pi$
and the pairs are conditionally independent. Hence
\[
 \Pr_{K,\pi}\{\J(K_b^\star)\ge v\mid W_b=w\}
   =1-\left(\sum_m\pi(m)a_{w,v}(m)\right)^N .
\]
This tail increases weakly under first-order stochastic improvement
of the label ranks. It is also concave in $\pi$ since $x\mapsto 1-x^N$
is concave on $[0,1]$. The conditional schedule law given $K,h$ is
independent of $\pi$. Averaging over schedules and summing the tails
at successive utility levels with weights equal to the level spacings
shows that $A_{K,h}$ has both properties. The row $\pi^\star$ places
all mass outside the fixed exploration component on the highest
rank and hence dominates every admissible row. Taking $q=p_0$ gives
$g^\star(K,h)\ge0$.

For the additive bound, couple one draw from $\pi$ and one from
$\pi^\star$ by matching their common mass at each label. The mismatch
probability is $\|\pi-\pi^\star\|_1/2=\mwshare(1-q(m^\star))$.
Use $N$ independent copies of this coupling, a shared schedule
and identical endpoint draws whenever the labels match. The maxima
agree if all labels match and differ by at most $\Jrange$ otherwise.
The probability of at least one mismatch gives the first bound in
\eqref{eq:common-additive}, and the union bound gives the second.

For the relative bound, set $r=\ell_z(q)\le1$. For each $j<D$,
\[
 \sum_{i=1}^j\pi(m_z(i))
 \le(\mwshare r+\epsmix)\frac{j}{D}
 =\sum_{i=1}^j\big[r p_0+(1-r)\pi^\star\big](m_z(i)).
\]
Thus $\pi$ dominates the row on the right in rank. Monotonicity
and concavity give
\[
 A_{K,h}(\pi)\ge A_{K,h}\big(rp_0+(1-r)\pi^\star\big)
 \ge r A_{K,h}(p_0)+(1-r)A_{K,h}(\pi^\star).
\]
Subtracting $A_{K,h}(p_0)$ proves \eqref{eq:common-relative}.
The remaining claims follow from $\ell_z(q)\le D(1-q(m^\star))$.
\end{proof}

\begin{proof}[Proof of Corollary~\ref{c:common-target}]
On the event in \eqref{eq:editor-concentration},
$1-q_t^\star\le c_t/(1+c_t)$ simultaneously for all $t$.
Substituting into \eqref{eq:common-additive} gives \eqref{eq:common-hp}.
If $c_t\le1/(D-1)$, then $c_t/(1+c_t)\le1/D$, and
\eqref{eq:common-relative} gives a fraction of $g^\star(K,h)$
at least
\[
 1-D\frac{c_t}{1+c_t}=\frac{1-(D-1)c_t}{1+c_t}.
\]
This fraction is positive exactly when $c_t<1/(D-1)$, equivalently
\eqref{eq:common-count}. For a given training record, each
$A_{K,h}$ averages over fresh evaluation draws. The same bound on
the row applies to all targets in the fixed context, so no union
bound over targets is needed.
\end{proof}

\begingroup
\small
\pdfbookmark[1]{References}{references}

\endgroup

\end{document}